\pdfoutput=1

\documentclass[10pt,twocolumn,letterpaper]{article}

  \usepackage[pagenumbers]{cvpr} %

\usepackage{xcolor}

\renewcommand{\paragraph}[1]{\vspace{.5em}\noindent\textbf{#1.}}

\usepackage{multirow}
\usepackage{makecell}
\usepackage{adjustbox}
\usepackage{colortbl}
\usepackage{xfp}       %
\newcolumntype{C}[1]{>{\centering\arraybackslash}p{#1}}  %
\newcolumntype{L}[1]{>{\raggedright\arraybackslash}p{#1}} %
\usepackage{pifont}
\newcommand{\cmark}{\ding{51}}%
\newcommand{\xmark}{\ding{55}}%
\usepackage{placeins}  %
\AtBeginDocument{\crefname{appendix}{Suppl.}{Suppl.}\Crefname{appendix}{Supplement}{Supplement}\crefname{subappendix}{Suppl.}{Suppl.}\Crefname{subappendix}{Supplement}{Supplement}}
\AtBeginDocument{\crefname{appendix}{Suppl.}{Suppl.}\Crefname{appendix}{Supplement}{Supplement}\crefname{subappendix}{Suppl.}{Suppl.}\Crefname{subappendix}{Supplement}{Supplement}}
\providecommand{\nolinenumbers}{}\providecommand{\linenumbers}{}
\makeatletter
\patchcmd{\@startsection}{\@ifstar}{\nolinenumbers\@ifstar}{}{\typeout{LNFIX startsection patch FAILED}}
\patchcmd{\@xsect}{\ignorespaces}{\linenumbers\ignorespaces}{}{\typeout{LNFIX xsect patch FAILED}}
\makeatother

\newcommand{\method}{ClassTell\xspace}  %
\newcommand{\extcohort}{a cohort from University Hospital Bonn (the Bonn cohort)\xspace}
\newcommand{\extcohortThe}{the Bonn cohort\xspace}  %
\newcommand{\extcohortHead}{Bonn\xspace}  %

\makeatletter
\newcommand{\snum}[1]{\snum@i#1\@nil}
\def\snum@i#1#2\@nil{\ifx-#1\ifmmode-\else\textminus\fi#2\else#1#2\fi}
\makeatother
\newcommand{\cifont}{}
\newcommand{\ci}[2]{\ifmmode\,[#1,\,#2]\else{\cifont\,[\snum{#1},\,\snum{#2}]}\fi}
\newcommand{\sd}[1]{\ifmmode\,\pm\,#1\else{\cifont\,\ensuremath{\pm}\,#1}\fi}
\newcommand{\noci}[1]{{\renewcommand{\ci}[2]{}\renewcommand{\sd}[1]{}#1}}

\newcommand{\indist}{\textsuperscript{\ddag}}
\newcommand{\greyed}[1]{\cellcolor{black!7}{\color{black!50}\tiny #1}}
\xspaceaddexceptions{\indist\sd\ci}

\definecolor{heatred}{HTML}{E67C73}
\definecolor{heatyellow}{HTML}{FFD666}
\definecolor{heatgreen}{HTML}{57BB8A}
\newif\ifheat
\newif\ifheatfill\heatfilltrue  %
\newcommand{\heatmin}{50}
\newcommand{\heatmax}{90}
\newcommand{\dheatmax}{5}
\newcommand{\heatrange}[2]{\renewcommand{\heatmin}{#1}\renewcommand{\heatmax}{#2}}
\makeatletter
\newcommand{\heat}[1]{\ifheat\ifheatfill
  \edef\heat@t{\fpeval{round(100*max(0,min(1,((#1)-\heatmin)/(\heatmax-\heatmin))),0)}}%
  \ifnum\heat@t<50
    \edef\heat@p{\fpeval{2*\heat@t}}\edef\heat@c{\noexpand\cellcolor{heatyellow!\heat@p!heatred}}\heat@c%
  \else
    \edef\heat@p{\fpeval{2*\heat@t-100}}\edef\heat@c{\noexpand\cellcolor{heatgreen!\heat@p!heatyellow}}\heat@c%
  \fi\fi\fi}
\newcommand{\dheat}[1]{\ifheat\ifheatfill
  \edef\heat@t{\fpeval{round(100*max(-1,min(1,(#1)/\dheatmax)),0)}}%
  \ifnum\heat@t<0
    \edef\heat@p{\fpeval{-\heat@t}}\edef\heat@c{\noexpand\cellcolor{heatred!\heat@p!white}}\heat@c%
  \else
    \edef\heat@c{\noexpand\cellcolor{heatgreen!\heat@t!white}}\heat@c%
  \fi\fi\fi}
\makeatother
\newcommand{\auc}[3]{\heat{#1}#1\ci{#2}{#3}}
\newcommand{\aucsd}[2]{\heat{#1}#1\sd{#2}}
\newcommand{\aucpart}[5]{\ifheat\makecell{#1\ci{#2}{#3}\\[-1.5pt]{\tiny #4 of #5}}\else#1\ci{#2}{#3} (#4 of #5)\fi}
\makeatletter
\newcommand{\aucmean@val}[1]{{\def\auc##1##2##3{+##1}\def\aucsd##1##2{+##1}\edef\aucmean@s{#1}%
  \def\auc##1##2##3{+1}\def\aucsd##1##2{+1}\edef\aucmean@n{#1}%
  \edef\aucmean@m{\fpeval{round(10*(0\aucmean@s)/(0\aucmean@n),0)}}%
  \xdef\aucmean@v{\fpeval{trunc(\aucmean@m/10,0)}.\fpeval{\aucmean@m-10*trunc(\aucmean@m/10,0)}}}}
\newcommand{\aucmean}[1]{\aucmean@val{#1}\heat{\aucmean@v}\aucmean@v}
\makeatother
\newcommand{\dauc}[3]{\dheat{#1}\snum{#1}\ci{#2}{#3}}
\definecolor{exttag}{RGB}{33,113,181}

\colorlet{exttint}{exttag!10}
\newcommand{\extcell}{\cellcolor{exttint}}

\newcommand{\vAhead}{\,{\scriptsize$\vartriangle$}}
\newcommand{\vPar}{\,{\scriptsize$=$}}
\newcommand{\vIncon}{\,{\scriptsize$\diamond$}}
\newcommand{\vTrails}{\,{\scriptsize$\triangledown$}}
\newcommand{\best}[1]{{\bfseries #1}}

\newcommand{\nReportsMerlin}{15,308}  %
\newcommand{\nReportsCTRATE}{22,642}  %
\newcommand{\nReportsPublic}{37,950}  %
\newcommand{\nSegPairs}{64,917}       %
\newcommand{\nSegSources}{168}        %
\newcommand{\nSegPairsCT}{23,693}     %
\newcommand{\nSegPairsMR}{41,150}     %
\newcommand{\nSegPairsCryo}{74}       %

\newcommand{\nReportsCTCLIP}{24,128}        %
\newcommand{\nReportsCOLIPRI}{22,676}       %
\newcommand{\nReportsMerlinModel}{15,331}   %
\newcommand{\nReportsJolia}{67,733}         %
\newcommand{\nReportsRadFinder}{\ensuremath{\approx}136k}  %
\newcommand{\nImagesSPECTRE}{229,619}       %
\newcommand{\nExamsRADAR}{424,911}          %

\newcommand{\nColsMerlin}{30}         %
\newcommand{\nColsCTRATE}{18}         %
\newcommand{\nColsTriALS}{21}         %
\newcommand{\nTriALSOfficial}{232}    %
\newcommand{\nTriALSOrgans}{18}        %
\newcommand{\nTriALSDiseases}{51}      %
\newcommand{\cvUterusPos}{26}                                    %
\newcommand{\nTriALSMinPos}{10}        %
\newcommand{\nColsCancerVerse}{13}  %
\newcommand{\nColsMerlinCommon}{29}   %
\newcommand{\nColsCTRATECommon}{16}   %
\newcommand{\nRunsMerlinOnly}{three}  %

\newcommand{\aucCtrCTCLIP}{\auc{73.6}{72.5}{74.5}}  %
\newcommand{\aucCtrCOLIPRI}{\auc{82.5}{81.6}{83.3}}  %
\newcommand{\aucCtrMerlin}{\auc{59.9}{58.7}{61.2}}  %
\newcommand{\aucCtrJoliaG}{\auc{75.1}{74.1}{76.1}}  %
\newcommand{\aucCtrJoliaO}{\auc{74.4}{73.4}{75.4}}  %
\newcommand{\aucCtrFVLM}{\auc{77.8}{76.9}{78.7}}  %
\newcommand{\aucCtrRADARp}{\auc{75.4}{74.5}{76.3}}  %
\newcommand{\aucCtrRadFinder}{\auc{84.2}{83.3}{85.0}}  %
\newcommand{\aucCtrRADAR}{\auc{63.7}{62.9}{64.5}}  %
\newcommand{\aucCtrRADARpft}{\auc{73.1}{72.2}{73.9}}  %

\newcommand{\nReportsFVLM}{\ensuremath{\leq}24,128}           %
\newcommand{\nReportsGLINT}{24,128}            %
\newcommand{\nReportsRADARplus}{\ensuremath{\approx}15k}      %
\newcommand{\nReportsRadFinderPub}{\ensuremath{\approx}58k}   %
\newcommand{\nReportsRadFinderPriv}{\ensuremath{\approx}78k}  %
\newcommand{\nImagesCOLIPRI}{\ensuremath{\approx}72k}         %
\newcommand{\nAnatomyGroupsFVLM}{36}                          %
\newcommand{\nMAEImagesPub}{0.84\,M}                          %
\newcommand{\nMAEImagesPriv}{1.32\,M}                         %
\newcommand{\nCVSegOverlap}{7}                                %
\newcommand{\nCVCTRATEOverlap}{1}                             %

\newcommand{\cropRes}{2\,mm}         %
\newcommand{\thickMin}{3\,mm}        %
\newcommand{\nRegionTargets}{7}      %
\newcommand{\dNativeSpacing}{\dauc{+3.3}{+2.3}{+4.3}}  %
\newcommand{\dRegions}{\dauc{+4.5}{+3.6}{+5.4}}        %
\newcommand{\dClosureTable}{\dauc{+0.8}{+0.5}{+1.0}}   %
\newcommand{\dHardNeg}{\dauc{+0.9}{+0.7}{+1.1}}        %
\newcommand{\dTeacherBoth}{\dauc{+1.6}{+0.7}{+2.5}}    %
\newcommand{\dOwnMasks}{\dauc{-0.4}{-0.8}{+0.0}}       %
\newcommand{\nOwnSwapOrgans}{15}                             %

\newcommand{\nFoldRuns}{three}       %
\newcommand{\nFoldSize}{9}           %
\newcommand{\nFoldFindings}{27}      %
\newcommand{\nFoldNotSeg}{19}        %

\newcommand{\nHoStruct}{10}                                                 %

\newcommand{\nPublicTestSets}{five}     %
\newcommand{\nBaselineRows}{twelve}        %
\newcommand{\nBaselineFamilies}{nine}  %

\newcommand{\gpuHoursMerlinOnly}{33}    %

\newcommand{\nMerlinTest}{5,082}            %
\newcommand{\nCTRATEValid}{3,002}           %
\newcommand{\nCTRATEValidPatients}{1,304}     %
\newcommand{\nTriALS}{388}                  %
\newcommand{\nTriALSAll}{1,254}               %
\newcommand{\nCancerVerseTumour}{4,375}     %
\newcommand{\nCVPatients}{2,638}              %
\newcommand{\nCVDropTS}{11}                  %
\newcommand{\nCVOrgans}{13}                   %
\newcommand{\nMerlinVal}{5,055}               %

\newcommand{\nMinCell}{15}                   %
\newcommand{\nBoot}{1,000}                   %
\newcommand{\claimMargin}{2}              %

\newcommand{\nRegions}{seven}                %
\newcommand{\textDim}{2560}                  %
\newcommand{\thickSlabs}{two to four}        %
\newcommand{\nStructRADAR}{36}               %
\newcommand{\nDiagStructRADAR}{18}           %
\newcommand{\nFindingsRADAR}{146}            %
\newcommand{\nNegDraws}{48}                   %
\newcommand{\negWeightAbn}{0.3}               %
\newcommand{\nClosurePos}{three}              %
\newcommand{\nHardDraws}{six}                %
\newcommand{\nTrainPhrases}{20,738}           %
\newcommand{\nAblSteps}{31,250}          %
\newcommand{\nAblBatch}{8}              %
\newcommand{\cavityRes}{2\,mm}               %
\newcommand{\zResample}{1.25\,mm}             %

\newcommand{\nSegStepPairs}{65,310}   %
\newcommand{\segDose}{0.25}           %
\newcommand{\nAOBatch}{128}           %
\newcommand{\gfMerOursFin}{\auc{91.4}{91.2}{91.7}}    %
\newcommand{\gfMerOursSS}{\auc{89.6}{89.3}{89.9}}     %
\newcommand{\gfMerOursD}{\dauc{+1.9}{+1.6}{+2.1}}  %
\newcommand{\gfMerOursLo}{+1.2}                        %
\newcommand{\gfMerAuthFin}{\auc{90.6}{89.7}{91.4}}    %
\newcommand{\gfMerAuthSS}{\auc{88.7}{87.8}{89.6}}     %
\newcommand{\gfMerAuthD}{\dauc{+1.9}{+1.0}{+2.8}}  %
\newcommand{\gfCtFin}{\auc{87.9}{87.2}{88.7}}         %
\newcommand{\gfCtSS}{\auc{86.3}{85.5}{87.1}}          %
\newcommand{\gfCtD}{\dauc{+1.6}{+1.1}{+2.1}}       %
\newcommand{\gfRunSD}{0.22}                            %
\newcommand{\nPromptsTime}{80}        %
\newcommand{\tOwnGH}{77\,s}           %
\newcommand{\nTimeGH}{14}             %
\newcommand{\memSegGH}{27\,GiB}       %
\newcommand{\tClsRow}{0.53\,s}        %
\newcommand{\memClsGH}{13\,GiB}       %
\newcommand{\tRouterOne}{0.8\,s}      %
\newcommand{\tEmbedPhrase}{40\,ms}    %

\newcommand{\selCOLIPRIgain}{\snum{+1.9}\ci{+1.6}{+2.1}}  %
\newcommand{\selRADARpCtrNative}{52.9}       %
\newcommand{\selRADARpCtrThereis}{75.0}      %
\newcommand{\selCTCLIPgain}{\snum{+0.7}\ci{+0.4}{+1.0}}  %
\newcommand{\selRADARpMerNative}{81.15}      %
\newcommand{\selRADARpMerShared}{80.59}      %
\newcommand{\selRADARpftMerNative}{85.25}    %
\newcommand{\selRADARpftMerShared}{85.28}    %
\newcommand{\selGLINTgain}{\snum{+0.2}\ci{+0.2}{+0.3}}  %
\newcommand{\selNVReasonCTNative}{77.8}    %
\newcommand{\selNVReasonCTShared}{58.1}    %
\newcommand{\nSelFindingsMer}{53}             %
\newcommand{\nCtrSelVols}{2,330}              %
\newcommand{\nCtrSelPatients}{1,000}          %
\newcommand{\selCOLIPRICtrNative}{82.2}      %
\newcommand{\selCOLIPRICtrShared}{79.0}      %
\newcommand{\selRADARpCtrGain}{\snum{+22.1}\ci{+20.3}{+23.7}}  %
\newcommand{\selRADARpftCtrThereis}{73.5}    %
\newcommand{\selRADARpftCtrNative}{65.7}     %
\newcommand{\selRADARpftCtrGain}{\snum{+7.8}\ci{+6.7}{+8.8}}  %
\newcommand{\nRouteMinMentions}{10}           %
\newcommand{\gbVoxThresh}{1,000}              %
\newcommand{\nRadarOwnRouteMer}{21}           %
\newcommand{\nRadarZhMer}{8}                  %
\newcommand{\nRadarZhCtr}{8}                  %
\newcommand{\nRadarZhTri}{5}                  %
\newcommand{\radarZhDidCV}{\dauc{-8.2}{-15.6}{-2.0}}  %
\newcommand{\nRadarProtoCV}{four}  %
\newcommand{\nRadarZhCV}{7}                  %
\newcommand{\nRadarZhExt}{14}  %
\newcommand{\nRpNatMer}{20}                   %
\newcommand{\nRpNatCtr}{4}                    %
\newcommand{\nRpNatTri}{8}                    %
\newcommand{\nRpNatExt}{19}                   %
\newcommand{\nJoliaPairs}{eight}              %
\newcommand{\nJoliaSlots}{102}                %
\newcommand{\nOrgansFVLM}{four}               %
\newcommand{\nZTri}{57}                       %
\newcommand{\nZCV}{79}                        %
\newcommand{\nZGX}{800}                       %
\newcommand{\nZExt}{24}                       %
\newcommand{\nMerThick}{four}                 %
\newcommand{\ctrateIso}{1\,mm}                %
\newcommand{\ctrateClip}{[\snum{-1024}, 3071]\,HU}  %
\newcommand{\prepCTCLIP}{CT-RATE's layout (LPS); 0.75\,$\times$\,0.75\,$\times$\,1.5\,mm; [\snum{-1000}, 1000]\,HU to [\snum{-1}, 1]; centre crop\,/\,pad 480\,$\times$\,480\,$\times$\,240}  %
\newcommand{\prepCOLIPRI}{RAS; 2\,mm isotropic; [\snum{-1000}, 1000]\,HU to [\snum{-1}, 1]; crop\,/\,pad $192^3$}  %
\newcommand{\prepMerlin}{RAS; 1.5\,$\times$\,1.5\,$\times$\,3\,mm; [\snum{-1000}, 1000]\,HU to [0, 1]; pad, centre crop 224\,$\times$\,224\,$\times$\,160}  %
\newcommand{\prepJolia}{RAS; 1.5\,mm isotropic; centre crop $192^3$; 11 HU windows as channels}  %
\newcommand{\prepFVLM}{CT-RATE's layout (LPS); 1\,$\times$\,1\,$\times$\,3\,mm; [\snum{-1150}, 350]\,HU to [0, 1]; box of its organs, one window per organ}  %
\newcommand{\prepRADAR}{Merlin's layout (LAS); 1\,$\times$\,1\,$\times$\,5\,mm; [\snum{-300}, 400]\,HU, min--max to [0, 1]; body box; windows 96\,$\times$\,256\,$\times$\,384}  %
\newcommand{\prepRADARp}{as RADAR, with [\snum{-1000}, 1000]\,HU}  %
\newcommand{\prepRadFinder}{RAS; 0.75\,$\times$\,0.75\,$\times$\,3\,mm; [\snum{-1000}, 1000]\,HU to [0, 1]; every 128\,$\times$\,128\,$\times$\,32 window}  %
\newcommand{\prepNVReason}{LPS; 2\,mm isotropic; [\snum{-1000}, 1000]\,HU\,/\,1000; $192^3$ crop of the chest or the abdomen}  %
\newcommand{\prepGLINT}{IPL; 0.75\,$\times$\,0.75\,$\times$\,1.5\,mm; [\snum{-1000}, 1000]\,HU to [\snum{-1}, 1]; crop\,/\,pad 240\,$\times$\,480\,$\times$\,480, resized to 240\,$\times$\,384\,$\times$\,384}  %

\newcommand{\aucCVCTCLIP}{\auc{54.4}{51.8}{58.3}}  %
\newcommand{\aucCVCOLIPRI}{\auc{61.5}{58.4}{64.5}}  %
\newcommand{\aucCVMerlin}{\auc{62.5}{59.6}{66.3}}  %
\newcommand{\aucCVJoliaG}{\auc{56.1}{53.6}{59.4}}  %
\newcommand{\aucCVJoliaO}{\auc{50.2}{47.9}{52.7}}  %
\newcommand{\aucCVRADARp}{\auc{73.9}{71.7}{76.0}}  %
\newcommand{\aucCVRadFinder}{\auc{76.9}{74.7}{78.9}}  %
\newcommand{\aucCVRADAR}{\auc{77.6}{75.4}{79.3}}  %
\newcommand{\aucCVRADARpft}{\auc{76.1}{73.7}{78.1}}  %

\newcommand{\aucMerOurs}{\auc{89.9}{89.2}{90.6}}  %
\newcommand{\aucCtrOurs}{\auc{87.7}{86.9}{88.3}}  %
\newcommand{\aucTriOurs}{\auc{81.7}{79.9}{83.4}}  %
\newcommand{\aucCVOurs}{\auc{79.4}{77.0}{82.3}}  %
\newcommand{\aucExtOurs}{\auc{80.4}{79.5}{81.1}}  %
\newcommand{\heatLoMer}{60.4}  %
\newcommand{\heatHiMer}{89.9}  %
\newcommand{\heatLoCtr}{59.9}  %
\newcommand{\heatHiCtr}{88.1}  %
\newcommand{\heatLoTri}{60.5}  %
\newcommand{\heatHiTri}{81.7}  %
\newcommand{\heatLoCV}{50.2}  %
\newcommand{\heatHiCV}{79.4}  %
\newcommand{\heatLoExt}{57.3}  %
\newcommand{\heatHiExt}{80.4}  %

\newcommand{\hsMargin}{5}                                             %

\newcommand{\grDropF}{\dauc{+18.1}{+14.7}{+21.3}}     %
\newcommand{\grMarginF}{\dauc{+16.1}{+12.2}{+20.9}}   %
\newcommand{\grCVDropF}{\dauc{+22.4}{+17.9}{+26.8}}   %
\newcommand{\grPairDrop}{\dauc{-7.1}{-8.2}{-6.0}}  %
\newcommand{\grPairMargin}{\dauc{+6.9}{+5.7}{+8.2}} %
\newcommand{\grDropNoFlagF}{\snum{+18.8}}               %
\newcommand{\grDropInF}{\dauc{+10.5}{+6.5}{+14.6}}   %
\newcommand{\grDropOutF}{\dauc{+26.1}{+20.6}{+31.0}}  %
\newcommand{\grDropInM}{\dauc{+27.4}{+22.9}{+32.1}}   %
\newcommand{\grDropOutM}{\dauc{+25.3}{+20.9}{+29.2}}  %
\newcommand{\nGrInFindings}{17}                          %
\newcommand{\nGrOutFindings}{19}                         %
\newcommand{\grOutMinusInF}{\dauc{+16.2}{+14.5}{+18.0}} %
\newcommand{\grOutMinusInM}{\dauc{-1.7}{-3.7}{+0.3}} %

\newcommand{\pubNVReasonCtr}{87.1}   %
\newcommand{\pubNVReasonMer}{83.3}   %
\newcommand{\pubSpectrumCtr}{85.6}   %
\newcommand{\pubOCPCTCtr}{84.5}      %
\newcommand{\pubACAMer}{83.7}        %
\newcommand{\pubACAMerMain}{82.1}    %
\newcommand{\nACAMerStudies}{5,125}   %
\newcommand{\pubACACtr}{74.1}        %
\newcommand{\pubORACLEMer}{85.8}     %
\newcommand{\pubSuGMer}{85.1}        %
\newcommand{\pubSuGCtr}{81.1}        %
\newcommand{\pubCTDiagCtr}{84.4}     %
\newcommand{\pubEXACTCtr}{83.0}      %

\newcommand{\aucMerCTCLIP}{\auc{60.4}{59.0}{61.8}}  %
\newcommand{\aucMerCOLIPRI}{\auc{75.0}{73.9}{76.2}}  %
\newcommand{\aucMerMerlin}{\auc{81.0}{80.0}{82.0}}  %
\newcommand{\aucMerJoliaG}{\auc{74.6}{73.3}{75.8}}  %
\newcommand{\aucMerJoliaO}{\auc{75.8}{74.6}{76.9}}  %
\newcommand{\aucMerFVLM}{\aucpart{65.9}{63.3}{68.7}{8}{30}}  %
\newcommand{\aucMerRADARp}{\auc{84.1}{83.2}{85.0}}  %
\newcommand{\aucMerGLINT}{\auc{74.6}{73.4}{75.7}}  %
\newcommand{\aucMerRadFinder}{\auc{82.1}{81.2}{83.1}}  %
\newcommand{\aucMerRADAR}{\auc{84.2}{83.2}{85.1}}  %
\newcommand{\aucMerRADARpft}{\auc{87.0}{86.2}{87.8}}  %
\newcommand{\aucMerNVReason}{\auc{82.5}{81.6}{83.6}}  %

\newcommand{\aucTriCTCLIP}{\auc{61.5}{59.2}{64.1}}  %
\newcommand{\aucTriCOLIPRI}{\auc{68.3}{66.0}{70.4}}  %
\newcommand{\aucTriMerlin}{\auc{68.1}{66.1}{70.1}}  %
\newcommand{\aucTriJoliaG}{\auc{60.5}{58.2}{62.6}}  %
\newcommand{\aucTriJoliaO}{\auc{60.7}{58.5}{62.8}}  %
\newcommand{\aucTriRADARp}{\auc{70.2}{68.3}{72.1}}  %
\newcommand{\aucTriRadFinder}{\auc{72.9}{71.1}{74.7}}  %
\newcommand{\aucTriRADAR}{\auc{75.6}{74.1}{77.3}}  %
\newcommand{\aucTriRADARpft}{\auc{75.0}{73.2}{76.7}}  %
\newcommand{\aucCtrGLINT}{\auc{84.0}{83.2}{84.7}}  %
\newcommand{\aucTriGLINT}{\auc{70.0}{68.1}{72.0}}  %
\newcommand{\aucCVGLINT}{\auc{65.8}{63.1}{69.1}}  %
\newcommand{\glintAnchorEighteen}{\auc{83.4}{82.6}{84.1}} %
\newcommand{\glintAnchorSixteen}{\auc{84.0}{83.1}{84.8}}  %
\newcommand{\pubGLINTEighteen}{85.0}                    %
\newcommand{\pubGLINTSixteen}{85.5}                     %
\newcommand{\aucCtrNVReason}{\auc{88.1}{87.5}{88.8}}  %
\newcommand{\aucTriNVReason}{\auc{75.1}{73.1}{77.1}}  %
\newcommand{\aucCVNVReason}{\auc{66.4}{64.0}{69.8}}  %
\newcommand{\nvAnchorEighteen}{\auc{88.1}{87.4}{88.7}}   %
\newcommand{\nReportsNVReasonPriv}{15,991}                   %
\newcommand{\aucTriFVLM}{\aucpart{60.1}{52.0}{67.5}{1}{21}}   %
\newcommand{\aucCVFVLM}{46.7 (1 of 13)}  %
\newcommand{\nFVLMNoOrganMer}{2}                                  %
\newcommand{\nFVLMNoOrganExt}{7}                                  %

\newcommand{\nExtChest}{613}          %
\newcommand{\nExtChestAbd}{489}       %
\newcommand{\nExtAbd}{398}            %
\newcommand{\nExtScans}{1,500}                            %
\newcommand{\nColsExt}{38}  %
\newcommand{\extReaderKappa}{0.94}  %
\newcommand{\nExtCand}{40}                                %
\newcommand{\aucExtCTCLIP}{\auc{59.7}{58.6}{60.8}}  %
\newcommand{\aucExtCOLIPRI}{\auc{72.3}{71.3}{73.2}}  %
\newcommand{\aucExtMerlin}{\auc{67.6}{66.6}{68.7}}  %
\newcommand{\aucExtJoliaG}{\auc{65.3}{64.3}{66.3}}  %
\newcommand{\aucExtJoliaO}{\auc{57.3}{56.1}{58.3}}  %
\newcommand{\aucExtRADARp}{\auc{74.0}{73.1}{75.0}}  %
\newcommand{\aucExtRadFinder}{\auc{75.6}{74.8}{76.5}}  %
\newcommand{\aucExtRADAR}{\auc{74.2}{73.2}{75.1}}  %
\newcommand{\aucExtRADARpft}{\auc{76.4}{75.5}{77.4}}  %
\newcommand{\aucExtGLINT}{\auc{74.8}{73.8}{75.8}}  %
\newcommand{\aucExtNVReason}{\auc{74.4}{73.3}{75.4}}  %
\newcommand{\aucExtFVLM}{65.6 (17 of 38)}  %

\newcommand{\iaA}{77.9}                                %
\newcommand{\iaB}{78.3}                                %
\newcommand{\iaC}{85.6}                                %
\newcommand{\iaD}{85.9}                                %
\newcommand{\iaBA}{\dauc{+0.5}{-0.5}{+1.4}}       %
\newcommand{\iaCA}{\dauc{+7.7}{+6.6}{+8.9}}       %
\newcommand{\iaDB}{\dauc{+7.6}{+6.5}{+8.7}}       %
\newcommand{\iaDC}{\dauc{+0.3}{-0.1}{+0.7}}       %
\newcommand{\maeStartCost}{0.3}                 %
\newcommand{\ctxGain}{3.2}  %
\newcommand{\scanResizeVox}{192}  %
\newcommand{\ablRefAuc}{86.2}  %
\newcommand{\ablRuns}{four}  %
\newcommand{\ablRefSD}{0.30}  %
\newcommand{\ablRefDd}{\dauc{+0.3}{-0.2}{+0.7}}  %
\newcommand{\lpMaskGainDref}{\dauc{+0.7}{+0.3}{+1.2}}  %
\newcommand{\roBoxPoolMaskDref}{\dauc{+0.2}{-0.5}{+0.9}}  %
\newcommand{\roCubeOneNinetyTwoDref}{\dauc{+1.9}{+1.3}{+2.6}}  %
\newcommand{\roCubeTwoFiftySixDref}{\dauc{+3.3}{+2.6}{+3.9}}  %
\newcommand{\roCubeAdaptDref}{\dauc{+3.2}{+2.6}{+3.9}}  %
\newcommand{\roIsoDref}{\dauc{-3.7}{-4.6}{-2.8}}  %
\newcommand{\roScanPoolMaskDref}{\dauc{+0.3}{-0.5}{+1.1}}  %
\newcommand{\roScanResizeDref}{\dauc{+0.5}{-0.3}{+1.3}}  %
\newcommand{\lpBoxDref}{\dauc{-1.7}{-2.4}{-0.9}}  %
\newcommand{\roBoxFiveDref}{\dauc{-3.7}{-4.7}{-2.8}}  %
\newcommand{\lpBoxVsMaskDref}{\dauc{+0.6}{-0.1}{+1.3}}  %
\newcommand{\iaDDref}{\dauc{-0.3}{-0.7}{+0.2}}  %
\newcommand{\roBoxTwoDref}{\dauc{-2.0}{-2.9}{-1.1}}  %
\newcommand{\rcFrozenSegDref}{\dauc{-6.5}{-7.5}{-5.4}}  %
\newcommand{\rcPerStructDref}{\dauc{+0.4}{-0.2}{+1.0}}  %
\newcommand{\rcFrozenMaeDref}{\dauc{-8.5}{-9.6}{-7.4}}  %
\newcommand{\segGain}{7.7}                             %
\newcommand{\roBoxTwoAuc}{84.2}   %
\newcommand{\roBoxFiveAuc}{82.5}  %
\newcommand{\roIsoAuc}{82.6}      %

\newcommand{\foldD}{\dauc{-11.5}{-16.0}{-7.2}}       %
\newcommand{\foldR}{0.694\ci{0.566}{0.811}}              %
\newcommand{\foldMargin}{\dauc{+1.0}{-1.5}{+3.5}}  %
\newcommand{\foldDnoseg}{\dauc{-13.1}{-19.2}{-7.5}}  %
\newcommand{\foldSone}{\dauc{-11.7}{-16.4}{-7.1}}    %
\newcommand{\foldCtrlBzero}{\snum{+1.1}}  %
\newcommand{\foldCtrlBone}{\snum{-0.1}}   %
\newcommand{\foldCtrlBtwo}{\snum{+0.0}}   %
\newcommand{\foldCtrlTol}{1.4}          %
\newcommand{\foldUnseen}{\auc{76.1}{70.1}{81.4}}      %
\newcommand{\foldSeen}{\auc{87.6}{83.7}{90.9}}        %
\newcommand{\foldRM}{\auc{87.8}{84.0}{91.0}}          %
\newcommand{\nASevenHO}{18}                           %
\newcommand{\nASevenCtl}{11}                          %
\newcommand{\aSevenHO}{\auc{80.4}{76.1}{84.2}}         %
\newcommand{\aSevenTr}{\auc{89.8}{84.5}{93.4}}         %
\newcommand{\aSevenD}{\dauc{-9.4}{-12.6}{-5.8}}       %
\newcommand{\aSevenR}{0.763\ci{0.687}{0.846}}          %
\newcommand{\aSevenMaskR}{0.783}                       %
\newcommand{\aSevenCtl}{\snum{-0.7}}                   %

\newcommand{\hsDetRM}{\auc{90.9}{88.5}{93.3}} %
\newcommand{\hsDetHO}{\auc{88.1}{84.3}{92.1}} %
\newcommand{\hsDetDiff}{\dauc{-2.8}{-5.2}{-0.6}} %
\newcommand{\hsDetDiffShort}{2.8} %
\newcommand{\hsLocRM}{\auc{86.1}{85.0}{87.3}} %
\newcommand{\hsLocHO}{\auc{82.9}{81.6}{84.2}} %
\newcommand{\hsLocDiff}{\dauc{-3.2}{-4.3}{-2.0}} %
\newcommand{\hsDose}{\dauc{-0.3}{-0.6}{+0.1}} %
\newcommand{\hsIliacHO}{95.3\,/\,93.9} %
\newcommand{\hsIliacRM}{96.8\,/\,95.0} %

\newcommand{\nGBDatasets}{13}                                 %
\newcommand{\segValStart}{81.3}                               %
\newcommand{\segValOurs}{79.0}                                %
\newcommand{\segValNoJoint}{2.7}                              %
\newcommand{\dSegValOurs}{\snum{-2.29}\ci{-2.55}{-2.05}}      %
\newcommand{\dSegValNoJoint}{\snum{-78.5}\ci{-79.7}{-77.3}}   %
\newcommand{\dGbOurs}{\snum{+0.68}\ci{+0.12}{+1.27}}          %
\newcommand{\dGbNoJoint}{\snum{-47.2}\ci{-48.2}{-46.1}}       %

\newcommand{\pcaStretch}{1st to 99th}  %
\newcommand{\nEncBlocks}{16}           %
\newcommand{\pcaBlocks}{4, 8, 12 and~16} %
\newcommand{\nPcaScans}{14}             %
\newcommand{\pcaSteatN}{six}            %
\newcommand{\pcaSteatFatLS}{70}         %
\newcommand{\pcaSteatSeg}{1.0}          %
\newcommand{\pcaSteatOurs}{5.8}         %

\newcommand{\nCtrScansPub}{1,564}     %
\newcommand{\nCtrVolsAll}{3,039}      %
\newcommand{\nMerlinTestPub}{5,137}   %
\newcommand{\nRadarInScope}{21}       %
\newcommand{\nNVMerPairs}{11,348}     %
\newcommand{\pubCTCLIPCtr}{73.1}     %
\newcommand{\ctclipAnchorEighteen}{\auc{73.3}{72.3}{74.3}}  %
\newcommand{\reproDCTCLIP}{\snum{+0.2}}   %
\newcommand{\pubCOLIPRICtr}{\auc{79.8}{79.2}{80.7}}  %
\newcommand{\reproDCOLIPRI}{\snum{+2.7}}  %
\newcommand{\pubMerlinMer}{81.6}     %
\newcommand{\pubMerlinMerFone}{74.1} %
\newcommand{\reproDMerlin}{\snum{-0.6}}   %
\newcommand{\pubJoliaGCtr}{73.5}     %
\newcommand{\pubJoliaGMer}{74.6}     %
\newcommand{\joliaGAnchorEighteen}{\auc{75.0}{74.0}{76.0}}  %
\newcommand{\reproDJoliaGCtr}{\snum{+1.6}} %
\newcommand{\reproDJoliaGMer}{\snum{+0.0}}  %
\newcommand{\pubFVLMCtr}{77.8}       %
\newcommand{\fvlmAnchorSixteen}{\auc{77.8}{76.9}{78.6}}  %
\newcommand{\reproDFVLM}{\snum{-0.0}}     %
\newcommand{\reproDGLINTEighteen}{\snum{-1.6}}  %
\newcommand{\reproDGLINTSixteen}{\snum{-1.5}}   %
\newcommand{\pubRADARpMer}{88.8}     %
\newcommand{\radarpAnchorTwentyOne}{\auc{87.6}{86.6}{88.5}}  %
\newcommand{\radarpOwnTwentyOne}{88.8}  %
\newcommand{\reproDRADARpOwn}{\snum{-0.0}}  %
\newcommand{\radarpftOwnTwentyOne}{91.8}  %
\newcommand{\pubRADARpftMerTwentyOne}{91.8}      %
\newcommand{\reproDRADARpftTwentyOne}{\snum{-0.0}}  %
\newcommand{\pubRadFinderCtr}{83.8}  %
\newcommand{\radfinderAnchorEighteen}{83.8}  %
\newcommand{\reproDRadFinder}{\snum{-0.0}} %
\newcommand{\pubRADARMer}{\auc{88.3}{87.1}{89.1}}  %
\newcommand{\radarAnchorTwentyOne}{\auc{88.4}{87.5}{89.2}}  %
\newcommand{\reproDRADAR}{\snum{+0.1}}    %
\newcommand{\pubTriRADARHepMet}{\auc{87.1}{82.3}{91.1}}  %
\newcommand{\pubTriRADARMet}{\auc{68.6}{62.5}{74.2}}     %
\newcommand{\triRADARHepMet}{\auc{88.2}{83.7}{92.5}}     %
\newcommand{\triRADARMet}{\auc{67.6}{61.2}{73.7}}        %
\newcommand{\reproDTriHepMet}{\snum{+1.1}}  %
\newcommand{\reproDTriMet}{\snum{-1.0}}     %
\newcommand{\pubRADARpftMer}{87.6}   %
\newcommand{\reproDRADARpft}{\snum{-0.6}} %
\newcommand{\reproDNVCtr}{\snum{+1.0}}    %
\newcommand{\reproDNVMer}{\snum{-0.7}}    %
\newcommand{\nReproWithCI}{14}        %
\newcommand{\nReproInCI}{9}           %

\newcommand{\ftGainS}{\dauc{+7.2}{+5.5}{+8.8}}      %
\newcommand{\ftGainL}{\dauc{+10.3}{+8.5}{+12.0}}      %
\newcommand{\ftGainC}{\dauc{+0.7}{-1.6}{+3.1}}      %
\newcommand{\ftGainCtrS}{\dauc{-0.6}{-2.8}{+1.6}}   %
\newcommand{\ftGainCtrL}{\dauc{+5.3}{+3.1}{+7.5}}   %
\newcommand{\ftGainCtrC}{\dauc{-8.3}{-10.8}{-5.6}}   %
\newcommand{\ftGainCtrT}{\dauc{+1.1}{-1.4}{+3.6}}   %

\newcommand{\dGbFinStartHO}{\snum{-0.03}\ci{-0.93}{+0.95}}  %
\newcommand{\nGbHeldOut}{14}  %
\newcommand{\dGbAOS}{\snum{-0.08}\ci{-0.86}{+0.84}}  %
\newcommand{\dGbFinStartTV}{\snum{-0.16}\ci{-0.83}{+0.53}}  %
\newcommand{\ownTsDiceAOS}{91.7}  %
\newcommand{\nParamsFinal}{290\,M}   %
\newcommand{\nParamsClsOnly}{1.1\,M} %
\newcommand{\hFinalTrain}{44\,h}     %
\newcommand{\gpuHoursScaled}{2,800}   %

\newcommand{\roBoxPoolMaskAuc}{86.4}  %
\newcommand{\roCubeOneNinetyTwoAuc}{88.1}  %
\newcommand{\roCubeTwoFiftySixAuc}{89.5}  %
\newcommand{\roScanResizeAuc}{86.7}      %
\newcommand{\iaSDexact}{0.22}          %
\newcommand{\cropClamp}{320}             %
\newcommand{\roScanPoolMaskAuc}{86.5}     %
\newcommand{\rcFrozenSegAuc}{79.7}        %
\newcommand{\rcFrozenMaeAuc}{77.7}        %
\newcommand{\rcPerStructAuc}{86.6}        %
\newcommand{\lpBoxMeanAuc}{84.5}  %
\newcommand{\lpBoxLearnAuc}{86.8}  %
\newcommand{\lpMaskLearnAuc}{86.9}  %
\newcommand{\lpRescueD}{\dauc{+2.3}{+1.6}{+3.0}}  %
\newcommand{\rcFrozenSegMaeD}{\dauc{+2.0}{+0.7}{+3.3}}  %

\newcommand{\nColsGX}{13}  %
\newcommand{\nScansGX}{825}         %
\newcommand{\nPatientsGXAll}{1,403} %
\newcommand{\aucGXCTCLIP}{\auc{51.1}{48.9}{53.4}}  %
\newcommand{\aucGXCOLIPRI}{\auc{55.2}{52.8}{57.5}}  %
\newcommand{\aucGXMerlin}{\auc{63.4}{61.2}{65.5}}  %
\newcommand{\aucGXJoliaG}{\auc{61.1}{59.1}{63.0}}  %
\newcommand{\aucGXJoliaO}{\auc{59.0}{56.9}{60.8}}  %
\newcommand{\aucGXFVLM}{52.0 (2 of 13)}  %
\newcommand{\aucGXGLINT}{\auc{60.0}{57.5}{62.4}}  %
\newcommand{\aucGXRADARp}{\auc{67.6}{65.6}{69.5}}  %
\newcommand{\aucGXRadFinder}{\auc{62.4}{59.7}{64.9}}  %
\newcommand{\aucGXRADAR}{\auc{73.6}{71.8}{75.3}}  %
\newcommand{\aucGXRADARpft}{\auc{77.0}{75.1}{79.0}}  %
\newcommand{\aucGXNVReason}{\auc{69.3}{67.2}{71.2}}  %
\newcommand{\aucGXOurs}{\auc{75.6}{73.5}{77.5}}  %
\newcommand{\heatLoGX}{51.1}  %
\newcommand{\heatHiGX}{77.0}  %
\newcommand{\nColsGXStrict}{10}  %
\newcommand{\dGXStrictFinRADAR}{\dauc{-4.2}{-7.4}{-1.1}}  %
\newcommand{\dGXStrictFinRADARpft}{\dauc{-4.4}{-7.0}{-1.8}}  %
\newcommand{\kReportsCTRATE}{24k}       %
\newcommand{\kReportsCOLIPRI}{23k}      %
\newcommand{\kReportsMerlinModel}{15k}  %
\newcommand{\kReportsJolia}{68k}        %
\newcommand{\kReportsPublic}{38k}       %
\newcommand{\kExamsRADAR}{425k}         %
\newcommand{\kReportsRADARpft}{\ensuremath{\approx}440k}  %
\newcommand{\kReportsNVReason}{\ensuremath{>}38k}         %
\newcommand{\kImagesCOLIPRI}{\ensuremath{\approx}72k}     %
\newcommand{\kImagesSPECTRE}{230k}      %
\newcommand{\kSegPairs}{65k}            %

\newcommand{\aucMeanCTCLIP}{\aucmean{\aucMerCTCLIP\aucCtrCTCLIP\aucTriCTCLIP\aucCVCTCLIP\aucGXCTCLIP\aucExtCTCLIP}}            %
\newcommand{\aucMeanCOLIPRI}{\aucmean{\aucMerCOLIPRI\aucCtrCOLIPRI\aucTriCOLIPRI\aucCVCOLIPRI\aucGXCOLIPRI\aucExtCOLIPRI}}      %
\newcommand{\aucMeanMerlin}{\aucmean{\aucMerMerlin\aucCtrMerlin\aucTriMerlin\aucCVMerlin\aucGXMerlin\aucExtMerlin}}            %
\newcommand{\aucMeanJoliaG}{\aucmean{\aucMerJoliaG\aucCtrJoliaG\aucTriJoliaG\aucCVJoliaG\aucGXJoliaG\aucExtJoliaG}}            %
\newcommand{\aucMeanJoliaO}{\aucmean{\aucMerJoliaO\aucCtrJoliaO\aucTriJoliaO\aucCVJoliaO\aucGXJoliaO\aucExtJoliaO}}            %
\newcommand{\aucMeanGLINT}{\aucmean{\aucMerGLINT\aucCtrGLINT\aucTriGLINT\aucCVGLINT\aucGXGLINT\aucExtGLINT}}                  %
\newcommand{\aucMeanRADARp}{\aucmean{\aucMerRADARp\aucCtrRADARp\aucTriRADARp\aucCVRADARp\aucGXRADARp\aucExtRADARp}}            %
\newcommand{\aucMeanRadFinder}{\aucmean{\aucMerRadFinder\aucCtrRadFinder\aucTriRadFinder\aucCVRadFinder\aucGXRadFinder\aucExtRadFinder}}  %
\newcommand{\aucMeanRADAR}{\aucmean{\aucMerRADAR\aucCtrRADAR\aucTriRADAR\aucCVRADAR\aucGXRADAR\aucExtRADAR}}                  %
\newcommand{\aucMeanRADARpft}{\aucmean{\aucMerRADARpft\aucCtrRADARpft\aucTriRADARpft\aucCVRADARpft\aucGXRADARpft\aucExtRADARpft}}  %
\newcommand{\aucMeanNVReason}{\aucmean{\aucMerNVReason\aucCtrNVReason\aucTriNVReason\aucCVNVReason\aucGXNVReason\aucExtNVReason}}  %
\newcommand{\aucMeanOurs}{\aucmean{\aucMerOurs\aucCtrOurs\aucTriOurs\aucCVOurs\aucGXOurs\aucExtOurs}}                          %
\newcommand{\aucMeanFourOurs}{\aucmean{\aucMerOurs\aucCtrOurs\aucTriOurs\aucCVOurs}}                      %
\newcommand{\aucMeanFourRadFinder}{\aucmean{\aucMerRadFinder\aucCtrRadFinder\aucTriRadFinder\aucCVRadFinder}}  %
\newcommand{\aucMeanOutOurs}{\aucmean{\aucTriOurs\aucCVOurs\aucGXOurs\aucExtOurs}}          %
\newcommand{\aucMeanOutRADARpft}{\aucmean{\aucTriRADARpft\aucCVRADARpft\aucGXRADARpft\aucExtRADARpft}}  %
\newcommand{\routeK}{8}                %
\newcommand{\routePool}{1,027}         %
\newcommand{\routePoolMin}{30}         %
\newcommand{\nRouteHeldout}{765}       %
\newcommand{\nRouteTestCols}{80}       %
\newcommand{\nRouteTestSame}{66}       %
\newcommand{\routeTestPerPanel}{Merlin 22 of 30, CT-RATE 13 of 16, TriALS 18 of 21, CancerVerse 13 of 13}  %
\newcommand{\nRouteTestDiff}{14}       %
\newcommand{\nRouteTestFewer}{6}       %
\newcommand{\nRouteTestMore}{5}        %
\newcommand{\nRouteTestOther}{3}       %
\newcommand{\routeLooTop}{96.7\,\%}   %
\newcommand{\routeLooExact}{83.9\,\%} %
\newcommand{\routeValVsTableAuth}{\dauc{+0.4}{+0.0}{+0.9}}  %
\newcommand{\routeValVsTableOurs}{\dauc{-0.4}{-0.5}{-0.3}}  %
\newcommand{\dPertMaxShort}{2.1}   %
\newcommand{\aucMerFVLMfill}{\auc{54.2}{53.5}{55.0}}  %
\newcommand{\aucTriFVLMfill}{\auc{50.5}{50.1}{50.9}}  %
\newcommand{\aucCVFVLMfill}{\auc{49.7}{48.9}{50.9}}  %
\newcommand{\aucGXFVLMfill}{\auc{50.3}{49.6}{51.0}}  %
\newcommand{\aucExtFVLMfill}{\auc{57.0}{56.4}{57.6}}  %
\newcommand{\dMerFinRADARpft}{\dauc{+2.9}{+2.0}{+3.8}}  %
\newcommand{\dCtrFinNVReason}{\dauc{-0.5}{-1.0}{+0.0}}  %
\newcommand{\dTriFinRADAR}{\dauc{+6.0}{+4.2}{+7.9}}  %
\newcommand{\dCVFinRADAR}{\dauc{+1.9}{-0.7}{+5.4}}      %
\newcommand{\dGXFinRADARpft}{\dauc{-1.4}{-3.5}{+0.7}}  %
\newcommand{\dExtFinRADARpft}{\dauc{+3.9}{+3.0}{+4.8}}  %
\newcommand{\dMerFinCTCLIP}{\dauc{+29.5}{+28.0}{+31.0}}  %
\newcommand{\dMerFinCOLIPRI}{\dauc{+14.8}{+13.7}{+16.1}}  %
\newcommand{\dMerFinMerlin}{\dauc{+8.9}{+7.8}{+10.0}}  %
\newcommand{\dMerFinJoliaG}{\dauc{+15.3}{+14.1}{+16.6}}  %
\newcommand{\dMerFinJoliaO}{\dauc{+14.1}{+13.0}{+15.3}}  %
\newcommand{\dMerFinFVLM}{\dauc{+35.6}{+34.7}{+36.6}}  %
\newcommand{\dMerFinGLINT}{\dauc{+15.3}{+14.1}{+16.5}}  %
\newcommand{\dMerFinRADARp}{\dauc{+5.7}{+4.8}{+6.7}}  %
\newcommand{\dMerFinRadFinder}{\dauc{+7.7}{+6.7}{+8.8}}  %
\newcommand{\dMerFinRADAR}{\dauc{+5.7}{+4.7}{+6.8}}  %
\newcommand{\dMerFinNVReason}{\dauc{+7.3}{+6.4}{+8.3}}  %
\newcommand{\dCtrFinCTCLIP}{\dauc{+14.1}{+13.2}{+15.1}}  %
\newcommand{\dCtrFinCOLIPRI}{\dauc{+5.2}{+4.5}{+5.9}}  %
\newcommand{\dCtrFinMerlin}{\dauc{+27.7}{+26.4}{+29.1}}  %
\newcommand{\dCtrFinJoliaG}{\dauc{+12.6}{+11.6}{+13.5}}  %
\newcommand{\dCtrFinJoliaO}{\dauc{+13.3}{+12.3}{+14.2}}  %
\newcommand{\dCtrFinFVLM}{\dauc{+9.9}{+9.1}{+10.7}}  %
\newcommand{\dCtrFinGLINT}{\dauc{+3.7}{+3.2}{+4.4}}  %
\newcommand{\dCtrFinRADARp}{\dauc{+12.3}{+11.4}{+13.1}}  %
\newcommand{\dCtrFinRadFinder}{\dauc{+3.5}{+2.9}{+4.2}}  %
\newcommand{\dCtrFinRADAR}{\dauc{+24.0}{+23.1}{+24.8}}  %
\newcommand{\dCtrFinRADARpft}{\dauc{+14.6}{+13.8}{+15.4}}  %
\newcommand{\dTriFinCTCLIP}{\dauc{+20.1}{+17.1}{+23.1}}  %
\newcommand{\dTriFinCOLIPRI}{\dauc{+13.4}{+10.8}{+15.8}}  %
\newcommand{\dTriFinMerlin}{\dauc{+13.6}{+11.3}{+15.9}}  %
\newcommand{\dTriFinJoliaG}{\dauc{+21.2}{+18.5}{+23.9}}  %
\newcommand{\dTriFinJoliaO}{\dauc{+21.0}{+18.3}{+23.5}}  %
\newcommand{\dTriFinFVLM}{\dauc{+31.2}{+29.3}{+32.9}}  %
\newcommand{\dTriFinGLINT}{\dauc{+11.7}{+9.5}{+13.8}}  %
\newcommand{\dTriFinRADARp}{\dauc{+11.5}{+9.5}{+13.5}}  %
\newcommand{\dTriFinRadFinder}{\dauc{+8.8}{+6.8}{+10.7}}  %
\newcommand{\dTriFinRADARpft}{\dauc{+6.7}{+4.9}{+8.5}}  %
\newcommand{\dTriFinNVReason}{\dauc{+6.6}{+4.6}{+8.6}}  %
\newcommand{\dCVFinCTCLIP}{\dauc{+25.0}{+22.3}{+27.4}}  %
\newcommand{\dCVFinCOLIPRI}{\dauc{+17.9}{+13.2}{+23.3}}  %
\newcommand{\dCVFinMerlin}{\dauc{+17.0}{+13.6}{+20.1}}  %
\newcommand{\dCVFinJoliaG}{\dauc{+23.3}{+20.4}{+26.3}}  %
\newcommand{\dCVFinJoliaO}{\dauc{+29.2}{+25.8}{+32.7}}  %
\newcommand{\dCVFinFVLM}{\dauc{+29.7}{+26.9}{+33.0}}  %
\newcommand{\dCVFinGLINT}{\dauc{+13.6}{+10.6}{+16.9}}  %
\newcommand{\dCVFinRADARp}{\dauc{+5.5}{+3.1}{+8.9}}  %
\newcommand{\dCVFinRadFinder}{\dauc{+2.5}{+0.2}{+5.8}}  %
\newcommand{\dCVFinRADARpft}{\dauc{+3.3}{+0.5}{+7.1}}  %
\newcommand{\dCVFinNVReason}{\dauc{+13.1}{+10.1}{+15.8}}  %
\newcommand{\dGXFinCTCLIP}{\dauc{+24.4}{+21.3}{+27.4}}  %
\newcommand{\dGXFinCOLIPRI}{\dauc{+20.4}{+17.8}{+22.9}}  %
\newcommand{\dGXFinMerlin}{\dauc{+12.2}{+9.5}{+15.0}}  %
\newcommand{\dGXFinJoliaG}{\dauc{+14.4}{+11.8}{+17.3}}  %
\newcommand{\dGXFinJoliaO}{\dauc{+16.6}{+13.4}{+19.6}}  %
\newcommand{\dGXFinFVLM}{\dauc{+25.3}{+23.2}{+27.3}}  %
\newcommand{\dGXFinGLINT}{\dauc{+15.6}{+12.7}{+18.5}}  %
\newcommand{\dGXFinRADARp}{\dauc{+7.9}{+6.1}{+9.9}}  %
\newcommand{\dGXFinRadFinder}{\dauc{+13.2}{+10.4}{+16.1}}  %
\newcommand{\dGXFinRADAR}{\dauc{+2.0}{-0.2}{+4.1}}  %
\newcommand{\dGXFinNVReason}{\dauc{+6.3}{+3.8}{+8.8}}  %
\newcommand{\dExtFinCTCLIP}{\dauc{+20.6}{+19.3}{+22.0}}  %
\newcommand{\dExtFinCOLIPRI}{\dauc{+8.1}{+7.0}{+9.0}}  %
\newcommand{\dExtFinMerlin}{\dauc{+12.7}{+11.6}{+13.8}}  %
\newcommand{\dExtFinJoliaG}{\dauc{+15.0}{+13.8}{+16.2}}  %
\newcommand{\dExtFinJoliaO}{\dauc{+23.0}{+21.8}{+24.3}}  %
\newcommand{\dExtFinFVLM}{\dauc{+23.4}{+22.4}{+24.3}}  %
\newcommand{\dExtFinGLINT}{\dauc{+5.5}{+4.5}{+6.5}}  %
\newcommand{\dExtFinRADARp}{\dauc{+6.3}{+5.5}{+7.3}}  %
\newcommand{\dExtFinRadFinder}{\dauc{+4.7}{+3.8}{+5.6}}  %
\newcommand{\dExtFinRADAR}{\dauc{+6.2}{+5.2}{+7.2}}  %
\newcommand{\dExtFinNVReason}{\dauc{+6.0}{+5.0}{+7.0}}  %
\newcommand{\heatLoMean}{60.1}  %
\newcommand{\heatHiMean}{82.4}  %

\newcommand{\winMargin}{30\,mm}      %
\newcommand{\winMin}{192}            %
\newcommand{\trainTokenCap}{32,768}  %
\newcommand{\nAOSteps}{31,250}       %
\newcommand{\lrMuonFinal}{$4.0\times10^{-4}$}   %
\newcommand{\lrAdamFinal}{$1.2\times10^{-4}$}   %
\newcommand{\pWarmupFinal}{2\,\%}     %
\newcommand{\nFinalGPUs}{64}         %
\newcommand{\nSegStartPairs}{65,310}   %
\newcommand{\nSegStartSources}{166} %
\newcommand{\roCubeAdaptAuc}{89.4}  %
\newcommand{\roCubeAdaptVsTwoFiftySixD}{\dauc{-0.1}{-0.6}{+0.4}}  %
\newcommand{\awWinAuc}{89.5}        %
\newcommand{\awcJointD}{\dauc{+0.6}{+0.3}{+1.0}}  %
\newcommand{\aoOursAuc}{90.2}       %
\newcommand{\awWinVsMaskD}{\dauc{-0.7}{-1.2}{-0.2}}  %
\newcommand{\aoMlearnD}{\dauc{+3.2}{+2.7}{+3.8}}    %
\newcommand{\anMaskAuc}{72.3}   %
\newcommand{\anWinAuc}{81.7}    %
\newcommand{\anWinD}{\dauc{+9.5}{+8.7}{+10.2}}   %
\newcommand{\anWinDrl}{\dauc{+7.2}{+6.9}{+7.4}} %
\newcommand{\anFarDrl}{\dauc{-0.4}{-0.9}{+0.1}} %
\newcommand{\anOwnWin}{93.1}   %
\newcommand{\anFarWin}{64.1}   %
\newcommand{\awWinVsMaskDrl}{\dauc{-1.2}{-1.3}{-1.0}}  %
\newcommand{\ownMinVox}{1,000}  %
\newcommand{\awValD}{\dauc{-1.1}{-1.3}{-0.9}}   %
\newcommand{\anValD}{\dauc{+7.3}{+7.0}{+7.6}}   %

\newcommand{\fillOursMer}{8.8}      %
\newcommand{\fillOursMerMask}{1.9}  %
\newcommand{\fillOursCtr}{0.1}      %
\newcommand{\fillOursTri}{1.9}      %
\newcommand{\fillOursCV}{9.4}       %
\newcommand{\fillOursGX}{7.5}       %
\newcommand{\fillOursExt}{4.6}      %
\newcommand{\fillOursMax}{9.4}      %
\newcommand{\fillRadarMax}{8.7}     %

\newcommand{\seedPoolAuth}{0.46}  %
\newcommand{\teacherBothMeanVal}{2.1}  %
\newcommand{\seedTeacherBothD}{\dauc{+2.1}{+1.1}{+3.0}}  %

\definecolor{cvprblue}{rgb}{0.21,0.49,0.74}
\usepackage[pagebackref,breaklinks,colorlinks,allcolors=cvprblue]{hyperref}
\hypersetup{pdftitle={ClassTell: Universal Text-Promptable Finding Classification in 3D Medical Images},pdfauthor={Moritz Langenberg, Raphael Stock, Jonathan Suprijadi, Yannick Kirchhoff, Maximilian Rokuss, Tassilo Wald, Benjamin Hamm, David Zimmerer, Aditya Rastogi, Kai Schlamp, Philipp Vollmuth, Fabian Isensee, Constantin Ulrich Harsy, Klaus H. Maier-Hein}}

\title{ClassTell: Universal Text-Promptable Finding\\
Classification in 3D Medical Images}

\author{%
\parbox{0.96\textwidth}{\centering
  Moritz~Langenberg$^{1,2}$ \quad
  Raphael~Stock$^{1,2,4,5}$ \quad
  Jonathan~Suprijadi$^{1,4}$ \quad
  Yannick~Kirchhoff$^{1,2,6}$ \quad
  Maximilian~Rokuss$^{1,2}$ \quad
  Tassilo~Wald$^{1,2}$ \quad  %
  Benjamin~Hamm$^{1,3}$ \quad
  David~Zimmerer$^{1,4}$ \quad
  Aditya~Rastogi$^{7}$ \quad
  Kai~Schlamp$^{7,8}$ \quad
  Philipp~Vollmuth$^{1,7}$ \quad
  Fabian~Isensee$^{1,5}$ \quad
  Constantin~Ulrich~Harsy$^{1,4}$ \quad
  Klaus~H.~Maier-Hein$^{1,2,3,4,5,6,9}$\\[5pt]
  {\footnotesize
  $^1$Division of Medical Image Computing (MIC), German Cancer Research Center (DKFZ), Heidelberg, Germany\\
  $^2$Faculty of Mathematics and Computer Science and $^3$Medical Faculty, Heidelberg University, Germany\\
  $^4$Helmholtz Imaging, DKFZ, Heidelberg, Germany \quad
  $^5$National Center for Tumor Diseases (NCT) Heidelberg, Germany\\
  $^6$HIDSS4Health – Helmholtz Information and Data Science School for Health, Helmholtz Association, Karlsruhe/Heidelberg, Germany\\
  $^7$Division for Computational Radiology \& Clinical AI, Clinic for Neuroradiology, University Hospital Bonn, Bonn, Germany\\
  $^8$Diagnostic and Interventional Radiology with Nuclear Medicine, Heidelberg Thoracic Clinic, Heidelberg University, Germany\\
  $^9$Pattern Analysis and Learning Group, Department of Radiation Oncology, Heidelberg University Hospital, Germany\\[3pt]
  \texttt{moritz.langenberg@dkfz-heidelberg.de}}}
}

\begin{document}
\twocolumn[{%
  \renewcommand\twocolumn[1][]{#1}%
  \maketitle
  \begin{center}
  \includegraphics[width=\textwidth]{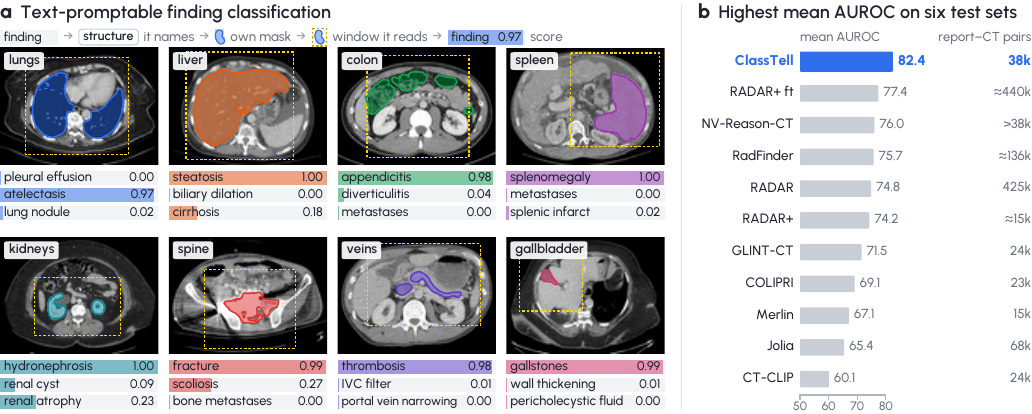}
  \captionof{figure}{\textbf{Asked about a finding, \method chooses where to look and inspects that region at native resolution.} (a)~Input: a scan and a free-text finding. From the finding, an LLM or the user names the structure to look at, in free text (the label at the top left of each tile, such as ``lungs''). Output: \method's own mask of the structure, the window it reads around the mask at native resolution, and a score from 0 to 1 for whether the finding is present there; in the top-left tile, the scan's labels mark atelectasis present and pleural effusion absent. Each window follows its structure, from a kidney to the veins.
   Each tile is one scan. (b)~Trained only on public data, \kSegPairs{} segmentation images and \kReportsPublic{} report--CT pairs, \method has the highest mean macro AUROC over six test sets (\protect\aucMeanOurs{}; next best \protect\aucMeanRADARpft{}, trained on \protect\kReportsRADARpft{} report--CT pairs).  
  }
  \label{fig:compare}
\end{center}
\vspace{0.5em}
}]
\begin{abstract}
A radiologist reads a 3D scan at full resolution and chooses, for each finding, where to look: the kidney for a small cyst, the whole spleen to judge whether it is enlarged.
Yet models that recognise many findings read all of them from the same views, fixed in advance: usually either the whole scan shrunk to a fixed grid, which loses fine detail, or a fixed list of organ crops.
We introduce \method, a universal text-promptable classifier for 3D medical images that reads each finding in its own window.
Given a free-text finding such as ``steatosis'', it segments the structure where the finding would be seen (``liver''), named by an LLM or by the user, and scores the finding in a window around its own mask at native resolution.
Trained only on public data, \kSegPairs{} annotated CT and MR images for segmentation and \kReportsPublic{} report--CT pairs for classification, \method sets a new state of the art in mean macro AUROC over \nPublicTestSets{} public test sets and an external cohort from University Hospital Bonn: its \aucMeanOurs{} exceeds the \aucMeanRADARpft{} of the strongest baseline, which trains mostly on private data.
In our ablations, letting the encoder see a window around the structure instead of only its mask adds \ctxGain{} points, while letting it see the whole scan shrunk to a fixed grid instead adds nothing; segmentation pre-training adds \segGain{}. Segmentation thus helps twice: it places the view and makes the features diagnostic.
Code is available at: \url{https://github.com/MIC-DKFZ/ClassTell}.
\end{abstract}

\suppressfloats[t]
\section{Introduction}
\label{sec:intro}

Where a model looks in a 3D scan shapes what it can recognise.
Specialist models, such as those detecting lung cancer~\cite{ardila2019endtoend} or classifying pancreatic lesions~\cite{cao2023panda}, look where their task needs.
Each is trained on a fixed set of classes, and its scans are cropped to a region of interest and resampled to a fixed resolution.
This suits its classes but limits the model to them: a new disease needs a new model, with its own preprocessing, trained on more labelled data, and each model learns only from its own dataset.

Learning from radiology reports instead draws on a much broader source of supervision.
A report can describe, and therefore supervise, far more findings than a fixed set of classes.
Because radiologists write reports for most clinical scans, report--image pairs are available at scale in hospital archives.
Vision--language models trained on these pairs have made rapid progress towards a single model capable of detecting many findings.
However, these models examine a scan in the same way regardless of which finding is being assessed.
Most of them align one embedding of the whole scan with its report~\cite{ct-rate,blankemeier2026merlincomputedtomographyvisionlanguage,wald2026comprehensivelanguageimagepretraining3d,khlaut2026joliaconceptlevelvisionlanguagealignment,ging2026learningreadlookdiseaseaware}.
The scan is first shrunk to a fixed grid, which discards detail that small findings need~\cite{wald2026comprehensivelanguageimagepretraining3d}, and a single image embedding can miss small, low-contrast findings~\cite{chevli2026bigbrightinvisiblefrozenfeature}; report generation, too, gets better when the scan is cropped to the relevant anatomy~\cite{suprijadi2026resolutionmeetsreduction}.
A score for the whole scan is also not tied to a structure: a cyst in the kidney may raise the score for one in the liver.
Models that read individual organs instead~\cite{shui2025largescalefinegrainedvisionlanguagepretraining,zhang2026radar,lin2025ctglip3dgroundedlanguageimage,isik2026arcctanatomyroutedcontrastivevisionlanguage} allow only a fixed list of organs, and often of findings too.
What is missing is one model that, like a radiologist, chooses for each finding where to look and keeps the scan's native resolution, for any structure and finding named in free text (\cref{fig:compare}).

Text-promptable segmentation~\cite{SAT,rokuss2025voxtellfreetextpromptableuniversal} can guide where to look: its mask of a structure named in free text marks the region a specialist would crop.

\begin{figure*}[t]
  \centering
  \includegraphics[width=\linewidth]{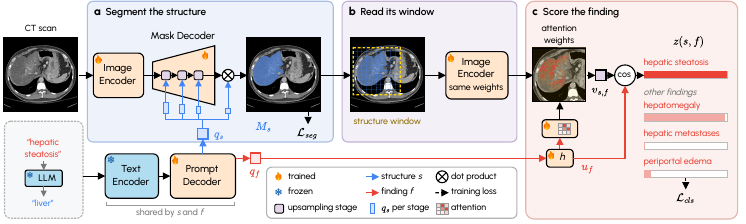}
  \caption{\textbf{\method segments the structure, reads its window, scores the finding.} A frozen text encoder and one prompt decoder turn the structure and the finding into queries $q_s$ and $q_f$. (a)~The mask decoder segments the structure; $q_s$ enters each of its upsampling stages, as in~\cite{rokuss2025voxtellfreetextpromptableuniversal}. (b)~A window is placed around the mask, and the same image encoder reads it again, at native resolution. (c)~A linear map $h$ turns $q_f$ into $u_f$. Attention weights driven by $u_f$ pool the window's tokens into $v_{s,f}$, as in~\cite{huang2021gloria,gorti2022xpool,xiao2025flair,park2026glintsparselygatedvisionlanguage}; the logit $z(s,f)$ is the scaled cosine of $v_{s,f}$ and $u_f$ (\cref{eq:readout}). Other findings reuse the window's tokens; only the attention weights change. Mask, window, attention and scores are the final model's on a validation scan (bars: $\sigma(z)$).
  }
  \label{fig:teaser}
\end{figure*}

We present \method, a universal text-promptable classification model for 3D medical images.
Given a 3D scan and a free-text finding, \method segments the structure where it would be seen, places a window around its own mask at native resolution, and scores whether the finding is present there (\cref{fig:teaser}).
The user may name this structure; otherwise a small LLM names it from the finding. 
Both prompts are free text, so the same model can be asked about any finding in any structure it segments, without a classifier per structure or per finding.
During training, the model learns which findings occur in each structure from radiology reports, rather than from a predefined list of labels.
Recognition largely carries over to structures held out of classification training (\cref{sec:transfer}).
Because one model segments the structure and scores the finding, segmentation helps twice: its mask shows where to look, and learning to segment, which labels every voxel, makes the features diagnostic (\cref{tab:ablation}).

We make three contributions. 
\begin{enumerate}
\item \textbf{A universal classifier that reads each finding in its own window.} Asked about a finding in free text, \method names the structure where it would be seen, segments it and reads a window around its own mask at native resolution.
In our ablations, a window around the structure scores higher than the whole scan shrunk to a fixed grid, the input of most scan-level models (\cref{tab:lookread}(b),\,(c)).
\item \textbf{The highest mean AUROC across six test sets.}  Trained only on public data, \kSegPairs{} segmentation images and \kReportsPublic{} report--CT pairs, \method reaches a mean macro AUROC of \aucMeanOurs{}, against \aucMeanRADARpft{} for the strongest baseline, RADAR+ ft, which trains mostly on private data (\cref{fig:compare,tab:main}). %
 On the four test sets outside the training data, \method reaches \aucMeanOutOurs{} against \aucMeanOutRADARpft{} for RADAR+~ft.
\item \textbf{Learning to segment helps to classify.} Segmentation pre-training makes the features diagnostic, adding \segGain{} points of macro AUROC in our ablations (\cref{tab:ablation}).
Text-promptable segmentation models are thus a strong starting point for recognising findings, not only for outlining structures.
\end{enumerate}

\section{Related work}
\label{sec:related}

\paragraph{CT vision--language models}
CT-CLIP~\cite{ct-rate} and Merlin~\cite{blankemeier2026merlincomputedtomographyvisionlanguage} align chest and abdominal CT volumes with their reports; Merlin adds diagnosis codes and trains on \nReportsMerlinModel{} studies.
COLIPRI~\cite{wald2026comprehensivelanguageimagepretraining3d} adds report generation, image-only pre-training and an opposite-sentence loss that weighs a report sentence against its negation, which improves zero-shot classification with short prompts.
RadFinder~\cite{ging2026learningreadlookdiseaseaware} adds single-hospital pairs and report snippets that point to a slice, and GLINT-CT~\cite{park2026glintsparselygatedvisionlanguage} aligns volumes and reports through a sparsely gated vision--language layer.
They score the scan as a whole, resampled to a fixed grid or, in RadFinder, cut into fixed-size windows, against a text prompt.
Jolia~\cite{khlaut2026joliaconceptlevelvisionlanguagealignment} learns one query per organ or body region without masks, which localises evidence but fixes the regions.
NV-Reason-CT~\cite{myronenko2026nvreasonct3dvisuallanguage} adds an LLM to COLIPRI's encoder and trains on CT-RATE, CancerVerse and private NIH data.

\paragraph{Anatomy-grounded CT models}
Reading evidence per organ is now common practice.
CT-GLIP~\cite{lin2025ctglip3dgroundedlanguageimage}, fVLM~\cite{shui2025largescalefinegrainedvisionlanguagepretraining}, TotalFM~\cite{yamamoto2026totalfmorganseparated3dctfoundation} and ARC-CT~\cite{isik2026arcctanatomyroutedcontrastivevisionlanguage} align organ-level image features, from segmented crops or masks, with the matching report text, and OKA-CT~\cite{you2026learninganatomygroundedctvisionlanguage} supervises its encoder with organ-conditioned report knowledge.
ACA~\cite{kenia2026anatomycontextualizedadaptationct} pools frozen foundation-model features inside TotalSegmentator~\cite{wasserthal2023totalsegmentator} masks, ORACLE-CT~\cite{dahal2026organawareattentionimprovesct,dahal2026oraclectanatomyawaresupportpooling} restricts a supervised attention head to label-specific organ masks, CT-IDP~\cite{dahal2026ctidpsegmentationderivedquantitativephenotypes} classifies segmentation-derived organ descriptors, OrganLens~\cite{ge2026organlensorganspecificrepresentationlearning} conditions its encoder on one organ from a fixed set, and Super-Generalist~\cite{zhang2026supergeneralistcomprehensiveaccuratemedical} uses masks from segmentation experts as priors for text-conditioned attention; CT-DiagVLM~\cite{shi2026ctdiagvlm} and EXACT~\cite{bai2026exactexplainableanomalyawarevision} predict their own organ masks and score a fixed set of findings inside them.
Closest to our work, RADAR~\cite{zhang2026radar} starts from a TotalSegmentator nnU-Net, segments \nStructRADAR{} structures, splits reports per organ with an LLM and trains per-organ contrastive alignment on \nExamsRADAR{} private exams; RADAR+ trains the same recipe on Merlin, and RADAR+ ft pre-trains on the private exams first.
Several of them segment with their own network, but in all of them the structures form a fixed list, and RADAR's diagnostic panel fixes \nFindingsRADAR{} findings on \nDiagStructRADAR{} of its \nStructRADAR{} structures.
In \method, structure and finding are both named in free text, and the scan is read at native resolution (\cref{supp:capability}).

\paragraph{Promptable 3D segmentation}
VoxTell~\cite{rokuss2025voxtellfreetextpromptableuniversal} and SAT~\cite{SAT} segment structures named in free text with MaskFormer-style decoders~\cite{maskformer}, VoxTell fusing a frozen text embedding into every decoder stage; SegVol~\cite{segvol}, VISTA3D~\cite{vista3d} and BiomedParse~\cite{biomedparse} take text, point or class prompts over a fixed or semi-open vocabulary, and language models attach such segmentation models to locate, describe or measure findings~\cite{bai2024m3dadvancing3dmedical,zhao2026omniabnormct,hoopes2025voxelpromptvisionagentendtoend}.
OpenVocabCT~\cite{li2026openvocabct} and the CLIP-driven universal model~\cite{liu2023clip} segment organs and tumours from text, and SAM~3~\cite{carion2026sam3} adds a presence score that says whether a named concept occurs anywhere in an image; a CT adaptation trains that score per slice from report findings~\cite{subramanian2026openendedctvolumesegmentation}.
In \method, the mask of a structure named in free text is not only an output: the model also uses it to choose a window that the image encoder reads again at native resolution, and scores a free-text finding in that window with the same text pathway that read the structure.
Unlike a presence score for a whole image or slice, this score answers for one named structure, and unlike Alpha-CLIP~\cite{sun2024alphaclip}, which focuses on a region it is given, the model places the region itself. 

\paragraph{Segmentation as pre-training}
Supervised segmentation transfers to new segmentation tasks~\cite{li2024suprem,multitalent} and, in some studies, to 3D classification~\cite{li2024suprem,chen2019med3dtransferlearning3d}; mask-guided self-supervision gives frozen features from which a trained probe classifies unseen pathologies~\cite{gao2026mass}.
Large-scale contrastive pre-training beat abdominal segmentation pre-training on chest CT~\cite{wu2024largescale3dmedicalimage}, a comparison that also changes data, domain and architecture.
We train one encoder with and without each stage on the same data and settings, isolating what segmentation training adds.

\section{Method}
\label{sec:method}

\method takes a 3D image and a free-text finding $f$ and returns a score between 0 and 1 for whether $f$ is present.
It looks for $f$ in a structure $s$, also named in free text: it segments $s$ from its name and scores $f$ in a window that the mask places and sizes (\cref{fig:teaser}).
A low score is the answer that $f$ is absent.
A user may name $s$; otherwise \method names it with an LLM, and a finding named in several structures is scored by its highest score among them (\cref{sec:method-readout}). 

\subsection{Segment the named structure, place its window}
\label{sec:method-encoder}
Unless the user names the structure, an LLM reads the finding text and names the structures in which a radiologist would report it (prompt: \cref{supp:sec-ourtest}).
Structures include organs, organ parts such as the lung lobes, bones, vessels and body cavities.
For a pair $(s, f)$ the model then segments $s$ from its name over the whole scan: a prompt decoder turns the text embedding of the name (\cref{sec:method-readout}) into a query $q_s$, which enters every upsampling stage of the mask decoder and its final dot product~\cite{rokuss2025voxtellfreetextpromptableuniversal}.
The image encoder is a Primus-M vision transformer~\cite{wald2026primusenforcingattentionusage} with tokens of $8{\times}8{\times}8$ voxels.
We train it with rotary position embeddings only~\cite{su2024roformer}, as recent 3D encoders do~\cite{wald2026comprehensivelanguageimagepretraining3d,claessens2026spectre}, so that it reads windows of any size and shape at native resolution (\cref{tab:lookread}).

The model's own mask of $s$ places the \emph{structure window}, defined as the mask's bounding box widened by one token and a \winMargin{} margin on each side, then grown to at least \winMin{} and cut to at most \cropClamp{} voxels per axis around the box centre, so a small structure is read with more context.
Segmentation reads the scan in overlapping fixed-size crops; a second forward pass of the same image encoder then encodes this window alone, with self-attention over all of its tokens. 
To fit GPU memory during training, windows over \trainTokenCap{} tokens are randomly cropped to that many tokens; at test time, the whole window is read.
In training, the windows are placed by masks that the pre-trained segmentation model (\cref{sec:setup-training}) predicted on each training scan, so the report--CT pairs need no expert masks (\cref{supp:sec-ourtest}).

\subsection{Score the finding in the structure window}
\label{sec:method-readout}
Every structure name and finding phrase is embedded by a frozen LLM-based text encoder (\cref{sec:setup-training}).
The finding embedding passes through the same prompt decoder~\cite{maskformer,rokuss2025voxtellfreetextpromptableuniversal} that gives $q_s$ and becomes a query $q_f$. The prompt decoder's cross-attention attends to a set of learned latent tokens, not to the image, so $q_s$ and $q_f$ depend on text alone.
As in vision--language models that let the text weight local features~\cite{huang2021gloria,gorti2022xpool,xiao2025flair,park2026glintsparselygatedvisionlanguage}, the finding decides which tokens hold its evidence: each token is weighted by its cosine similarity to the finding, and the logit $z$ is the scaled cosine of the finding and the weighted mean,
\begin{equation}
  \begin{gathered}
  z(s, f) = \tau \cos\big(u_f,\, v_{s,f}\big), \qquad v_{s,f} = \textstyle\sum_{i \in A_s} a_i\, W x_i , \\
  a_i = \operatorname{softmax}_{i \in A_s}\big(\kappa \cos(u_f,\, W x_i)\big),
  \end{gathered}
  \label{eq:readout}
\end{equation}
where $u_f = h(q_f)$, $A_s$ is the set of tokens in the structure window of $s$, %
$x_i$ are the encoder tokens, $h$ and $W$ are linear maps, and $\kappa$ and $\tau$ are learned scalars. 
The named structure places and sizes the window; the weights $a_i$ pick the tokens the score uses (\cref{fig:attention,supp:fig-attention}).
Scoring only over the mask's tokens would tie the score to the segmentation and fail where a structure cannot be segmented (\cref{tab:lookread}(e)).
The score is $\sigma(z)$, between 0 and 1.
When a finding is named in several structures, its logit is the maximum of $z$ over them, and a finding that states that a structure is missing, such as a removed gallbladder, is scored from the size of the model's own mask of it.
When the model's mask of $s$ is empty or only a fragment, no window is placed and the finding is scored as absent in $s$.

\subsection{Train on report findings and segmentation masks}
\label{sec:method-rows}
Each (scan, structure) pair is one training example. Its positives are the findings that the scan's report states for the structure, as free-text phrases in the report's own wording; there is no fixed label list (their extraction: \cref{sec:setup-training}).
Each example is trained with a pairwise sigmoid loss~\cite{zhai2023siglip} on its positives and on negatives drawn from the training phrases of the same structure in the case's own source dataset.
Reports name one finding in many ways (``fatty liver'', ``hepatic steatosis''), and similar words can name different findings (``diverticulosis'', ``diverticulitis'').
So an LLM labels the relation between every two similar training phrases of a structure (a cosine similarity of at least 0.5 in the frozen text encoder). A phrase drawn from another case counts as present if it names the same finding as a positive, or a finding that a positive implies (``hepatic resection'' after a ``hepatic segmentectomy''); every other drawn phrase is a negative, and one that the LLM says names a different finding is a hard negative (\cref{supp:sec-data}).
Drawing negatives at random without these labels lowers Merlin validation AUROC by \teacherBothMeanVal{} points (three runs on each side, \cref{supp:seeds}).

On these examples, we train the segmentation model further: the scoring layers ($W$, $h$, $\kappa$ and $\tau$) are new, and the prompt decoder learns finding text next to structure names.
Between the classification steps the model takes \emph{joint segmentation steps}: text-prompted segmentation steps on the image--mask pairs the segmentation model was trained on (\segDose{} segmentation crops per classification sample; in the final model, one step after every two classification steps). Their gradient trains the whole segmentation path, so the model keeps segmenting.

\section{Experimental setup}
\label{sec:benchmark}

\subsection{Training data and implementation details}
\label{sec:setup-training}
\textbf{Training data.} The segmentation model is trained on \nSegStartPairs{} image--mask pairs, almost all CT and MR, from \nSegStartSources{} public datasets, starting from random weights (\cref{supp:datasets_seg_1}).
Its prompts are the structures' names, generated synonyms of them, and group names whose mask joins several structures.
The finding phrases for classification come from the reports of Merlin and CT-RATE: the open-weight LLM Qwen3.5-122B-A10B~\cite{qwen35} reads each training report and writes, for every structure the report mentions, whether it calls the structure normal or abnormal and the findings it states as present (\nTrainPhrases{} distinct phrases), each with attributes such as side, sub-region, size and certainty.
Qwen3.5 was the most reliable extractor on expert-checked chest CT reports~\cite{stock2026evaluating}.

\textbf{Implementation.} Qwen3-Embedding-4B~\cite{qwen3embedding} embeds every text prompt once, offline, as a \textDim-dimensional vector, and Qwen3.5-4B~\cite{qwen35} names the structures of a finding.
We train on Merlin and CT-RATE together for \nAOSteps{} steps at a batch size of \nAOBatch{} on \nFinalGPUs{} GH200 GPUs, in bf16.
Both segmentation and classification training optimise the weight matrices with Muon~\cite{jordan2024muon,liu2025muonscalablellmtraining} and all other parameters with AdamW (for classification, peak learning rates \lrMuonFinal{} and \lrAdamFinal{}, linear warm-up over the first \pWarmupFinal{} of the steps, then polynomial decay to zero).
For scans with thick slices, a training augmentation averages \thickSlabs{} neighbouring slices of a crop and resamples them back, and scans of the external test sets with slices of \thickMin{} or more are resampled in $z$ to \zResample{}.
\textbf{Ablations} (\cref{tab:ablation,tab:lookread} and \cref{sec:experiments}) use a smaller setup: they train on Merlin's training reports alone, without CT-RATE, for \nAblSteps{} steps at a batch size of \nAblBatch{}.
\Cref{tab:ablation} compares four starts; all other ablations start from its best, MAE followed by segmentation pre-training, and add the joint segmentation steps of \cref{sec:method-rows}.
The final model leaves out the MAE stage and starts from segmentation pre-training on random weights (cell (c) in \cref{tab:ablation}), so that every stage of its training can be reproduced from public data; in the ablation setup, this start scores \maeStartCost{} points lower, a small difference.
For a fair comparison without segmentation quality as a confounder, every model in the ablations uses TotalSegmentator~\cite{wasserthal2023totalsegmentator} masks, in training and at test time.
Unless stated otherwise, the encoder sees only the mask's tokens, widened by one token, and the score is their plain mean instead of the weights of \cref{eq:readout}; we call the model trained this way the ablation model, the reference of \cref{tab:lookread}.

\begin{table*}[t]
  \centering
  \scriptsize
  \renewcommand{\cifont}{\tiny}
  \setlength{\tabcolsep}{1.5pt}  %
  \setlength{\aboverulesep}{0.8pt}
  \setlength{\belowrulesep}{0.8pt}
  \heattrue  %
  \begin{tabular}{@{}lcc>{\heatrange{\heatLoMer}{\heatHiMer}}c>{\heatrange{\heatLoCtr}{\heatHiCtr}}c>{\heatrange{\heatLoTri}{\heatHiTri}}c>{\heatrange{\heatLoCV}{\heatHiCV}}c>{\heatrange{\heatLoGX}{\heatHiGX}}c>{\heatrange{\heatLoExt}{\heatHiExt}}c>{\heatrange{\heatLoMean}{\heatHiMean}}c}  %
    \toprule
     & \multicolumn{2}{c}{\textbf{Training data}} & & & & & & & \\
    \cmidrule(lr){2-3}
     & & & & & \multicolumn{4}{>{\columncolor{exttint}}c}{\textit{Outside every row's training data} except cells marked \indist} & \\
      & \textbf{Report} & \textbf{Other} & \textbf{Merlin} & \textbf{CT-RATE} & \extcell\textbf{TriALS-Report} & \extcell\textbf{CancerVerse} & \extcell\textbf{Gastric-X} & \extcell\textbf{Bonn} & \textbf{Mean}\\
    \textbf{Method} & \textbf{pairs} & \textbf{pre-training} & \cite{blankemeier2026merlincomputedtomographyvisionlanguage} & \cite{ct-rate} & \extcell\cite{trials_challenge,elbakry2026multicenterbenchmarkabdominaldisease} & \extcell\cite{LiWen_CancerVerse_MICCAI2026} & \extcell\cite{lu2026gastric} & \extcell &\\
    \midrule
    \multicolumn{10}{c}{\textit{Public training data}}\\
    CT-CLIP~\cite{ct-rate} & \kReportsCTRATE & -- & \aucMerCTCLIP & \aucCtrCTCLIP\indist & \aucTriCTCLIP & \aucCVCTCLIP & \aucGXCTCLIP & \aucExtCTCLIP & \aucMeanCTCLIP\\
    COLIPRI~\cite{wald2026comprehensivelanguageimagepretraining3d} & \kReportsCOLIPRI & NLST img \kImagesCOLIPRI & \aucMerCOLIPRI & \aucCtrCOLIPRI\indist & \aucTriCOLIPRI & \aucCVCOLIPRI & \aucGXCOLIPRI & \aucExtCOLIPRI & \aucMeanCOLIPRI\\
    Merlin~\cite{blankemeier2026merlincomputedtomographyvisionlanguage} & \kReportsMerlinModel & ImageNet (2D) & \aucMerMerlin\indist & \aucCtrMerlin & \aucTriMerlin & \aucCVMerlin & \aucGXMerlin & \aucExtMerlin & \aucMeanMerlin\\
    Jolia~\cite{khlaut2026joliaconceptlevelvisionlanguagealignment}, global\textsuperscript{\S} & \kReportsJolia & -- & \aucMerJoliaG\indist & \aucCtrJoliaG\indist & \aucTriJoliaG & \aucCVJoliaG & \aucGXJoliaG & \aucExtJoliaG & \aucMeanJoliaG\\
    Jolia, per-organ\textsuperscript{\S} & \kReportsJolia & -- & \aucMerJoliaO\indist & \aucCtrJoliaO\indist & \aucTriJoliaO & \aucCVJoliaO & \aucGXJoliaO & \aucExtJoliaO & \aucMeanJoliaO\\
    fVLM~\cite{shui2025largescalefinegrainedvisionlanguagepretraining} & \ensuremath{\leq}\kReportsCTRATE & masks\,+\,ImageNet & \greyed{chest only} & \aucCtrFVLM\indist & \greyed{chest only} & \greyed{chest only} & \greyed{chest only} & \greyed{chest only} & \greyed{--}\\
    GLINT-CT~\cite{park2026glintsparselygatedvisionlanguage} & \kReportsCTRATE & V-JEPA & \aucMerGLINT & \aucCtrGLINT\indist & \aucTriGLINT & \aucCVGLINT & \aucGXGLINT & \aucExtGLINT & \aucMeanGLINT\\
    RADAR+~\cite{zhang2026radar} & \nReportsRADARplus & masks & \aucMerRADARp\indist & \aucCtrRADARp & \aucTriRADARp & \aucCVRADARp & \aucGXRADARp & \aucExtRADARp & \aucMeanRADARp\\
    \midrule
    \multicolumn{10}{c}{\textit{Private training data included}}\\
    RadFinder~\cite{ging2026learningreadlookdiseaseaware} & \nReportsRadFinder\textsuperscript{\dag} & img \kImagesSPECTRE & \aucMerRadFinder\indist & \aucCtrRadFinder\indist & \aucTriRadFinder & \aucCVRadFinder & \aucGXRadFinder & \aucExtRadFinder & \aucMeanRadFinder\\
    RADAR~\cite{zhang2026radar} & \kExamsRADAR\textsuperscript{\dag} & masks\,+\,unknown img & \aucMerRADAR & \aucCtrRADAR & \aucTriRADAR & \aucCVRADAR & \aucGXRADAR & \aucExtRADAR & \aucMeanRADAR\\
    RADAR+ ft & \kReportsRADARpft\textsuperscript{\dag} & as RADAR & \aucMerRADARpft\indist & \aucCtrRADARpft & \aucTriRADARpft & \aucCVRADARpft & \best\aucGXRADARpft & \aucExtRADARpft & \aucMeanRADARpft\\
    NV-Reason-CT~\cite{myronenko2026nvreasonct3dvisuallanguage} & \kReportsNVReason & COLIPRI encoder & \aucMerNVReason & \best\aucCtrNVReason\indist & \aucTriNVReason & \aucCVNVReason\indist & \aucGXNVReason & \aucExtNVReason & \aucMeanNVReason\\
    \midrule
    \textbf{Ours} & \kReportsPublic & seg \kSegPairs & \best\aucMerOurs\indist & \aucCtrOurs\indist & \best\aucTriOurs & \best\aucCVOurs & \aucGXOurs & \best\aucExtOurs & \best\aucMeanOurs\\
    \bottomrule
  \end{tabular}
  \par\smallskip
  \begin{minipage}{\textwidth}
    \scriptsize\raggedright
    \indist\,In-distribution: the test split of a corpus the row trained on.
    \textsuperscript{\dag}\,Not public: RadFinder's in-house pairs (estimated) and RADAR's exams (count from a secondary source); their overlap with Gastric-X cannot be checked.
  \end{minipage}
  \caption{\textbf{Classification of findings on six test sets.} \method{} has the highest mean macro AUROC. From paired differences, not overlap of the CIs (\cref{sec:stats}), it is ahead of every baseline on every test set except in four cells: listed in \cref{sec:main} (all differences: \cref{supp:deltas}).
  Every model is scored on the same scans and findings of each test set; values are macro AUROC [95\,\% CI], and the mean is over the six test sets.
  Bold: best per column; colour: lowest (red) to highest (green) per column; grey: not applicable.
  CT-CLIP, COLIPRI, fVLM and GLINT-CT see only chest CT in training; fVLM knows only \nOrgansFVLM{} chest organs, so it is shown on CT-RATE alone.
  In the pre-training column, seg counts segmentation image--mask pairs and img self-supervised images; masks are TotalSegmentator organ masks.
  \textsuperscript{\S}\,Jolia may have trained on test scans of Merlin and CT-RATE.
  All notes: \cref{supp:sec-t1notes}; AUPRC and sensitivity at 90\,\% specificity: \cref{supp:auprc}.}
  \label{tab:main}
\end{table*}

\subsection{Test sets}
\label{sec:panels}
Labels from our training extraction would favour a model trained on it, so no test label comes from it.
Four test sets use the labels their authors released, chosen independently of our pipeline.
The Bonn cohort and Gastric-X come with reports only; for them, gpt-oss-120b~\cite{gptoss}, an open-weight LLM, answers one question per finding, and every model is scored on these labels (our LLM labels).
\textbf{Merlin test}~\cite{blankemeier2026merlincomputedtomographyvisionlanguage}: \nMerlinTest{} abdominal CT studies with the authors' \nColsMerlin{} findings.
Some ablations also use our LLM labels on its reports (52 findings): \cref{tab:lookread}(e) needs findings at one structure (the authors' list has 15, ours 36), and the held-out-structure test of \cref{sec:transfer} needs findings at structures the authors' findings do not name, such as the left kidney or one vertebra.
\textbf{CT-RATE valid}~\cite{ct-rate}, its test split: \nCTRATEValid{} chest CT volumes of \nCTRATEValidPatients{} patients.
Following fVLM~\cite{shui2025largescalefinegrainedvisionlanguagepretraining} and COLIPRI~\cite{wald2026comprehensivelanguageimagepretraining3d}, we exclude medical material and lymphadenopathy from its \nColsCTRATE{} official labels, leaving \nColsCTRATECommon{}; lymphadenopathy is also semantically ambiguous in reports~\cite{stock2026evaluating}.
\textbf{TriALS-Report}~\cite{trials_challenge,elbakry2026multicenterbenchmarkabdominaldisease}: \nTriALS{} non-contrast abdominal test CTs from two centres with \nColsTriALS{} findings (\cref{supp:sec-testsets}), labelled by its authors' LLM from the report of the same patient's contrast-enhanced scan.
\textbf{CancerVerse}~\cite{LiWen_CancerVerse_MICCAI2026}: %
one finding, cancer, in each of the \nCVOrgans{} organs its expert tumour masks cover.
A scan is positive when its mask marks a malignant tumour in that organ, metastases included.
These masks are the set's released labels, drawn and reviewed by radiologists.
For all models, we removed every scan seen in training by our models or by TotalSegmentator, and merged duplicates, leaving \nCancerVerseTumour{} scans of \nCVPatients{} patients (\cref{supp:sec-budget}).
We also test on \extcohort{}, test-only for every model. Its data were fully anonymised before transfer to DKFZ under a formal data-sharing agreement, with the approval of the Ethics Committee of the Medical Faculty of the University of Bonn (reference 2024-306-BO).
Our LLM labels grade its reports on the Merlin authors' \nColsMerlin{} findings and the 10 CT-RATE labels that Merlin's list lacks.
On Merlin and CT-RATE reports, the same LLM agrees with the authors' labels (Cohen's $\kappa$ \extReaderKappa{} over the 40 findings; \cref{supp:sec-testsets}).
Gastric-X~\cite{lu2026gastric}, a public cohort of gastric-cancer patients from one Chinese hospital with English reports (\nScansGX{} scans), is graded with our LLM labels on the 52 findings of our Merlin labels (\nColsGX{} scored; \cref{supp:sec-testsets}).

\subsection{Baselines}
\label{sec:baselines}
We run \nBaselineRows{} baselines from \nBaselineFamilies{} released model families ourselves, each with its authors' resampling, intensity windowing and cropping.
Each model is prompted with its authors' wording.
The supplement compares each model's published AUROC with our evaluation of it on the protocol its paper reports (\cref{supp:repro}).
If the authors publish no wording for a finding, or if plain wording such as ``There is X.'' / ``There is no X.'' scores clearly higher on validation data, the model gets the plain wording instead.
This rule was fixed in advance; every choice and its exceptions are in \cref{supp:sec-baselines}.
The baselines that score per organ, RADAR, RADAR+, RADAR+ ft, Jolia and fVLM, and our ablation models get the structures of each finding from a table written by hand before any score; \method names them itself. The ablation models have no structure for anasarca (swelling of the whole body), so they score \nColsMerlinCommon{} of Merlin's \nColsMerlin{} findings.

\subsection{Evaluation protocol}
\label{sec:stats}
A finding is scored only if at least \nMinCell{} scans have it and at least \nMinCell{} do not.
If a model cannot score a finding on a scan, the scan is kept and gets the model's lowest score for the finding, a call that it is absent, so all models are scored on the same scans (\cref{supp:sec-nottuned}).
For \method this happens where it finds no mask of a structure, in up to \fillOursMax\,\% of the scan--finding pairs of a test set (RADAR family: up to \fillRadarMax\,\%); two findings it never answers score AUROC 50 in three test sets (anasarca on Merlin and on the Bonn cohort, uterine cancer on CancerVerse; \cref{supp:sec-nottuned}).
A test set's score is the macro AUROC over these findings, in percent; differences are in percentage points, computed before rounding.
Every difference between two models is paired: both are scored on the same bootstrap resamples of patients (\nBoot{} resamples), which gives a 95\,\% CI (percentile method); it covers the sampling of patients, not the variation between training runs.
The words for a difference were fixed before any test: ``ahead of'' when its CI lies above 0 and reaches past $+\claimMargin$ points, ``on par'' when it lies inside $\pm\claimMargin$ and includes 0, ``trails'' when it lies below 0 and reaches past $-\claimMargin$, and ``inconclusive'' otherwise (full rules, with more terms for edge cases: \cref{supp:sec-nottuned}).
Our models are single runs, except the ablation model (\ablRuns{} runs, with a run-to-run SD of \ablRefSD{} points) and five ablation rows shown as the mean of three runs: cells (c) and (d) of \cref{tab:ablation} and the three rows below the reference in \cref{tab:lookread}(a) (\cref{supp:seeds}); differences marked as three runs in the text compare three-run means; a difference ``adds'' when it is at least twice its standard error, widened by a run-to-run SD, and is ``small'' otherwise (\cref{supp:sec-nottuned}).

Each of our test-time choices (prompts, routing, phrases, mask source, thick-slice policy) was made on validation data or by a rule written before the test (plans: \cref{supp:sec-plans}).

\section{Results}
\label{sec:experiments}

\paragraph{State of the art: the highest mean AUROC over six test sets (\cref{tab:main})}
\phantomsection\label{sec:main}
\method has the highest mean macro AUROC over the six test sets, \aucMeanOurs{} against \aucMeanRADARpft{} for the strongest baseline, RADAR+ ft.
On the four test sets outside the training data (shaded in \cref{tab:main}), its mean is \aucMeanOutOurs{} against \aucMeanOutRADARpft{}; on the four with their authors' labels, \aucMeanFourOurs{} against \aucMeanFourRadFinder{} for RadFinder.
It is ahead of every baseline on Merlin, TriALS-Report and \extcohortThe{}, including RADAR+ ft on Merlin (\dMerFinRADARpft) and RADAR on TriALS-Report (\dTriFinRADAR).
On CT-RATE it is on par with NV-Reason-CT (\dCtrFinNVReason) and ahead of every other baseline.
On CancerVerse it is inconclusive against RADAR (\dCVFinRADAR), on Gastric-X against RADAR (\dGXFinRADAR) and RADAR+ ft (\dGXFinRADARpft), and ahead of the others.

\begin{table}[t]
  \centering
  \footnotesize
  \heattrue\heatfillfalse  %
  \setlength{\tabcolsep}{2.5pt}
  \newcommand{\rl}[1]{\,{\tiny\textcolor{black!55}{(#1)}}}
  \begingroup
  \renewcommand{\dauc}[3]{\dheat{#1}\makecell{\snum{#1}\\[-2.5pt]{\tiny[\snum{#2},\,\snum{#3}]}}}
  \begin{tabular*}{\linewidth}{@{\extracolsep{\fill}}lccc@{}}
    \toprule
    \multicolumn{4}{@{}l}{Merlin test, authors' labels, \nColsMerlinCommon{} of \nColsMerlin{} findings; c, d: mean of three runs}\\
    \midrule
    \textit{Macro AUROC (\%)} & \multicolumn{2}{c}{\textbf{Seg.\ pre-training}} & \\
    \cmidrule(lr){2-3}
    \textbf{Encoder start} & \textbf{no} & \textbf{yes} & \textbf{$\Delta$ seg.}\\
    \midrule
    Random weights        & \iaA\rl{a} & \iaC\rl{c} & \iaCA\\
    MAE (self-supervised) & \iaB\rl{b} & \iaD\rl{d} & \iaDB\\
    $\Delta$ MAE          & \iaBA      & \iaDC      & \\
    \bottomrule
  \end{tabular*}
  \endgroup

  \caption{\textbf{Encoder start for classification training.} Segmentation pre-training drives performance, adding \protect\noci{\iaCA} macro AUROC points from random weights and \protect\noci{\iaDB} on top of self-supervised MAE pre-training~\cite{harsy2026nnfoundation3dfoundationmodels}; the final model starts from segmentation alone (c), which needs only public data. All cells use the ablation training of \cref{sec:setup-training}. $\Delta$ row and column: the effect of each choice, paired, 95\,\% CI. \Cref{tab:lookread} starts from the best start with joint segmentation steps added (AUROC \ablRefAuc, the mean of \ablRuns{} runs, a small change; \cref{supp:jointshare}).  }
  \label{tab:ablation}
\end{table}

\begin{table}[t]
  \centering
  \footnotesize
  \heattrue\heatfillfalse
  \renewcommand{\cifont}{\tiny}
  \setlength{\tabcolsep}{1.5pt}
  \newcommand{\blk}[1]{\multicolumn{5}{@{}l}{\textbf{#1}}\\}
  \newcommand{\sub}[1]{\multicolumn{5}{@{}l}{\scriptsize\textit{#1}}\\}
  \newcommand{\gr}[1]{#1}
  \newcommand{\tw}{\rlap{$^{\dagger}$}}
  \newcommand{\fin}{\rlap{$^{\star}$}}
  \settowidth{\dimen0}{\tiny\,[+8.7,\,+10.2]}\edef\ciw{\the\dimen0}%
  \renewcommand{\ci}[2]{\makebox[\ciw][l]{\tiny\,[\snum{#1},\,\snum{#2}]}}%
  \newcommand{\rf}{\textit{ref.}\makebox[\ciw]{}}%
  \begin{tabular*}{\linewidth}{@{\extracolsep{\fill}}lllcr@{}}
    \toprule
    \textbf{Encoder sees} & \textbf{Score over} & \textbf{Token weights} & \textbf{AUROC} & \multicolumn{1}{c@{}}{\textbf{$\Delta$}}\\
    \midrule
    \blk{(a) From the mask to the final design; $\Delta$ to the row above}
    mask & mask & mean & \ablRefAuc & \rf\\
    \gr{mask} & \gr{mask} & attention & \lpMaskLearnAuc & \lpMaskGainDref\\
    window & \gr{mask} & \gr{attention} & \aoOursAuc & \aoMlearnD\\
    \gr{window}\fin & window & \gr{attention} & \awWinAuc & \awWinVsMaskD\\
    \midrule
    \blk{(b) Context the encoder sees; $\Delta$ to the reference}
    box & \gr{mask} & \gr{mean} & \roBoxPoolMaskAuc & \roBoxPoolMaskDref\\
    cube $192^3$ at mask & \gr{mask} & \gr{mean} & \roCubeOneNinetyTwoAuc & \roCubeOneNinetyTwoDref\\
    cube $256^3$ at mask & \gr{mask} & \gr{mean} & \roCubeTwoFiftySixAuc & \roCubeTwoFiftySixDref\\
    window, no margin & \gr{mask} & \gr{mean} & \roCubeAdaptAuc & \roCubeAdaptDref\\
    \midrule
    \blk{(c) Resolution coarser than native; $\Delta$ to the reference}
    mask at 2\,mm & \gr{mask} & \gr{mean} & \roIsoAuc & \roIsoDref\\
    scan at 2\,mm & \gr{mask} & \gr{mean} & \roScanPoolMaskAuc & \roScanPoolMaskDref\\
    scan, resized & \gr{mask} & \gr{mean} & \roScanResizeAuc & \roScanResizeDref\\
    \midrule
    \blk{(d) Score over the whole box; $\Delta$ to the reference}
    box & box & \gr{mean} & \lpBoxMeanAuc & \lpBoxDref\\
    box & box & attention & \lpBoxLearnAuc & \lpBoxVsMaskDref\\
    \midrule
    \blk{(e) Simulated segmentation failure; $\Delta$ to the row above}
    \sub{15 findings, each at its own structure, then at a neighbouring one:}
    own window\fin & own window & attention & \anOwnWin & \\
    neighbour window & its mask & attention & \anMaskAuc & \\
    neighbour window\fin & its window & attention & \anWinAuc & \anWinD\\
    \bottomrule
  \end{tabular*}
  \caption{\textbf{Context, resolution and scoring.} A window around the structure at native resolution gives the encoder both context and resolution. Scoring over the whole window, the final design ($\star$), changes AUROC by \protect\noci{\awWinVsMaskD} when a finding is scored in its own structure's window (a), and adds \protect\noci{\anWinD} when a failed segmentation is mimicked by scoring it in a neighbouring structure's window (e). All rows use the ablation training of \cref{sec:setup-training} (Merlin only, batch \nAblBatch, TotalSegmentator masks), scored on the Merlin test set (\nColsMerlinCommon{} findings). The reference (\textit{ref.}) is the ablation model, the mean of its \ablRuns{} training runs, and the next three rows of (a) are means of three runs (\cref{supp:seeds}); $\Delta$: paired difference on the same scans, 95\,\% CI, to the row each block names. Box: the mask's bounding box; window, no margin: our window (\cref{sec:method-encoder}) without its \winMargin{} margin, so the box kept between \winMin{} and \cropClamp{} voxels per axis; scan, resized: to \scanResizeVox{} voxels per side.     }
  \label{tab:lookread}
\end{table}

\paragraph{Segmentation pre-training makes image features diagnostic (\cref{tab:ablation})}
\phantomsection\label{sec:drivers}
Segmentation pre-training drives performance: from random weights it adds \noci{\iaCA}, and on top of the self-supervised start \noci{\iaDB}.
Self-supervision alone has a small effect; followed by segmentation, it gives the best start, by a small margin ($\Delta$ MAE in \cref{tab:ablation}). The self-supervised checkpoint was pre-trained with a linear patch embedding and without per-layer scaling factors, so only its transformer blocks carry over: our encoder's convolutional patch embedding and its scaling factors start untrained, and the measured effect is that of this partial transfer.
The gain from segmentation pre-training on top of the self-supervised start is largest for lesion and texture findings (\ftGainL), smaller for findings defined by a structure's size or overall density, such as an enlarged spleen or a fatty liver (\ftGainS), and smallest for findings outside the structure they are asked on or between structures, such as ascites or a hiatal hernia (\ftGainC; \cref{supp:types}).
Findings with their own masks in the segmentation data, such as renal cysts, gain only \noci{\ftGainCtrT} more than the others.

The joint segmentation steps cost no measurable classification accuracy. Added to the best start of \cref{tab:ablation} (cell d, \iaD), they give the ablation model (\ablRefAuc, the mean of its \ablRuns{} runs, a change of \ablRefDd). The final design ($\star$ in \cref{tab:lookread}) scores \awcJointD{} higher with the joint steps than without them (three runs each; a small difference, \cref{supp:seeds}).
Without them, the encoder loses its segmentation ability (Dice \segValNoJoint{} against \segValOurs{} on the segmentation validation split, \cref{supp:jointshare}), and a second network would have to draw the masks.
With them, the final model keeps the segmentation quality of its start (a change of \noci{\dGbFinStartHO} Dice points over \nGbHeldOut{} held-out segmentation test sets, \cref{supp:segkept}).

\newcommand{\attnfigure}{\begin{figure*}[t]
  \centering
  \includegraphics[width=\textwidth]{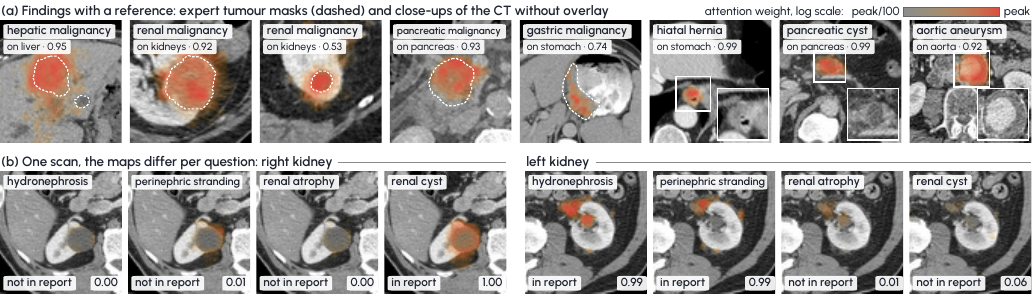}
  \caption{\textbf{Where a score looks.} The final model's weights $a_i$ of \cref{eq:readout}, on one axial slice, part of the window the model reads (selected examples; token weights upsampled and smoothed for display; in (a) one colour scale per tile). (a) Findings with a reference: CancerVerse validation tumours with the expert mask (dashed), and findings stated in Merlin validation reports with a close-up (white box) of the CT placed by us. (b) One Merlin validation scan whose report states a right renal cyst and left hydronephrosis with perinephric stranding, the same four findings asked for each kidney, on one colour scale: the maps differ per question, and the score follows the named kidney. The weight typically gathers on the finding, as measured on the CancerVerse validation tumours of four organs (\cref{supp:sec-attn}). }
  \label{fig:attention}
\end{figure*}}
\attnfigure
\paragraph{A native-resolution window around the structure beats the mask alone and the whole scan (\cref{tab:lookread})}

(a) Three changes turn the reference, which uses a plain mean over the mask's tokens, into the final design. The attention weights of \cref{eq:readout} in place of the mean change AUROC by \noci{\lpMaskGainDref}; letting the encoder also see the window around the structure adds a further \noci{\aoMlearnD}; scoring over all tokens of the window instead of the mask's then changes AUROC by \noci{\awWinVsMaskD} (next paragraph).
\begin{table}[t]
  \centering
  \footnotesize
  \renewcommand{\cifont}{\tiny}
  \setlength{\tabcolsep}{2pt}
  \heattrue\heatfillfalse  %
  \begin{tabular}{@{}lc@{}}
    \toprule
    \textbf{Wrong prompt} & \textbf{Right prompt ahead by}\\
    \midrule
    Same finding, another organ (mean)     & \grDropF\\
    \quad its window holds ${\geq}\,90\,\%$ of the right organ & \grDropInF\\
    \quad its window holds ${<}\,10\,\%$ of it & \grDropOutF\\
    Same, on CancerVerse (mean)            & \grCVDropF\\
    Other findings' prompts, same organ    & \grMarginF\\
    \bottomrule
  \end{tabular}
  \caption{\textbf{Does the score follow the prompt?} AUROC of the final model for each finding with the right prompt minus with a wrong one, in AUROC points (95\,\% CI): the same finding asked about another organ, or the prompts of the other findings on its organ asked instead. The right prompt is ahead in every row. Merlin test, \nFoldFindings{} findings with an organ of their own; the CancerVerse row on CancerVerse test.  \cref{supp:grounding}.}
  \label{tab:grounding}
\end{table}

(b) Here only the encoder's input grows; the score stays a plain mean over the mask. Context helps once it reaches beyond the structure's bounding box: the box itself changes AUROC by only \noci{\roBoxPoolMaskDref}, while cubes of $192^3$ and $256^3$ voxels around the structure add \noci{\roCubeOneNinetyTwoDref} and \noci{\roCubeTwoFiftySixDref}. Our window without its margin adds \noci{\roCubeAdaptDref}, as much as the $256^3$ cube (\noci{\roCubeAdaptVsTwoFiftySixD} against it): the gain comes from enough context around the structure, not from sizing the window to it.
(c) The whole scan trades resolution for context; a native-resolution window keeps both.
At 2\,mm resolution, the mask alone scores lower (\noci{\roIsoDref}).
Providing the encoder with the whole scan at 2\,mm only recovers this loss: it scores level with the reference (\noci{\roScanPoolMaskDref}).
The whole scan resized to \scanResizeVox{} voxels per side, the input of several scan-level models, also scores level with the reference (\noci{\roScanResizeDref}).
(d) Scoring over more than the mask needs the attention weights. With a plain mean over all tokens of the bounding box instead of the mask's, AUROC falls (\noci{\lpBoxDref}; wider boxes down to \noci{\roBoxFiveDref}, \cref{supp:sec-readout}), although the encoder sees the same box as in the first row of (b): tokens outside the structure dilute the mean.
With attention weights, the box scores as high as the reference (\noci{\lpBoxVsMaskDref}, that is \noci{\lpRescueD} over its plain mean).

\paragraph{Whole-window scoring trades a small AUROC drop for greater robustness to segmentation failures (\cref{tab:lookread}(a) and (e))}
When each finding is scored in its own structure's window, scoring over the whole window instead of the mask changes AUROC by \awWinVsMaskD{} on the authors' labels and \awWinVsMaskDrl{} on our LLM labels (52 findings, \cref{sec:panels}; three runs each).
To mimic a failed segmentation, we score a finding from the window of a neighbouring structure, which reaches \winMargin{} beyond the neighbour's mask (\cref{supp:sec-readout}). The 15 findings of the authors' labels that belong to one structure reach \anOwnWin{} when scored over their own window; from the neighbour's, \anMaskAuc{} when scored over its mask and \anWinAuc{} over the whole window (\noci{\anWinD}; on our LLM labels, with 36 such findings, \anWinDrl). From a structure too far away for its window to contain the finding, the whole window adds nothing (\anFarDrl, our LLM labels).
Small mask errors do far less harm: errors of 5 to 10\,mm lower the ablation model's macro AUROC by at most \dPertMaxShort{} (Merlin validation, \cref{supp:maskperturb}).
The final model's own masks and the structures an LLM names can both miss, so the final model scores over the whole window, a choice made on validation before this test (\cref{supp:sec-plans}).

\paragraph{Scores follow the named structure (\cref{tab:grounding})}
\phantomsection\label{sec:grounding}
A cyst in the kidney should not be reported for the liver (\cref{sec:intro}); \cref{tab:grounding} tests this with wrong prompts: each finding is asked about another organ, and with the prompts of the other findings on its organ (hydronephrosis for a renal cyst).
On Merlin test, naming the correct organ instead of another one raises the final model's AUROC by \noci{\grDropF} (\noci{\grCVDropF} on the CancerVerse test set). A finding's own prompt scores \noci{\grMarginF} higher than the prompts of the other findings on its organ, so the score is specific to the finding, not only to an abnormal organ.
This lead over another organ depends on what that organ's window shows. When it still contains the finding's own structure, the final model can still see the finding, and the correct organ's lead is smaller (\noci{\grDropInF}) than when it does not (\noci{\grDropOutF}). For the ablation model, which sees only the mask, it is alike in both cases (\noci{\grDropInM} and \noci{\grDropOutM}; \cref{supp:grounding}).
A score thus follows what the named structure brings into view: for the final model, the organ and its surroundings, the context that helps in \cref{tab:lookread}(a) and (e); \cref{fig:attention} shows the same on single scans.

\paragraph{Recognition largely carries over to structures held out of classification training; for held-out findings, the model notices an abnormal organ, not the finding (\cref{supp:hostruct,supp:openset})}
\phantomsection\label{sec:transfer}
The ablation model, retrained without \nHoStruct{} structures in any classification example, scores findings at them lower than the run trained on them (\hsDetDiff; the point estimate is within the margin of $-\hsMargin$ points set before the test, its CI crosses it) and tells such a structure from its neighbour within the margin, CI included (\hsLocDiff; our LLM labels; \cref{supp:hostruct}).
Retrained without some of the Merlin authors' findings in any training text, it still reaches \foldUnseen{} macro AUROC on these findings when asked for them by name, against \foldSeen{} when trained on them; a run that, like the final model, scores over the whole window behaves alike.
But the organ's other findings' prompts score it about as well (its own prompt scores only \foldMargin{} higher, an inconclusive difference; \cref{supp:openset}): the model notices that the organ is abnormal, not which finding it is.

\section{Conclusion}
\label{sec:conclusion}

We presented \method, a universal text-promptable classifier for 3D medical images that chooses for each finding where to look: it segments the structure where the finding would be seen and scores the finding in a window around its own mask, at native resolution.
Trained on public data alone, it reaches a mean macro AUROC of \aucMeanOurs{} over six test sets, against \aucMeanRADARpft{} for the strongest baseline, which trains mostly on private data.
Segmentation helps twice: its masks place the window, and segmentation pre-training makes the features diagnostic (\segGain{} points, \cref{tab:ablation}); a native-resolution window around the structure beats both the mask alone and the whole scan shrunk to a fixed grid (\cref{tab:lookread}).
The scores follow the prompt (\cref{tab:grounding}), and each can be checked: the mask shows when segmentation failed, and the token weights show where the score looks (\cref{fig:attention}).

\textbf{Limitations.} The model scores a finding only in the window around a structure it segments, so findings that no single structure holds remain hard.
For a finding left out of all training text, it notices that the organ is abnormal, but not which finding it is (\cref{sec:transfer}).
Classification is trained and tested on CT only, and we test whether a finding is present, not its severity or subtype, such as mild against severe or solid against part-solid lung nodules.
Further limits, including those of the test labels, are in \cref{supp:sec-limitations}.

Our results suggest that text-promptable segmentation models are a strong starting point for classification: %
a model that can outline structures and lesions can also learn to recognise the findings in them.
We see \method{} as a step towards foundation models for 3D medical imaging that, like a radiologist, let each question decide where to look.

\FloatBarrier
\label{body-end}
\section*{Acknowledgments}
This work was supported by the NCT Heidelberg Image Data Analysis Infrastructure (IDAI) and by the Helmholtz Association under the Helmholtz Foundation Model Initiative (HFMI), project ``The Human Radiome Project'' (THRP).
The authors thank the Gauss Centre for Supercomputing e.V.\ (GCS) for providing computing time on the Supercomputer JUPITER at the J\"ulich Supercomputing Centre via the John von Neumann Institute for Computing.
Maximilian Rokuss was supported by the Google PhD Fellowship Program.
Benjamin Hamm was funded by the Vector Stiftung.  %
Yannick Kirchhoff was funded by the Deutsche Forschungsgemeinschaft (DFG, German Research Foundation) -- 402688427 and supported by the Helmholtz Association under the joint research program ``HIDSS4Health -- Helmholtz Information and Data Science School for Health''.
Philipp Vollmuth is partially funded by an Else Kr\"oner Clinician Scientist Endowed Professorship from the Else Kr\"oner Fresenius Foundation (reference number: 2022\_EKCS.17).
\section*{LLM Usage Statement}
LLMs are part of the method: Qwen3-Embedding-4B~\cite{qwen3embedding} embeds the structure names and finding phrases, and Qwen3.5 models~\cite{qwen35} extract the labels of the training reports, name the structures of each finding, and label the relation between every two similar training phrases of a structure, which decides the added positives and hard negatives in training (\cref{sec:method-encoder,sec:method-readout,sec:method-rows,sec:setup-training}); gpt-oss-120b~\cite{gptoss} labels the reports of the two test sets without released labels and the Merlin reports used in ablations and for validation.
We also used Claude Opus 5.5 and Claude Fable 5.2 (Anthropic) as coding and writing assistants.
They contributed to the training, inference and benchmark code, to running and analysing experiments, to figures and tables, to checking related work and references, and to drafting and editing the text.
The authors directed the work, reviewed the code and text, verified all reported results against the raw outputs and take full responsibility for the content.
\nocite{10.1007/978-3-031-27420-6_1,10.1007/978-3-031-78198-8_28,ADAMS2022105817,adewole2023braintumorsegmentationbrats,aerts2014nsclc,akincidantonoli2025totalsegmentator,albertina2016tcgaluad,alexander2019desikan,alves2024panorama,alves2026artificial,An2020CTImages,andreassen2022automated,andreassen2023three,antonelli2021medical,armato2011lung,bagci2024cirrmri600,baid2021rsna,bakas2017advancing,bakas2021upenngbmdata,bakr2017nsclc,bao2025boston,bartnik_2024_12741586,bejarano2018head,bernard2018deep,betancourt_tarifa_2025_15192302,betancourttarifa2026panther,billot_synthseg_2023,bloch2015nci,bloch2015prostate,bolelli2026multi,bosch2015head,bouget2019semantic,bouget2021mediastinal,campello2021multi,cepeda2023rhuhgbm,chu2025deep,chu2025paired,clark2013cancer,colorectal-liver-metastases,cptac2018hnscc,cuocolo2021deep,cuocolo2021quality,daniels2024standard,deng2024ctspine1klargescaledatasetspinal,deverdier20242024braintumorsegmentation,ding2023aligning,dorent2023crossmoda,enhancepet1_ferrara2025sharing,enhancepet2_shiyamsundar2022fully,erickson2016cancer,ferreira2024lndb,galimzianova2016stratified,GAO2023BayeSeg,garrucho2025large,gatidis2022fdgpet,gibson2018automatic,glocker2013vertebrae,gross_2023_8179129,he2020dense,he2021meta,heller2019kits19,heller2021state,heller2023kits21,hernandez2022isles,hongsheng_li_2020_3718885,hssayeni2020ctich,hssayeni2020ctichdata,idris2024lnqdata,ikram2015rotterdam,image_ALPACA,imran2026aortaseg,imran2026multi,instance22,jakob_wasserthal_2026_22688904,jaus2023towards,jha2025large,ji2022amos,jin2024ribseg,jin2025aortic,jones2020cohort,juvekar2023reminddata,kadish2009rationale,kanwar2023stress,karargyris2023federated,karim2018algorithms,kazerooni2024braintumorsegmentationpediatrics,kazerooni2024bratspeds,kinahan2019acrin6685,kiser2020plethoradata,kuestner2025longitudinal,kuijf2019standardized,kuijf2024mr,labella2023bratsmen,labella2024bratsmenrt,lalande2020emidec,lalande2022deep,lambert2020segthor,Landman2015MALBCV,lesjak2018novel,li2010line,li2020atrial,li2021atrialgeneral,li2022atrialjsqnet,li2022hematoma,li2022human,li2022ispy2,li2022medical,li2025npcmri,liao2023comprehensive,lidc,liebl2021computed,liew2021atlasr20,liew2022large,lisa2025challenge,litjens2014evaluation,litjens2015prostate,litjens2017prostatex,Liu2020PelvicSegmentation,LLD-MMRI,lndb,loffler2020vertebral,lumetti2026toothfairy3,luo2022word,luo2023efficient,luo2023segrap2023,Ma-2021-AbdomenCT-1K,ma2021toward,macdonald2023duke,maier2015extra,maier2017isles,marcus2007open,martinisla2023deep,masoudi2018new,Mayer2024,mayer2024type,MedSAM2,medseg2021liversegments,medseg2022ventricles,medseg_database,menze2015multimodal,moawad2023brain,molinuevo2016alfa,ms_flair_muslim2022brain,mullerfranzes2025european,muv2025quadrahc,nan2023fuzzy,nan2024hunting,newitt2016multi,newitt2016single,newitt2021acrin,nyholm2018goldatlas,pan2024umd,pedano2016cancer,pedrosa2019lndb,pepe2020detection,pieper2024spinemets,pollard2026physionet,qin2019airwaynet,qiu2023myops,quinton2023tumour,radcure,Radl2022,radl2022avt,raudaschl2017evaluation,reasat2024mstt,ribfracchallenge2025,ribfracclinical2020,rister2019ctorgdata,rokuss2025divide,roth2015ctlymphnodesdata,roth2015deeporgan,roth2016data,roth2022rapid,rozenfeld2023annotations,rozenfeld2023cptac,saha2021dynamic,seff2015leveraging,Sekuboyina_2021,shao2011laparoscopic,shao2012precise,shapey2021vsseg,simpson2019large,ski10,smith2015national,soler20103d,Song2025,song2025domain,sudre2024valdo,suinesiaputra2014collaborative,sun2023self,tillin2012southall,ToothFairy3_2024IEEEACCESS,ToothFairy3_2025CVPR,topcowchallenge,vallieres2015sarcoma,vallieres2017headneck,vandergraaf2024lumbar,wahid_2024_11199559,wald2025openmind,wang2022extremecardiacmrianalysis,wang2023braintrgammaknife,wang2026extreme,wasserthal2023totalsegmentator,wasserthal_2026_22688334,wee2020rider,wijethilake2025deep,wolterink2016evaluation,wu2022minimizing,xiong2021global,xu2016evaluation,xu2020imagechd,yan2018deeplesion,yang2021ribseg,yang2026topbrain,yao2021imagetbad,yaseen2025muglioma,yu2022break,zeng2023imagecas,zhang2022cfda,zhang2022cyclemix,zhang2022trainbatch1,zhang2022trainbatch2,zhang2023multi,zhang2024large,Zhao2015_RiderLungCT,zheng2021alleviating,zheng2024automatic,zhong2025mre,Zhuang2016MSMMA,zhuang2016multivariate,Zhuang2019MvMM,zhuang2024mrisegmentator,zhuang2025mrisegmenter}
{
    \small
    \bibliographystyle{ieeenat_fullname}
    \bibliography{main}
}

\clearpage
\maketitlesupplementary
\noindent In this supplement, sections are lettered and tables and figures numbered S1, S2, \dots; all other numbers, citations included, refer to the main paper and its reference list.
\par\smallskip\noindent{\footnotesize\begin{tabular*}{\linewidth}{@{}l@{\hspace{1em}}l@{\extracolsep{\fill}}r@{}}
\ref{supp:sec-model} & \nameref{supp:sec-model}: data, data budget, inference and training cost & \pageref{supp:sec-model}\\
\ref{supp:sec-protocol} & \nameref{supp:sec-protocol}: test sets, baselines, rules, plans & \pageref{supp:sec-protocol}\\
\ref{supp:sec-results} & \nameref{supp:sec-results}: notes to \cref{tab:main}, AUPRC, per finding & \pageref{supp:sec-results}\\
\ref{supp:sec-ablations} & \nameref{supp:sec-ablations}: setup, components, held-out tests & \pageref{supp:sec-ablations}\\
\ref{supp:sec-limits} & \nameref{supp:sec-limits} & \pageref{supp:sec-limits}\\
\ref{supp:sec-related} & \nameref{supp:sec-related} & \pageref{supp:sec-related}\\
\ref{supp:sec-seeds} & \nameref{supp:sec-seeds}; datasets and licences (\cref{supp:datasets_cls}) & \pageref{supp:sec-seeds}
\end{tabular*}}

\appendix
\crefalias{section}{appendix}\crefalias{subsection}{subappendix}\crefalias{subsubsection}{subsubappendix}
\raggedbottom  %
\makeatletter
\newcommand{\suppclearpage}{\clearpage\global\@colroom\@colht\global\vsize\@colroom}
\makeatother
\renewcommand{\dblfloatpagefraction}{0.80}
\setcounter{table}{0}\renewcommand{\thetable}{S\arabic{table}}\renewcommand{\theHtable}{S\arabic{table}}
\setcounter{figure}{0}\renewcommand{\thefigure}{S\arabic{figure}}\renewcommand{\theHfigure}{S\arabic{figure}}

\section{Model and training}
\label{supp:sec-model}
This section describes how the training data are made (\cref{supp:sec-data}), what each model trained on and could have seen (\cref{supp:sec-budget}), and what inference and training cost (\cref{supp:sec-arch}). The report--CT datasets, with their licences and links, are listed in \cref{supp:datasets_cls} at the end of this supplement.

\subsection{Training data}
\label{supp:sec-data}

\paragraph{Segmentation data}
The segmentation start, the segmentation model that the final model starts from, learns from the \nSegStartPairs{} image--mask pairs of \nSegStartSources{} public datasets in \cref{supp:datasets_seg_1,supp:datasets_seg_2}, almost all CT and MR (the caption of \cref{supp:datasets_seg_1} counts the others).
\begin{table*}[t]  %
\centering
\scriptsize
\resizebox{\textwidth}{!}{%
\begin{tabular}{lrrlll}
\toprule
Name & Images & Categories & Modality & Target & Link \\
\midrule
Decathlon Task 2 \cite{simpson2019large,antonelli2021medical} & 19 & 1 & MRI & Left Atrium & \url{http://medicaldecathlon.com} \\
Decathlon Task 3 \cite{simpson2019large,antonelli2021medical} & 124 & 2 & CT & Liver, L. Tumor & \url{http://medicaldecathlon.com} \\
Decathlon Task 4 \cite{simpson2019large,antonelli2021medical} & 247 & 2 & MRI & Hippocampus & \url{http://medicaldecathlon.com} \\
Decathlon Task 5 \cite{simpson2019large,antonelli2021medical} & 30 & 3 & MRI & Prostate & \url{http://medicaldecathlon.com} \\
Decathlon Task 6 \cite{simpson2019large,antonelli2021medical} & 59 & 1 & CT & Lung Cancer & \url{http://medicaldecathlon.com} \\
Decathlon Task 7 \cite{simpson2019large,antonelli2021medical} & 266 & 2 & CT & Pancreas, P. Tumor & \url{http://medicaldecathlon.com} \\
Decathlon Task 8 \cite{simpson2019large,antonelli2021medical} & 287 & 2 & CT & Hepatic Vessel, H. Tumor & \url{http://medicaldecathlon.com} \\
Decathlon Task 9 \cite{simpson2019large,antonelli2021medical} & 38 & 1 & CT & Spleen & \url{http://medicaldecathlon.com} \\
Decathlon Task 10 \cite{simpson2019large,antonelli2021medical} & 119 & 1 & CT & Colon Cancer & \url{http://medicaldecathlon.com} \\
ISLES2015 \cite{maier2017isles,maier2015extra} & 26 & 1 & MRI & Stroke Lesions & \url{http://www.isles-challenge.org/ISLES2015} \\
BTCV \cite{Landman2015MALBCV} & 28 & 13 & CT & 13 Abdominal Organs & \url{https://www.synapse.org/Synapse:syn3193805/wiki/217789} \\
RibSeg \cite{jin2024ribseg,yang2021ribseg,ribfracchallenge2025,ribfracclinical2020} & 629 & 25 & CT & Ribs & \url{https://ribfrac.grand-challenge.org} \\
AortaSeg24 \cite{imran2026multi,imran2026aortaseg} & 47 & 23 & CT & Aorta & \url{https://aortaseg24.grand-challenge.org} \\
LIDC \cite{lidc} & 985 & 1 & CT & Lung Lesion & \url{https://www.cancerimagingarchive.net/collection/lidc-idri} \\
CTPelvic1k \cite{Liu2020PelvicSegmentation,smith2015national,simpson2019large,antonelli2021medical,heller2021state,heller2019kits19} & 1,055 & 3 & CT & Pelvic Bones & \url{https://github.com/MIRACLE-Center/CTPelvic1K} \\
Promise \cite{litjens2014evaluation} & 47 & 1 & MRI & Prostate & \url{https://zenodo.org/records/8026660} \\
Duke Liver \cite{macdonald2023duke} & 294 & 1 & MRI & Liver & \url{https://zenodo.org/records/7774566} \\
ACDC \cite{bernard2018deep} & 190 & 3 & MRI & Cardiac Structures & \url{https://www.creatis.insa-lyon.fr/Challenge/acdc} \\
AbdOrgSegm \cite{gibson2018automatic,roth2016data,roth2015deeporgan,clark2013cancer,xu2016evaluation,Landman2015MALBCV} & 56 & 8 & CT & Abdominal Organs & \url{https://zenodo.org/records/1169361} \\
OpenMind Tissue \cite{wald2025openmind,billot_synthseg_2023} & 3,619 & 32 & CT, MRI & Brain Structures & \url{https://github.com/BBillot/SynthSeg} \\
StructSeg Task 1 \cite{hongsheng_li_2020_3718885} & 47 & 24 & CT & Head and Neck Structures & \url{https://structseg2019.grand-challenge.org} \\
StructSeg Task 2 \cite{hongsheng_li_2020_3718885} & 47 & 1 & CT & Nasopharynx Cancer & \url{https://structseg2019.grand-challenge.org} \\
StructSeg Task 3 \cite{hongsheng_li_2020_3718885} & 47 & 6 & CT & Thoracic Structures & \url{https://structseg2019.grand-challenge.org} \\
StructSeg Task 4 \cite{hongsheng_li_2020_3718885} & 47 & 1 & CT & Lung Tumor & \url{https://structseg2019.grand-challenge.org} \\
COVID-19-20 \cite{roth2022rapid,An2020CTImages,clark2013cancer} & 189 & 1 & CT & Covid & \url{https://covid-segmentation.grand-challenge.org/COVID-19-20} \\
SegTHOR \cite{lambert2020segthor} & 38 & 4 & CT & Heart, Aorta, Trachea, Esophagus & \url{https://competitions.codalab.org/competitions/21145} \\
ISLES2022 \cite{hernandez2022isles} & 237 & 1 & MRI & Stroke Lesion & \url{https://zenodo.org/records/7153326} \\
LGGMRISeg \cite{pedano2016cancer} & 313 & 1 & MRI & Brain Tumor & \url{https://www.kaggle.com/datasets/mateuszbuda/lgg-mri-segmentation/data} \\
NIH-Pan \cite{roth2016data} & 77 & 1 & CT & Pancreas & \url{https://wiki.cancerimagingarchive.net/display/Public/Pancreas-CT} \\
M-CRIB \cite{alexander2019desikan} & 10 & 100 & MRI & Neonatal Brain Atlas & \url{https://osf.io/4vthr} \\
CAP \cite{kadish2009rationale,suinesiaputra2014collaborative,li2010line} & 1,609 & 1 & MRI & Left Ventricle & \url{https://www.cardiacatlas.org/lv-segmentation-challenge} \\
AtriaSeg2018 \cite{xiong2021global} & 146 & 2 & MRI & Left Atrium & \url{https://www.cardiacatlas.org/atriaseg2018-challenge/atria-seg-data} \\
Spine-Mets \cite{pieper2024spinemets} & 52 & 17 & CT & Vertebrae & \url{https://www.cancerimagingarchive.net/collection/spine-mets-ct-seg} \\
VerSe2019 \cite{loffler2020vertebral,liebl2021computed,Sekuboyina_2021} & 152 & 26 & CT & Vertebrae & \url{https://osf.io/jtfa5} \\
VerSe2020 \cite{loffler2020vertebral,liebl2021computed,Sekuboyina_2021,glocker2013vertebrae} & 203 & 25 & CT & Vertebrae & \url{https://verse2020.grand-challenge.org} \\
WMHSegChallenge \cite{kuijf2019standardized} & 152 & 1 & MRI & White Matter Hyperintensities & \url{https://dataverse.nl/dataset.xhtml?persistentId=doi:10.34894/AECRSD} \\
NCI-ISBI-Prostate \cite{bloch2015nci,litjens2015prostate,bloch2015prostate} & 75 & 3 & MRI & Prostate Zones & \url{http://doi.org/10.7937/K9/TCIA.2015.zF0vlOPv} \\
OASIS \cite{marcus2007open} & 414 & 3 & MRI & Brain Regions & \url{https://sites.wustl.edu/oasisbrains/home/oasis-1} \\
BraTS24 Task 2 Africa \cite{karargyris2023federated,adewole2023braintumorsegmentationbrats} & 171 & 3 & MRI & Brain Tumor & \url{https://www.synapse.org/Synapse:syn53708249/wiki/627501} \\
BraTS24 Task 3 Meningioma \cite{karargyris2023federated,labella2024bratsmenrt} & 475 & 1 & MRI & Brain Tumor & \url{https://www.synapse.org/Synapse:syn53708249/wiki/627503} \\
BraTS24 Task 4 Brain Metastases \cite{karargyris2023federated,moawad2023brain} & 1,931 & 3 & MRI & Brain Metastases & \url{https://www.synapse.org/Synapse:syn53708249/wiki/627504} \\
BraTS24 Task 5 Pediatric \cite{karargyris2023federated,kazerooni2024bratspeds} & 1,019 & 4 & MRI & Brain Tumor & \url{https://www.synapse.org/Synapse:syn53708249/wiki/627505} \\
BraTS24 Task 6 Generalizability \cite{karargyris2023federated,baid2021rsna,menze2015multimodal,bakas2017advancing,labella2023bratsmen,moawad2023brain,adewole2023braintumorsegmentationbrats,kazerooni2024braintumorsegmentationpediatrics} & 4,028 & 3 & MRI & Brain Tumor & \url{https://www.synapse.org/Synapse:syn53708249/wiki/627506} \\
LNQ2023 \cite{idris2024lnqdata} & 95 & 1 & CT & Mediastinal Lymph Nodes & \url{https://lnq2023.grand-challenge.org/data} \\
MediaLymph \cite{bouget2019semantic} & 14 & 1 & CT & Mediastinal Lymph Nodes & \url{https://github.com/dbouget/ct_mediastinal_structures_segmentation} \\
MediaStruct \cite{bouget2019semantic} & 10 & 12 & CT & Mediastinal Structures & \url{https://github.com/dbouget/ct_mediastinal_structures_segmentation} \\
CT Lymph Nodes \cite{roth2015ctlymphnodesdata,seff2015leveraging,bouget2021mediastinal} & 166 & 1 & CT & Mediastinal Lymph Nodes & \url{https://www.cancerimagingarchive.net/collection/ct-lymph-nodes} \\
MAMA MIA \cite{garrucho2025large,newitt2016multi,newitt2016single,li2022ispy2,saha2021dynamic,newitt2021acrin} & 2,987 & 1 & MRI & Breast Tumor & \url{https://www.synapse.org/Synapse:syn60868042/wiki/628716} \\
ATM2022 \cite{zhang2023multi,zhang2022cfda,zheng2021alleviating,yu2022break,qin2019airwaynet,lidc,armato2011lung,zhang2022trainbatch1,zhang2022trainbatch2} & 266 & 1 & CT & Airway Tree & \url{https://atm22.grand-challenge.org} \\
Atlas Bourgogne \cite{quinton2023tumour} & 57 & 2 & MRI & Liver, Tumor & \url{https://atlas-challenge.u-bourgogne.fr} \\
Couinaud \cite{simpson2019large,antonelli2021medical} & 183 & 8 & CT & Liver Segments & \url{https://www.kaggle.com/datasets/louisgv/couinaud-liver-segmentation} \\
MMs \cite{campello2021multi,martinisla2023deep} & 285 & 3 & MRI & Cardiac Structures & \url{https://www.ub.edu/mnms} \\
Emidec \cite{lalande2020emidec,lalande2022deep} & 95 & 4 & MRI & Cardiac Structures & \url{https://emidec.com} \\
Kipa22 \cite{he2021meta,he2020dense,shao2011laparoscopic,shao2012precise} & 66 & 4 & CT & Kidney, Vessel, Tumor & \url{https://kipa22.grand-challenge.org} \\
MrBrains18 \cite{kuijf2024mr} & 85 & 9 & MRI & Brain Structures & \url{https://mrbrains18.isi.uu.nl/index.html} \\
OrCaScore \cite{wolterink2016evaluation} & 30 & 3 & CT & Heart Calcifications & \url{https://orcascore.grand-challenge.org} \\
Parse22 \cite{luo2023efficient,chu2025deep} & 95 & 1 & CT & Pulmonary Artery & \url{https://parse2022.grand-challenge.org/Parse2022} \\
PDDCA \cite{raudaschl2017evaluation,bosch2015head} & 44 & 9 & CT & Head and Neck Structures & \url{https://www.imagenglab.com/newsite/pddca} \\
Aortic Dissection \cite{Mayer2024,mayer2024type} & 37 & 2 & CT & True and False Aortic Lumen & \url{https://figshare.com/ndownloader/articles/22269091/versions/1} \\
ProstateEdgeCases \cite{kanwar2023stress} & 124 & 5 & CT & Bladder, Prostate, Rectum & \url{https://doi.org/10.7937/QSTF-ST65} \\
SKI10 \cite{ski10} & 95 & 4 & MRI & Cartilage, Bone & \url{https://ski10.grand-challenge.org} \\
Spider \cite{vandergraaf2024lumbar} & 368 & 19 & MRI & Lumbar Spine & \url{https://zenodo.org/records/10159290} \\
VALDO Task 2 \cite{sudre2024valdo,ikram2015rotterdam,tillin2012southall,jones2020cohort,molinuevo2016alfa} & 68 & 1 & MRI & Cerebral Microbleed & \url{https://valdo.grand-challenge.org/Task2} \\
BONBID-HIE \cite{bao2025boston} & 84 & 1 & MRI & Brain Lesion & \url{https://zenodo.org/records/10602767} \\
UPENN-GBM (skull-stripped) \cite{bakas2021upenngbmdata} & 563 & 3 & MRI & Brain Edema and Tumor & \url{https://www.cancerimagingarchive.net/collection/upenn-gbm} \\
UPENN-GBM (not skull-stripped) \cite{bakas2021upenngbmdata} & 563 & 3 & MRI & Brain Edema and Tumor & \url{https://www.cancerimagingarchive.net/collection/upenn-gbm} \\
LNDb \cite{pedrosa2019lndb,lndb,ferreira2024lndb} & 224 & 1 & CT & Lung Nodule & \url{https://lndb.grand-challenge.org} \\
ReMIND \cite{juvekar2023reminddata} & 202 & 1 & MRI & Brain Resection & \url{https://www.cancerimagingarchive.net/collection/remind} \\
ProstateX \cite{litjens2017prostatex,cuocolo2021quality,cuocolo2021deep} & 133 & 2 & MRI & Prostate Tumor & \url{https://www.cancerimagingarchive.net/collection/prostatex} \\
Prostate158 (ADC) \cite{ADAMS2022105817} & 178 & 1 & MRI & Prostate Tumor & \url{https://zenodo.org/records/6481141} \\
Prostate158 (T2) \cite{ADAMS2022105817} & 168 & 2 & MRI & Prostate Zones & \url{https://zenodo.org/records/6481141} \\
RiderLungCT \cite{Zhao2015_RiderLungCT,wee2020rider} & 55 & 1 & CT & Lung Cancer & \url{https://www.cancerimagingarchive.net/collection/rider-lung-ct} \\
LiverMets \cite{colorectal-liver-metastases} & 162 & 4 & CT & Liver Metastases & \url{https://doi.org/10.7937/QXK2-QG03} \\
HippocampusSubfield \cite{chu2025paired} & 19 & 14 & MRI & Hippocampus Structures & \url{https://plus.figshare.com/ndownloader/articles/26075713/versions/1} \\
MRE Bowel \cite{zhong2025mre} & 108 & 10 & MRI & Bowel Segments & \url{https://zenodo.org/records/13839321} \\
PANORAMA \cite{alves2026artificial,alves2024panorama,simpson2019large,antonelli2021medical} & 457 & 6 & CT & Pancreas Structures & \url{https://panorama.grand-challenge.org} \\
TOM500 \cite{Song2025} & 475 & 9 & MRI & Eye Structures & \url{https://springernature.figshare.com/ndownloader/files/49499655} \\
WAW-TACE \cite{bartnik_2024_12741586} & 108 & 1 & CT & Hepatocellular Carcinoma & \url{https://zenodo.org/records/12741586} \\
LiverHccSeg \cite{gross_2023_8179129,erickson2016cancer} & 32 & 2 & MRI & Liver, Hepatocellular Carcinoma & \url{https://zenodo.org/records/8179129} \\
Enhance-PET \cite{enhancepet1_ferrara2025sharing,enhancepet2_shiyamsundar2022fully,gatidis2022fdgpet} & 1,572 & 132 & CT & Whole Body Organs & \url{https://github.com/ENHANCE-PET/MOOSE} \\
LLD-MMRI \cite{LLD-MMRI,MedSAM2} & 3,948 & 1 & MRI & Liver Lesion & \url{https://huggingface.co/datasets/wanglab/LLD-MMRI-MedSAM2} \\
AIIB23 \cite{nan2023fuzzy,nan2024hunting,li2022human} & 114 & 1 & CT & Airway & \url{https://codalab.lisn.upsaclay.fr/competitions/13238} \\
BTCV-Cervix \cite{Landman2015MALBCV} & 28 & 4 & CT & Pelvic Organs & \url{https://www.synapse.org/Synapse:syn3193805/wiki/217752} \\
\bottomrule
\end{tabular}%
}
\caption{\textbf{Training data of the segmentation start, part 1.} The \nSegStartSources{} public sources and their \nSegStartPairs{} image--mask pairs. Images: our image--mask pairs per source; Categories: the number of label names; Modality: the one our model trained on (besides CT and MR: 1,691 PET, 507 cone-beam CT and 74 cryosection pairs); then targets and access links.}
\label{supp:datasets_seg_1}
\end{table*}

\begin{table*}[t]  %
\centering
\scriptsize
\resizebox{\textwidth}{!}{%
\begin{tabular}{lrrlll}
\toprule
Name & Images & Categories & Modality & Target & Link \\
\midrule
CARE25-MyoPS \cite{Zhuang2019MvMM,qiu2023myops,ding2023aligning} & 426 & 5 & MRI & Cardiac Structures, Edema, Scars & \url{https://zmic.org.cn/care_2025/track2} \\
CARE25-WHS \cite{Zhuang2016MSMMA,Zhuang2019MvMM,GAO2023BayeSeg} & 81 & 7 & CT, MRI & Cardiac Structures & \url{https://zmic.org.cn/care_2025/track3} \\
cSeg2022 \cite{sun2023self} & 12 & 3 & MRI & Brain Regions & \url{https://tarheels.live/cseg2022} \\
ImageCAS \cite{zeng2023imagecas} & 975 & 1 & CT & Coronary Artery & \url{https://www.kaggle.com/datasets/xiaoweixumedicalai/imagecas/data} \\
ToothFairy 3 \cite{lumetti2026toothfairy3,bolelli2026multi,ToothFairy3_2025CVPR,ToothFairy3_2024IEEEACCESS} & 507 & 77 & CBCT & Dental Structures & \url{https://ditto.ing.unimore.it/toothfairy3} \\
FUMPE \cite{masoudi2018new} & 33 & 1 & CT & Pulmonary Embolism & \url{https://www.kaggle.com/datasets/andrewmvd/pulmonary-embolism-in-ct-images} \\
SLAWT (CT) \cite{karim2018algorithms} & 9 & 1 & CT & Left Atrium & \url{https://www.doc.ic.ac.uk/~rkarim/la_lv_framework/wall/index.html} \\
SLAWT (MRI) \cite{karim2018algorithms} & 9 & 1 & MRI & Left Atrium & \url{https://www.doc.ic.ac.uk/~rkarim/la_lv_framework/wall/index.html} \\
SLAWT (MRI, wall) \cite{karim2018algorithms} & 2 & 3 & MRI & Left Atrium, Atrium Wall & \url{https://www.doc.ic.ac.uk/~rkarim/la_lv_framework/wall/index.html} \\
LiverCirrMRI \cite{jha2025large,bagci2024cirrmri600} & 651 & 1 & MRI & Liver & \url{https://osf.io/cuk24} \\
3D-IRCADb-01 \cite{soler20103d} & 19 & 31 & CT & Abdominal Organs, Liver Tumor & \url{https://www.ircad.fr/research/data-sets/liver-segmentation-3d-ircadb-01} \\
ImageTBAD \cite{yao2021imagetbad} & 95 & 3 & CT & Aorta True Lumen, False Lumen, Thrombus & \url{https://www.kaggle.com/datasets/xiaoweixumedicalai/imagetbad} \\
ImageCHD \cite{xu2020imagechd} & 104 & 7 & CT & Heart, Vascular Structures & \url{https://www.kaggle.com/datasets/xiaoweixumedicalai/imagechd} \\
MS-Brain-MRI-Lesion \cite{ms_flair_muslim2022brain} & 57 & 1 & MRI & Multiple Sclerosis Lesion & \url{https://data.mendeley.com/datasets/8bctsm8jz7/1} \\
ImageALCAPA \cite{image_ALPACA} & 25 & 7 & CT & Cardiac Structures & \url{https://www.kaggle.com/datasets/xiaoweixumedicalai/imagealcapa} \\
ImageTAAD \cite{song2025domain} & 114 & 35 & CT & Aorta and Branches & \url{https://www.kaggle.com/datasets/xiaoweixumedicalai/imagetaad} \\
Crossmoda2022 \cite{shapey2021vsseg,dorent2023crossmoda} & 198 & 2 & MRI & Vestibular Schwannoma, Cochlea & \url{https://zenodo.org/records/6504722} \\
Atlas22 \cite{liew2022large,liew2021atlasr20} & 630 & 1 & MRI & Stroke Lesion & \url{https://bids.neuroimaging.io} \\
PulmonaryVessels \cite{10.1007/978-3-031-78198-8_28} & 100 & 2 & CT & Pulmonary Vessels & \url{https://www.kaggle.com/datasets/xiaoweixumedicalai/mytest} \\
HOCMvalvesSeg \cite{zheng2024automatic} & 25 & 7 & CT & Cardiac Structures & \url{https://www.kaggle.com/datasets/xiaoweixumedicalai/hocmvalvesseg} \\
CTSpine1K \cite{deng2024ctspine1klargescaledatasetspinal,smith2015national,bejarano2018head,An2020CTImages,simpson2019large,antonelli2021medical} & 980 & 25 & CT & Vertebrae & \url{https://huggingface.co/datasets/alexanderdann/CTSpine1K} \\
HNTSMRG24 \cite{wahid_2024_11199559} & 142 & 2 & MRI & Head Neck Lesions & \url{https://zenodo.org/records/11199559} \\
KiTS23 \cite{heller2023kits21} & 464 & 4 & CT & Kidney, K. Tumor, K. Cyst & \url{https://github.com/neheller/kits23} \\
AutoPet2 \cite{gatidis2022fdgpet} & 989 & 1 & PET & Lesions & \url{https://autopet-ii.grand-challenge.org} \\
AMOS \cite{ji2022amos} & 342 & 16 & CT, MRI & Abdominal Organs & \url{https://zenodo.org/record/7155725} \\
BraTS24 Task 1 Glioma \cite{karargyris2023federated,deverdier20242024braintumorsegmentation} & 5,375 & 4 & MRI & Glioma (post-treatment) & \url{https://www.synapse.org/Synapse:syn53708249/wiki/627500} \\
RHUH-GBM \cite{cepeda2023rhuhgbm} & 114 & 3 & MRI & Brain Tumor & \url{https://www.cancerimagingarchive.net/collection/rhuh-gbm} \\
AutoPet4 \cite{kuestner2025longitudinal} & 634 & 1 & CT & Lesions & \url{https://fdat.uni-tuebingen.de/records/qwsry-7t837} \\
CPTAC-HNSCC \cite{rozenfeld2023cptac,cptac2018hnscc} & 178 & 32 & CT & Head Neck Lesions & \url{https://doi.org/10.7937/PFEC-T641} \\
BrainTRGammaKnife \cite{wang2023braintrgammaknife} & 72 & 96 & MRI & Brain Lesions & \url{https://www.cancerimagingarchive.net/collection/brain-tr-gammaknife} \\
LAScarQS24 Task 1 \cite{li2022medical,li2020atrial,li2022atrialjsqnet,li2021atrialgeneral,xiong2021global} & 57 & 2 & MRI & Left Atrium, Atrial Scars & \url{https://zmic.org.cn/care_2024/track2} \\
LAScarQS24 Task 2 \cite{li2022medical,li2020atrial,li2022atrialjsqnet,li2021atrialgeneral,xiong2021global} & 123 & 1 & MRI & Left Atrium & \url{https://zmic.org.cn/care_2024/track2} \\
QUADRA-HC \cite{muv2025quadrahc} & 91 & 54 & CT & Whole Body Organs & \url{https://zenodo.org/records/16686025} \\
PancreasSegMRI T1 \cite{zhang2024large} & 365 & 1 & MRI & Pancreas & \url{https://osf.io/kysnj} \\
PancreasSegMRI T2 \cite{zhang2024large} & 362 & 1 & MRI & Pancreas & \url{https://osf.io/kysnj} \\
TopCoW24 \cite{topcowchallenge} & 237 & 13 & CT, MRI & Vessel Components of CoW & \url{https://topcow24.grand-challenge.org} \\
RADCURE \cite{radcure} & 2,920 & 26 & CT & Head Neck Tumor, Lymph Nodes & \url{https://www.cancerimagingarchive.net/collection/radcure} \\
MRISegmentator \cite{zhuang2025mrisegmenter,zhuang2024mrisegmentator} & 755 & 45 & MRI & Whole Body Organs & \url{https://github.com/rsummers11/MRISegmenter} \\
TopBrain-CT \cite{yang2026topbrain,topcowchallenge} & 23 & 40 & CT & Brain Vessels & \url{https://topbrain2025.grand-challenge.org} \\
TopBrain-MR \cite{yang2026topbrain,topcowchallenge} & 23 & 42 & MRI & Brain Vessels & \url{https://topbrain2025.grand-challenge.org} \\
LISA25 (low frequency) \cite{lisa2025challenge} & 75 & 8 & MRI & Brain Structures & \url{https://www.synapse.org/Synapse:syn65670170/wiki/631438} \\
Lower Extremity Muscles \cite{andreassen2023three,andreassen2022automated} & 74 & 126 & Cryosection & Musculoskeletal Structures & \url{https://digitalcommons.du.edu/visiblehuman} \\
LISA25 (high frequency) \cite{lisa2025challenge} & 75 & 8 & MRI & Brain Structures & \url{https://www.synapse.org/Synapse:syn65670170/wiki/631438} \\
CMRxMotion \cite{wang2026extreme,wang2022extremecardiacmrianalysis} & 131 & 3 & MRI & Cardiac Structures & \url{https://cmr.miccai.cloud} \\
BreastDivider \cite{rokuss2025divide,daniels2024standard,mullerfranzes2025european} & 190 & 2 & MRI & Left Breast, Right Breast & \url{https://huggingface.co/datasets/Bubenpo/BreastDividerDataset} \\
Uterine Myoma MRI \cite{pan2024umd} & 285 & 5 & MRI & Uterus, Myoma & \url{https://doi.org/10.6084/m9.figshare.23541312.v3} \\
MSTT-199 \cite{reasat2024mstt} & 189 & 1 & MRI & Soft Tissue Tumor & \url{https://www.kaggle.com/datasets/reasat/mstt-199/data} \\
Gold Atlas Male Pelvis \cite{nyholm2018goldatlas} & 18 & 9 & MRI & Pelvic Organs & \url{https://zenodo.org/records/583096} \\
Vestibular-Schwannoma-MC-RC2 \cite{wijethilake2025deep} & 509 & 1 & MRI & Vestibular Schwannoma & \url{https://doi.org/10.7937/BQ0Z-XA62} \\
Nasopharyngeal Carcinoma MRI \cite{li2025npcmri} & 805 & 1 & MRI & Nasopharynx Cancer & \url{https://zenodo.org/records/13131827} \\
TotalSegmentator v3 \cite{jakob_wasserthal_2026_22688904,wasserthal2023totalsegmentator} & 1,904 & 117 & CT & Whole Body Structures & \url{https://doi.org/10.5281/zenodo.22688904} \\
TotalSegmentator MRI v3 \cite{wasserthal_2026_22688334,akincidantonoli2025totalsegmentator} & 1,209 & 50 & MRI & Whole Body Structures & \url{https://doi.org/10.5281/zenodo.22688334} \\
Hecktor2022 \cite{10.1007/978-3-031-27420-6_1} & 499 & 2 & PET & Head Neck Tumor & \url{https://hecktor.grand-challenge.org} \\
Instance2022 \cite{instance22,li2022hematoma} & 95 & 1 & CT & Intracranial Hemorrhage & \url{https://instance.grand-challenge.org} \\
CT-ICH \cite{hssayeni2020ctichdata,hssayeni2020ctich,pollard2026physionet} & 71 & 1 & CT & Intracranial Hemorrhage & \url{https://physionet.org/content/ct-ich/1.3.1/} \\
MS Ljubljana \cite{galimzianova2016stratified,lesjak2018novel} & 637 & 1 & MRI & Multiple Sclerosis Lesion & \url{https://lit.fe.uni-lj.si/en/research/resources/3D-MR-MS/} \\
FLARE2022 \cite{simpson2019large,antonelli2021medical,Ma-2021-AbdomenCT-1K} & 47 & 13 & CT & Abdominal Organs & \url{https://flare22.grand-challenge.org} \\
SegRap23 Task 1 \cite{luo2023segrap2023} & 114 & 47 & CT & Head Neck Structures & \url{https://drive.google.com/drive/folders/115mzmNlZRIewnSR2QFDwW_-RkNM0LC9D} \\
SegA \cite{Radl2022,radl2022avt,heller2021state,heller2019kits19,Zhao2015_RiderLungCT,jin2025aortic,pepe2020detection} & 53 & 1 & CT & Aortic Vessel Tree & \url{https://figshare.com/ndownloader/articles/14806362/versions/1} \\
WORD \cite{luo2022word,liao2023comprehensive} & 113 & 17 & CT & Abdominal Organs & \url{https://github.com/HiLab-git/WORD} \\
AbdomenCT1K \cite{Ma-2021-AbdomenCT-1K,simpson2019large,antonelli2021medical,heller2021state,heller2019kits19,roth2016data} & 955 & 4 & CT & Liver, Kidney, Spleen, Pancreas & \url{https://zenodo.org/records/7860267} \\
DAP-ATLAS \cite{jaus2023towards,gatidis2022fdgpet} & 494 & 129 & CT & Whole Body Structures & \url{https://www.synapse.org/Synapse:syn52287632} \\
CT-ORG \cite{rister2019ctorgdata} & 131 & 4 & CT & Liver, Bladder, Lungs, Kidneys, Bone, Brain & \url{https://www.cancerimagingarchive.net/collection/ct-org} \\
MU-Glioma-Post \cite{yaseen2025muglioma} & 2,347 & 4 & MRI & Brain Tumor & \url{https://www.cancerimagingarchive.net/collection/mu-glioma-post} \\
ACRIN-HN \cite{kinahan2019acrin6685,rozenfeld2023annotations} & 63 & 1 & PET & Head Neck Lesion & \url{https://www.cancerimagingarchive.net/collection/acrin-hnscc-fdg-pet-ct} \\
Head-and-Neck-PET-CT \cite{vallieres2017headneck} & 32 & 1 & PET & Head Neck Lesion & \url{https://www.cancerimagingarchive.net/collection/head-neck-pet-ct} \\
NSCLC-Radiogenomics \cite{bakr2017nsclc} & 65 & 1 & PET & Lung Lesion & \url{https://www.cancerimagingarchive.net/collection/nsclc-radiogenomics} \\
Soft-Tissue-Sarcoma \cite{vallieres2015sarcoma} & 39 & 1 & PET & Soft Tissue Sarcoma & \url{https://www.cancerimagingarchive.net/collection/soft-tissue-sarcoma} \\
TCGA-Lung \cite{albertina2016tcgaluad} & 4 & 1 & PET & Lung Tumor & \url{https://www.cancerimagingarchive.net/collection/tcga-luad} \\
MSCMRSeg \cite{Zhuang2019MvMM,zhuang2016multivariate,wu2022minimizing,GAO2023BayeSeg,zhang2022cyclemix} & 23 & 3 & MRI & Cardiac Structures & \url{https://zmiclab.github.io/zxh/0/mscmrseg19/} \\
DeepLesion \cite{yan2018deeplesion} & 1,068 & 1 & CT & Lesion & \url{https://nihcc.app.box.com/v/DeepLesion/} \\
Covid19CTLung \cite{ma2021toward} & 9 & 1 & CT & Covid & \url{https://zenodo.org/records/3757476} \\
NSCLC-PleuralEffusion \cite{kiser2020plethoradata,aerts2014nsclc} & 74 & 1 & CT & Pleural Effusion & \url{https://www.cancerimagingarchive.net/analysis-result/plethora} \\
NSCLC-Radiomics \cite{aerts2014nsclc,bakr2017nsclc} & 478 & 1 & CT & Lung Tumor & \url{https://www.cancerimagingarchive.net/collection/nsclc-radiomics} \\
MedSeg Liver Segments \cite{medseg2021liversegments,simpson2019large,antonelli2021medical} & 47 & 9 & CT & Liver Segments & \url{https://www.medseg.ai/database/liver-segments-50-cases} \\
MedSeg Vasculature Brain \cite{medseg_database} & 1 & 73 & MRI & Brain Vessels & \url{https://www.medseg.ai/database/brain-vasculature} \\
MedSeg Vasculature Abdomen \cite{medseg_database} & 1 & 42 & CT & Abdominal Vessels & \url{https://www.medseg.ai/database/vasculature-of-the-abdomen} \\
MedSeg Vasculature Neck \cite{medseg_database} & 1 & 19 & CT & Neck Vessels & \url{https://www.medseg.ai/database/vasculature-of-the-neck} \\
MedSeg Vasculature Pelvis \cite{simpson2019large,antonelli2021medical} & 1 & 72 & CT & Pelvic Vessels & \url{https://www.medseg.ai/database/vasculature-of-the-pelvis} \\
MedSeg Musculature Pelvis \cite{simpson2019large,antonelli2021medical} & 1 & 67 & CT & Pelvic Musculature & \url{https://www.medseg.ai/database/musculature-of-the-pelvis} \\
MedSeg Brain Ventricle \cite{medseg2022ventricles} & 10 & 1 & MRI & Brain Ventricles & \url{https://www.medseg.ai/database/lateral-ventricles-50-mri-cases} \\
MedSeg Lymph Node Regions Neck \cite{medseg_database} & 1 & 12 & CT & Neck Lymph Node Levels & \url{https://www.medseg.ai/database/lymph-node-regions-in-the-neck} \\
PANTHER Task 2 \cite{betancourttarifa2026panther,betancourt_tarifa_2025_15192302} & 47 & 2 & MRI & Pancreas, P. Tumor & \url{https://zenodo.org/records/15192302} \\
\bottomrule
\end{tabular}%
}
\caption{\textbf{Training data of the segmentation start, part 2.} The \nSegStartSources{} public sources and their \nSegStartPairs{} image--mask pairs, as in part 1.}
\label{supp:datasets_seg_2}
\end{table*}

\begin{figure*}[t]
  \centering
  \includegraphics[width=\textwidth]{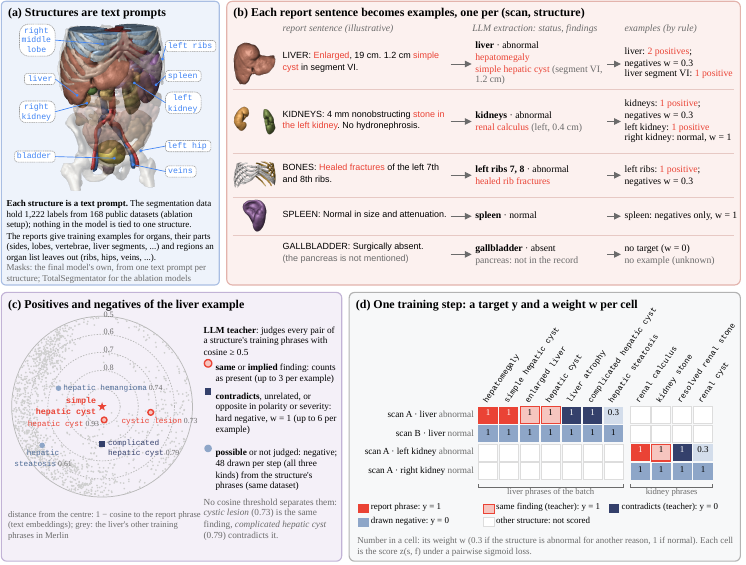}
  \caption{\textbf{How the training data are made.}
  (a)~Every structure is a text prompt.
  (b)~An LLM writes, for every structure a report mentions, a status and the findings it states; a normal structure gives negatives only, an abnormal one positives and down-weighted negatives.
  (c)~The LLM teacher decides which similar phrases state the same finding and which contradict it; cosine alone does not separate them.
  (d)~Part of one training step of the ablation setup (batch 8): each cell is a score $z(s,f)$ of \cref{eq:readout} with its target $y$ (colour) and weight $w$ (number).
  Phrases and verdicts in (c) and (d) come from the training data; the report sentences in (b) are illustrative.}
  \label{supp:data}
\end{figure*}

\paragraph{Training examples}
\Cref{supp:data} shows how the training examples of \cref{sec:method-rows} are made, from the structures and their masks to the targets of one step.
Rules attach each finding that the LLM (Qwen3.5-122B-A10B~\cite{qwen35}) writes to an organ part by its side, lobe or level words.
CT-RATE's chest reports give examples for the lungs, heart, aorta and esophagus; for them, the LLM's prompt also says to which structure common chest findings belong (a pleural effusion to the pleura, which the examples merge into the lungs).

\paragraph{Negatives}
Each example is scored against \nNegDraws{} phrases drawn per structure and step from the training phrases of that structure in the case's own source dataset.
Where the report calls the structure normal, every drawn finding is absent, and the negatives get weight 1. Where it calls the structure abnormal, it lists what it found but not what it ruled out, so a drawn finding may still be present, and the negatives get weight \negWeightAbn.
A drawn phrase that the LLM teacher (the LLM that judges how two training phrases relate, \cref{sec:method-rows}) judged to state the same finding as a present phrase, or a finding it implies, counts as present, and up to \nClosurePos{} such phrases are drawn for each example.
Up to \nHardDraws{} drawn phrases that the teacher judged contradicting, unrelated, or opposite in polarity or severity are hard negatives of weight 1; those judged possible or not judged (cosine below 0.5) are ordinary negatives.
\Cref{supp:components} measures both uses of the teacher's verdicts, the added positives and the hard negatives, together on the ablation setup (\noci{\seedTeacherBothD} on Merlin validation over three runs on each side (\cref{supp:sec-seeds}), the value given in \cref{sec:method-rows}; \noci{\dTeacherBoth} for the run in the table) and each alone on an earlier training setup.

\subsection{Data budget}
\label{supp:sec-budget}

\Cref{supp:budget} gives, per model, the unique training reports, the segmentation labels and the self-supervised images behind the two training-data columns of \cref{tab:main}, split into public and private, together with the masks each model reads at test time and the test images any of its training stages may have seen.
Our rows add no private report or label: \nReportsPublic{} Merlin and CT-RATE reports (the Merlin-only ablation model: \nReportsMerlin) and public image--mask pairs.
The final model (Ours in \cref{tab:main}) learns segmentation from \nSegStartPairs{} pairs of \nSegStartSources{} public datasets, a cleaned version of the \nSegPairs{} pairs from \nSegSources{} datasets behind the ablation models, updated to the TotalSegmentator v3 releases (CT~\cite{jakob_wasserthal_2026_22688904}, MRI~\cite{wasserthal_2026_22688334}).
The final model starts from random weights and has no self-supervised stage. Only the ablation setup has one, on \nMAEImagesPub{} public and \nMAEImagesPriv{} private images; these images are not part of the final model.
Among the baselines, RadFinder's public/private split is an estimate and RADAR's exam count comes from a secondary source.
No training stage of ours used TriALS.
CancerVerse releases no test split, so ours is a 20\,\% hash split of its scans.
From it we removed, for every row, the 31 scans whose CT a later release of the dataset replaced, the scans that a training stage of ours could have seen (last column of \cref{supp:budget}), one corrupt volume, and 73 duplicate copies of scans, whose patients are merged into one for the bootstrap; \nCancerVerseTumour{} scans of \nCVPatients{} patients remain.

\begin{table*}[t]
  \heattrue  %
  \centering
  \footnotesize
  \setlength{\tabcolsep}{3pt}
  \begin{tabular}{@{}l C{2.2cm} C{3.2cm} C{2.2cm} C{1.8cm} C{3.6cm}@{}}
    \toprule
    \textbf{Model} & \textbf{Unique train reports} (public\,/\,private) & \textbf{Segmentation labels} & \textbf{Self-supervised images} (public\,/\,private) & \textbf{Masks at test time} & \textbf{Test images seen in training}\\
    \midrule
    Ours (\cref{tab:main}) & \nReportsPublic\,/\,0 & start and joint steps: \nSegStepPairs{} public pairs (cleaned, TotalSegmentator v3); joint steps also segment our peritoneal cavity and TotalSegmentator's lung lobes on Merlin and CT-RATE training scans (\cref{supp:settings}) & none (random weights) & own masks & segmentation overlap as in the row below; \nCVDropTS{} CancerVerse test scans in TotalSegmentator v3, removed from the test set and those patients' images from the joint data\\
    Ablation setup (\cref{supp:sec-ablsetup}) & \nReportsMerlin\,/\,0 (Merlin only), \nReportsPublic\,/\,0 (with CT-RATE) & \nSegPairs{} image--mask pairs from \nSegSources{} public sources (\nSegPairsCT{} CT, \nSegPairsMR{} MR, \nSegPairsCryo{} cryosection) & \nMAEImagesPub\,/\,\nMAEImagesPriv & TotalSeg ROIs & none of CT-RATE or LIDC in the self-supervised images; \nCVSegOverlap{} CancerVerse test images in our segmentation data, removed from the test set; \nCVCTRATEOverlap{} CancerVerse test patient in CT-RATE train, removed\\
    CT-CLIP & \nReportsCTCLIP\,/\,0 & none & none & none & --\\
    COLIPRI & \nReportsCOLIPRI\,/\,0 & none & \nImagesCOLIPRI\,/\,0 (NLST) & none & --\\
    Merlin & \nReportsMerlinModel\,/\,0 (+ EHR codes) & none & none (ImageNet-initialised 2D weights) & none & --\\
    fVLM (released) & \nReportsFVLM\,/\,0 & TotalSeg masks, \nAnatomyGroupsFVLM{} anatomy groups & ImageNet MAE & TotalSeg & unknown\\
    GLINT-CT & \nReportsGLINT\,/\,0 & none & V-JEPA video pre-training & none & CT-RATE train only (CT-RATE valid is its test split)\\
    Jolia & \nReportsJolia\,/\,0 & none & none (trained from scratch) & none & possibly Merlin test and CT-RATE valid\\
    RadFinder & \nReportsRadFinderPub\,/\,\nReportsRadFinderPriv & none & \nImagesSPECTRE\,/\,0 & none & train splits of Merlin and CT-RATE only\\
    RADAR & 0\,/\,\nExamsRADAR & TotalSeg v1 pseudo-masks & unknown & own masks & unknown\\
    RADAR+ & \nReportsRADARplus\,/\,0 & TotalSeg v1 masks & none known & own masks & --\\
    RADAR+ ft & \nReportsRADARplus\,/\,\nExamsRADAR & as RADAR & unknown & own masks & unknown\\
    NV-Reason-CT & \nReportsCTCLIP{} + 22,720\,/\,\nReportsNVReasonPriv{} (CT-RATE, CancerVerse\,/\,NIH) & none & via COLIPRI's encoder: \nImagesCOLIPRI\,/\,0 (NLST) & none (chest or abdomen crop) & all of CancerVerse\\
    \bottomrule
  \end{tabular}
  \caption{\textbf{Data budget per model.} Unique training reports, segmentation labels and self-supervised images (public\,/\,private), the masks each model reads at test time, and test images seen in any training stage. \Cref{tab:main} gives NV-Reason-CT's reports as a lower bound (\kReportsNVReason); its row here gives the counts that its paper reports.
  }
  \label{supp:budget}
\end{table*}

\subsection{Inference and training cost}
\label{supp:sec-arch}
\method{} segments a scan once and then answers any number of findings on it.
On one GH200 GPU, segmenting a Merlin validation scan by the \nPromptsTime{} structure prompts used at test takes a median of \tOwnGH{} over \nTimeGH{} scans%
, at a peak GPU memory of \memSegGH.
Reading one structure then takes \tClsRow{} (peak memory \memClsGH), and the number of finding texts does not change it (measured with 1, 52 and 520).
For a new finding, the router, the LLM that names its structures (\cref{supp:sec-ourtest}), takes \tRouterOne{} and the text encoder \tEmbedPhrase, once and not per scan.

\paragraph{Model size and training cost}
\method{} has \nParamsFinal{} parameters, of which the layers that only classification uses hold \nParamsClsOnly; the frozen text encoder and the router run outside it.
Training the final model took about \gpuHoursScaled{} GPU-hours (\hFinalTrain{} on \nFinalGPUs{} GH200 GPUs, summed epoch times without evaluation), and one run of the Merlin-only ablation model \gpuHoursMerlinOnly{} GPU-hours on one GH200 GPU; the segmentation start that the final model begins from took 175 GPU-hours on one GH200 GPU. \Cref{supp:settings}, at the end of this supplement, lists the training settings of both stages.

\section{Benchmark protocol}
\label{supp:sec-protocol}
This section gives the test sets (\cref{supp:sec-testsets}), how every row of \cref{tab:main} was run (\cref{supp:sec-baselines,supp:sec-ourtest}), the rules for missing scores and for the words that describe a difference (\cref{supp:sec-nottuned}), and the plans (\cref{supp:sec-plans}).
Throughout this supplement, a column of a test set is one of its findings (one AUROC each) and a row is a model.

\subsection{Test sets and findings}
\label{supp:sec-testsets}

Every rule that decides which columns enter holds for every row.
With the Merlin authors' labels, only explicit negatives count as negatives.

\paragraph{TriALS-Report}
The public release labels each scan with \nTriALSOfficial{} questions over \nTriALSOrgans{} organs, answered by the authors' LLM from the report of the same patient's contrast-enhanced scan; the authors' evaluation script groups them into \nTriALSDiseases{} diseases and averages over organs.
We take each question as its own column and keep those with at least \nTriALSMinPos{} positives in each of the two test centres, so that every column can be estimated in both centres: 22 questions, \nColsTriALS{} columns after merging the two cirrhosis questions (with and without portal hypertension) into one, as the authors' script does.
We test on \nTriALS{} of its \nTriALSAll{} scans, the first centre's test split and all of the second centre.

\paragraph{CancerVerse}
The dataset's expert masks mark malignant tumours, metastases included, in \nCVOrgans{} organs; a scan is positive for ``\{organ\} cancer'' when that organ's tumour mask is not empty and negative when it is empty.
All \nColsCancerVerse{} organs enter \cref{tab:main}. Uterus (\cvUterusPos{} positive scans) is scored on women only; our routing and RADAR's do not include the uterus, so Ours and the three RADAR rows leave it unanswered (AUROC 50), which lowers their CancerVerse means (all organs: \cref{supp:pf_cv}).

\paragraph{Bonn cohort}
The cohort comes from University Hospital Bonn: \nExtScans{} patients with one CT series each, drawn at random from one year of routine chest (\nExtChest), chest and abdomen (\nExtChestAbd) and abdominal (\nExtAbd) CT; other examinations (angiography, spine, trauma, PET-CT) were left out.
gpt-oss-120b~\cite{gptoss} reads each report and answers one English question per finding.
The findings are those of \cref{tab:main} on Merlin and CT-RATE (\nExtCand{} together); \nColsExt{} have at least 15 positives and 15 negatives and enter.
Where others' labels exist, its answers agree with them (macro Cohen's $\kappa$ \extReaderKappa{} over these \nExtCand{} findings, on Merlin test and CT-RATE valid reports).

\paragraph{Gastric-X}
A public cohort of gastric-cancer patients from one Chinese hospital~\cite{lu2026gastric}, with English translations of the original reports; one venous-phase series per patient (the delayed phase for three whose venous series covers only the chest), \nScansGX{} of \nPatientsGXAll{} patients (those with a report and a recoverable voxel spacing). It is graded by our LLM labels as the Bonn cohort is, on the 52 findings of our Merlin labels. Of these, 14 have at least 15 positives and 15 negatives. Before any score, metastatic disease was left out because a check against the report wording found its positive labels in this cohort often unsupported, so \nColsGX{} findings enter. No row names Gastric-X among its training data; overlap with the private corpora of RadFinder and RADAR cannot be checked. Paired differences are in \cref{supp:deltas}. As a check, the evaluation was repeated with labels that count a finding that the report does not mention as unknown instead of absent (\nColsGXStrict{} findings). Ours stays ahead of every baseline except RADAR and RADAR+ ft, which it trails (\dGXStrictFinRADAR{} and \dGXStrictFinRADARpft); with the main labels these two comparisons are inconclusive.

\subsection{How each baseline is run}
\label{supp:sec-baselines}
\Cref{supp:protocol} lists, for every row of \cref{tab:main}, what the model reads, which prompts it was offered, which wording each test set uses, how a score is formed and which masks or routing of findings to structures it needs.
All models run in one harness on the same test sets, case lists and label files, and one evaluation script forms the common scan--finding pairs, the macro AUROCs and the paired bootstraps (\cref{sec:stats}).
Each model's adapter imports its authors' preprocessing and scoring code where it is released as a package, and transcribes it otherwise. Every baseline runs with its authors' released weights; none was trained or fine-tuned by us.

\begin{table*}[t]
  \heattrue  %
  \centering
  \scriptsize
  \setlength{\tabcolsep}{3pt}
  \renewcommand{\arraystretch}{1.15}
  \begin{tabular}{@{}L{1.6cm} L{3.3cm} L{2.6cm} L{3.3cm} L{2.5cm} L{2.6cm}@{}}
    \toprule
    \textbf{Model} & \textbf{Input} (own preprocessing) & \textbf{Wordings offered} & \textbf{Wording used} & \textbf{Score} & \textbf{Masks and routing}\\
    \midrule
    CT-CLIP~\cite{ct-rate} & \prepCTCLIP & own ``X is (not) present.''; shared & shared (Merlin val); CT-RATE: own, the CT-RATE shared pair & softmax over the pair of scaled cosines & none\\
    COLIPRI~\cite{wald2026comprehensivelanguageimagepretraining3d} & \prepCOLIPRI & own ``X present''\,/\,``No X present''; shared & shared (Merlin val); CT-RATE: own (CT-RATE dev.) & as CT-CLIP & none\\
    Merlin~\cite{blankemeier2026merlincomputedtomographyvisionlanguage} & \prepMerlin & shared (none published) & shared & as CT-CLIP & none\\
    Jolia~\cite{khlaut2026joliaconceptlevelvisionlanguagealignment}, global and per-organ head & \prepJolia & own: \nJoliaPairs{} template pairs, averaged & own & softmax over the mean calibrated logits; [CLS] or organ query & none; per-organ head: \nJoliaSlots{} organ slots, one per finding (global head for metastatic disease, thrombosis)\\
    fVLM~\cite{shui2025largescalefinegrainedvisionlanguagepretraining} & \prepFVLM & own table on its CT-RATE labels, its ``X.''\,/\,``Not X.'' on the shared noun elsewhere; shared & own (Merlin val); CT-RATE: own & organ token per window; softmax over the pair; mean over windows & TotalSegmentator, \nOrgansFVLM{} chest organs; fixed routing; abstains if absent\\
    RADAR+, RADAR+ ft~\cite{zhang2026radar} & \prepRADARp & own table (report sentences, averaged); shared; on CT-RATE also ``There is (no) X.'' & own table where it names the column, else shared (Merlin val); CT-RATE: ``There is (no) X.'' (CT-RATE dev.) & per structure: softmax over the pair, mean over windows; max over structures & own masks, \nStructRADAR{} structures; fixed routing; abstains on missing structures\\
    RadFinder~\cite{ging2026learningreadlookdiseaseaware} & \prepRadFinder & own ``There is (no) X.'', the shared wording & own (CT-RATE: on the label names) & softmax over the pair of cosines & none\\
    RADAR~\cite{zhang2026radar} & \prepRADAR & released Chinese prototypes, else hand-translated pairs & the same everywhere & as RADAR+ & as RADAR+\\
    NV-Reason-CT~\cite{myronenko2026nvreasonct3dvisuallanguage} & \prepNVReason & own Yes\,/\,No question; shared, by statement likelihood & own (Merlin val); CT-RATE: own & softmax over the Yes and No logits & none; chest or abdomen crop per finding\\
    GLINT-CT~\cite{park2026glintsparselygatedvisionlanguage} & \prepGLINT & own ``There is (no) X''; shared & shared (Merlin val); CT-RATE: own & softmax over the pair of gated alignment logits & none\\
    \midrule
    \textbf{Ours} and the ablation models & RAS; own voxel spacing (CT-RATE: \ctrateIso{} isotropic copy); per-image z-score; crop over the structure; external test sets: slices of \thickMin{} or more to \zResample & one finding phrase, no negative; frozen text bank & Merlin, TriALS, Gastric-X, Bonn cohort: report wording; CT-RATE: label name; CancerVerse: ``\textit{adjective} malignancy'' & scaled cosine logit (\cref{eq:readout}); max over structures & Ours: own masks, router; ablation models: TotalSegmentator, table (\cref{supp:sec-ourtest}); abstains on missing structures\\
    \bottomrule
  \end{tabular}
  \caption{\textbf{Evaluation protocol per model} (rows of \cref{tab:main}).
  Input: layout, voxel spacing (in-plane\,$\times$\,in-plane\,$\times$\,slice), intensity window and crop of the model's own preprocessing; crop sizes in voxels as in its code.
  Wordings offered: own = the model's published template or prompt table; shared = ``There is X.''\,/\,``There is no X.'' (on CT-RATE ``X is present.''\,/\,``X is not present.''), with the same noun X for every baseline.
  Wording used: the Merlin-validation choice holds on Merlin, TriALS, CancerVerse, Gastric-X and the Bonn cohort. On CT-RATE a model uses the choice on the CT-RATE development split (dev.; \cref{supp:sec-baselines}) or its own CT-RATE wording (Merlin model: shared pair).
  }
  \label{supp:protocol}
\end{table*}

\paragraph{Inputs}
Every model resamples, windows and crops its input as its own code does; none gets our preprocessing, and our thick-slice resampling (below) belongs to our model's protocol only.
Merlin, COLIPRI and RadFinder reorient each volume to RAS (axis directions right, anterior, superior) in their own code, NV-Reason-CT to LPS and GLINT-CT to IPL.
CT-CLIP and the RADAR family read the stored voxel array without reorienting it.
CT-CLIP was trained on CT-RATE files and RADAR+ and RADAR+ ft on Merlin files, each in one storage layout, so we first rewrite every volume into that layout (CT-RATE's for CT-CLIP, Merlin's for the RADAR family); files already stored that way are untouched.
RADAR's own training layout is unknown; it reads Merlin's layout too, in which its published Merlin results are reproduced.
Jolia's preprocessor has no reorientation step; its input layout (RAS) was chosen on training volumes of CT-RATE and Merlin.
fVLM reads the stored voxel array, as its own pipeline does, and was trained on CT-RATE files, so it gets every volume in CT-RATE's layout, as CT-CLIP does.

\paragraph{Text}
Where a model publishes a zero-shot template or a prompt table, it can be prompted with two wordings: its own and the shared pair that every model is offered (the plain wording of \cref{sec:baselines}; exceptions below).
The shared pair is ``There is X.''\ / ``There is no X.''\ (``There are \dots\unkern'' for plural nouns) on Merlin, TriALS, CancerVerse, Gastric-X and the Bonn cohort, and on CT-RATE the wording of CT-CLIP's template, ``X is present.''\ / ``X is not present.''
The noun X is the same for every baseline on a test set: the Merlin authors' finding name, the official CT-RATE label, the TriALS authors' disease name (the one their evaluation script maps the column to), ``\{organ\} cancer'' on CancerVerse, and the finding's name in our LLM labels on Gastric-X and the Bonn cohort.
Templates are filled with the same nouns; in the CT-CLIP, COLIPRI and GLINT-CT templates, surgically absent gallbladder keeps the shared wording (``The gallbladder is surgically absent.''\ / ``The gallbladder is present.''), since negating an absence would invert the finding.
The Merlin model publishes no zero-shot template and uses the shared pair everywhere, and RadFinder's own template is the shared pair's wording outside CT-RATE.
Several wordings were used as published, without a comparison with the shared pair. Jolia averages its \nJoliaPairs{} template pairs, which its authors designed to remove template choice. RadFinder keeps its CT-RATE template, and fVLM its CT-RATE prompt table, which is tied to its organ tokens.
RADAR's text encoder (its Chinese tower) cannot read the English pair; it reads released prototypes or translated pairs (below).

\paragraph{Choosing the prompt wording}
Each choice was made once per model on validation data, by one rule: the model's own wording stays unless the shared pair scores higher, with a paired 95\,\% CI that excludes 0.
For Merlin, TriALS, CancerVerse, Gastric-X and the Bonn cohort the choice was made on Merlin validation: \nMerlinVal{} studies and \nSelFindingsMer{} findings graded by our LLM labels (the 52 of the ablations and anasarca), paired as in \cref{tab:main}, with \nBoot{} study-level bootstrap resamples.
CT-CLIP, COLIPRI and GLINT-CT moved to the shared pair, which scores higher by \selCTCLIPgain, \selCOLIPRIgain{} and \selGLINTgain.
RADAR+ and RADAR+ ft kept their own table (RADAR+ \selRADARpMerNative{} against \selRADARpMerShared{} with the shared pair; RADAR+ ft \selRADARpftMerNative{} against \selRADARpftMerShared, a tie, which keeps the published table). The table names \nRpNatMer{} of the \nColsMerlin{} Merlin findings; the other findings get the shared pair, on the structures they are routed to.
NV-Reason-CT kept its own question (\selNVReasonCTNative{} against \selNVReasonCTShared{} with the shared pair).

The CT-RATE wording of COLIPRI, RADAR+ and RADAR+ ft was chosen on a CT-RATE development split instead (\nCtrSelVols{} volumes of \nCtrSelPatients{} patients drawn from CT-RATE's training split and held out of our training, its official labels, the \nColsCTRATECommon{} findings of \cref{tab:main}, a patient-level bootstrap).
Baselines trained on CT-RATE have seen these volumes, so this split serves only to choose a wording; no result of \cref{tab:main} comes from it.
With more than two wordings the rule is the same: the model's own wording stays unless another scores highest, with a paired CI against it that excludes 0.
COLIPRI kept its own template (\selCOLIPRICtrNative{} against \selCOLIPRICtrShared{} with the shared pair).
RADAR+ and RADAR+ ft, whose table names \nRpNatCtr{} of the \nColsCTRATECommon{} CT-RATE findings, were also offered the wording of their Merlin rows, ``There is (no) X.'', and took it: RADAR+ \selRADARpCtrThereis{} against \selRADARpCtrNative{} with its table (gain \selRADARpCtrGain), RADAR+ ft \selRADARpftCtrThereis{} against \selRADARpftCtrNative{} (gain \selRADARpftCtrGain).
CT-CLIP, fVLM, RadFinder, Jolia, NV-Reason-CT and GLINT-CT use on CT-RATE, with no choice, the wording of their papers or of their released evaluation code (RadFinder's and GLINT-CT's templates come from the latter).
The Merlin model and RADAR use the wording they use everywhere.

On TriALS no baseline noun or template was chosen: each baseline gets the TriALS authors' disease names in the wording chosen for it on Merlin validation, and RADAR+ and RADAR+ ft use their table on the \nRpNatTri{} columns it names.
On CancerVerse every prompt follows one rule: ``\{organ\} cancer'' for the baselines, never ``lesion'' or ``mass'', because benign lesions count as negatives; the RADAR+ table names none of these columns.
Gastric-X and the Bonn cohort have no development split, so nothing was chosen there: every baseline uses the wording it uses on Merlin, and RADAR+ and RADAR+ ft use their table where it names the finding (on the Bonn cohort, \nRpNatExt{} of its \nColsExt{} findings).

\paragraph{Structure-routed baselines}
RADAR, RADAR+ and RADAR+ ft score a pair of structure and finding, never a scan.
Their own segmentation network (\nStructRADAR{} structures) finds each structure in every sliding window, a query token pools its features, and a projection per structure is compared with the text; they use no external mask, and they abstain where their own mask has no complete instance of the structure.
A column can be scored only after it is routed to one or more of these structures.
The routing tables were written from RADAR's released code and from anatomy: on Merlin, \nRadarOwnRouteMer{} of the \nColsMerlin{} findings take RADAR's own routing of its Merlin evaluation and the others a routing we wrote; on CT-RATE every finding goes to the lungs, the heart, the aorta or the esophagus, as for our model.
A finding routed to several structures takes the maximum, and surgically absent gallbladder is taken from RADAR's own mask (a gallbladder below \gbVoxThresh{} voxels), as in its release.

RADAR's Chinese tower reads RADAR's released prompt prototype (its pre-averaged negative and positive embeddings) where one names the same finding on the same structure, and otherwise one Chinese pair that we translated by hand, once, from the shared English pair.
Translated pairs enter \nRadarZhMer{} of the \nColsMerlin{} Merlin findings, \nRadarZhCtr{} of the \nColsCTRATECommon{} CT-RATE findings, \nRadarZhTri{} of the \nColsTriALS{} TriALS columns, \nRadarZhCV{} of the \nColsCancerVerse{} CancerVerse columns and \nRadarZhExt{} of the \nColsExt{} columns of the Bonn cohort; prostate cancer is scored on RADAR's bladder structure.
Our translation may cost RADAR on CancerVerse: against RADAR+ ft, which reads the same structures in English, RADAR's difference changes by \radarZhDidCV{} from the \nRadarProtoCV{} prototype to the \nRadarZhCV{} translated columns (11 of the \nColsCancerVerse{} columns: all but gallbladder and uterus; descriptive, CI over findings only), so RADAR's CancerVerse score may understate the model, and \cref{tab:main} claims no lead over RADAR on CancerVerse.
RADAR+ and RADAR+ ft read the same structures with their English tower; their own table holds several report-style sentences per finding, whose logits are averaged before the softmax, as in their code.

Jolia's per-organ head reads each finding from one of its \nJoliaSlots{} organ slots, by its paper's rule of one concept per finding and only from slots that were trained; metastatic disease and thrombosis have no single slot and take the global head.

fVLM's released checkpoint knows \nOrgansFVLM{} chest organs (lung, heart, esophagus, aorta). It uses their TotalSegmentator masks: on CT-RATE those distributed with it, elsewhere the TotalSegmentator masks that our ablation models read, merged to its four organs by class name. It scores each finding with its prompt in a window around the finding's organ and abstains where that organ is absent.
A finding named like one of its CT-RATE labels takes that label's organ and prompt pair. Any other finding takes the one organ that the per-organ routing written for Jolia gives it, if that organ is one of the four, and fVLM's prompt pattern on the shared noun. On all other findings, fVLM abstains.
Merlin validation kept fVLM's own prompts over the shared pair.

\paragraph{Other baselines}
NV-Reason-CT answers its paper's binary question, ``X: present or absent in this CT? Answer Yes (for present) or No (for absent).'', with thinking disabled; its score is the two-way softmax of the Yes and No logits at the first answer token.
Its paper does not give the prompt it chose on Merlin test, so this question is used on every test set.
For the shared pair, each statement is scored by its likelihood as the reply to the report instruction for the finding's region.
It reads one crop of the chest or of the abdomen per finding: the paper's region on Merlin and CT-RATE; elsewhere the region of the same finding on Merlin, else the chest for lung findings and the abdomen otherwise.
GLINT-CT scores each sentence against the gated aggregate of its vision tokens; its own template is ``There is X''\ / ``There is no X'', with a softmax over the pair.

\subsection{Our model at test time}
\label{supp:sec-ourtest}
\paragraph{Finding phrases}
Each finding is one phrase. Unlike the prompt pairs of \cref{supp:sec-baselines}, it needs no negative prompt. Its score is the logit $z(s, f)$ of \cref{eq:readout}, maximised over the structures that the finding is routed to.
The frozen text encoder embeds each phrase once, offline, so the phrases of a new test set are added without changing the model.
The phrase of a column follows a written rule.
On Merlin and the Bonn cohort it is one clinical noun phrase per finding, in the wording of the Merlin training reports or the plain clinical name. It equals the baselines' noun except for three findings (``free intraperitoneal air'' for free air, ``pulmonary nodule'' for lung nodule and ``septal thickening'' for interlobular septal thickening).
On CT-RATE it is the official label in lower case.
On Gastric-X it is the phrase of the same finding on Merlin.
On TriALS it follows the rule of Merlin.
On CancerVerse it is ``\textit{adjective} malignancy'' (hepatic malignancy for the liver), the plain clinical name, set by rule and not chosen on any score. As on the other test sets, the baselines are asked with the test set's own noun (``\{organ\} cancer'', \cref{supp:sec-baselines}) and our model with its phrase rule.

\paragraph{Structures named by an LLM}
The final model scores each finding in the structures that an LLM, the router (Qwen3.5-4B), names for its phrase (\cref{sec:method-encoder}).
The router's prompt holds 25 structure names (built from the \nPromptsTime{} masks segmented per scan, \cref{supp:sec-arch}; the lungs from the five lobes), three general principles that name no finding (take the most specific structure; take every structure where the finding commonly occurs; send what is not in the list to the structure that contains it or lies next to it), and \routeK{} examples: the finding texts of the training reports that are closest to the phrase in the model's frozen text encoder, each with the structures to which the training reports attach it at least \nRouteMinMentions{} times.
The list is a choice of this benchmark, not a limit of the model: the benchmark segments its structures once per scan, before any finding is scored, and a user who names the structure in the prompt needs no router (\cref{sec:method-encoder}); \cref{supp:sec-hostruct} scores findings at structures that no classification example contains.
The examples come from every finding text with at least \routePoolMin{} mentions in the Merlin and CT-RATE training reports (\routePool{} texts); no validation or test report enters them, and no line of the prompt is written for a finding.
A finding that the training reports name is thus scored where they place it, and any other phrasing where they place similar findings (prompt: \cref{supp:router-prompt}).
The router was fixed on Merlin validation.
The router also flags findings that state that a whole structure is missing; on these test sets it flags only the surgically absent gallbladder.
\begin{figure}[t]
  \centering
  \fbox{\parbox{0.95\linewidth}{\raggedright\frenchspacing\scriptsize\ttfamily
  You are a radiology report analyst. A CT model segments anatomical structures and scores a finding inside them. Given a FINDING in free text and a list of STRUCTURES, return the structures in which a radiologist reading a chest, abdomen and pelvis CT would report this finding.\par\medskip
  Rules: assign the finding to the MOST SPECIFIC listed structure that holds it. A finding that can occur in several structures gets every listed structure where it commonly occurs, at most five. A finding of something that is not in the list goes to the listed structure that contains it or lies next to it.\par
  Use ONLY names from the list. Set "absent" to true only if the finding states that a WHOLE structure is missing (surgically removed or not present); then "structures" names the missing structure.\par\medskip
  STRUCTURES: \textnormal{\textit{the structures to be segmented, comma-separated}}\par\medskip
  The most similar findings in the training reports and the structures they were reported in:\par
  - \textnormal{\textit{training finding}}: \textnormal{\textit{its structures}}\quad\textnormal{(\routeK{} lines)}\par\medskip
  Answer with one JSON object \char`\{"structures": [names], "absent": true or false\char`\}\ and nothing else.\par\medskip
  FINDING: \textnormal{\textit{the finding's phrase}}}}
  \caption{\textbf{Prompt of the LLM that names the structures of a finding} (\cref{sec:method-encoder}), verbatim. The parts in italics are filled in. The structure list is set once and holds the structures to be segmented, here the 25 of this benchmark. The finding and its examples change with each phrase (\cref{supp:sec-ourtest}).}
  \label{supp:router-prompt}
\end{figure}

\paragraph{Routing table of the ablation models}
For the ablation models, a routing table written by hand maps a finding to the structures that carry it: by its name and by where the Merlin training reports place it.
Findings in places that no structure covers take the neighbouring structures (lymphadenopathy: aorta and colon; ascites: liver, spleen, small bowel and the peritoneal cavity).
On Merlin (\cref{tab:ablation}) the ablation models use an organ-only version of this table (no between-organ regions), so fracture is scored on the spine only and ascites and free air without the peritoneal cavity.
Surgically absent gallbladder is read from the TotalSegmentator gallbladder mask (below \gbVoxThresh{} voxels), as RADAR does with its own mask.

\paragraph{The router against this table}
On the \nRouteTestCols{} columns of the Merlin, CT-RATE, TriALS and CancerVerse test sets together, the router names exactly the table's structures for \nRouteTestSame{} (\routeTestPerPanel; surgically absent gallbladder, which both read from the gallbladder mask, counts as the same).
Of the other \nRouteTestDiff{}, it names only some of the table's structures for \nRouteTestFewer{} (such as the peritoneal cavity alone for ascites), more structures for \nRouteTestMore{} (such as the aorta besides the heart for coronary artery wall calcification), and partly other ones for \nRouteTestOther{} (lymphadenopathy on two test sets, and anasarca).
It also places unseen phrasings. Each of the \nRouteHeldout{} finding texts of the training reports with at least \routePoolMin{} mentions that contain no benchmark phrase was routed with the text itself left out of the router's examples: for \routeLooTop{} the router named the structure to which the training reports attach the text most often, and for \routeLooExact{} exactly the reports' structures.
On Merlin validation, with an earlier checkpoint of the final model and its own masks, scoring every column in the router's structures instead of the table's changes AUROC by \routeValVsTableAuth{} on the authors' labels and by \routeValVsTableOurs{} on our LLM labels.

\paragraph{Masks and structures}
The ablation models use TotalSegmentator's masks, as in their training, for the organs and the between-organ regions. The peritoneal cavity comes from TotalSegmentator's trunk-cavity model, and a kidney cyst counts as part of the kidney.
The final model uses its own masks. It prompts each structure with the name under which its segmentation label is trained; no prompt is chosen on any score.
Its training examples use the masks that the segmentation start predicts on every training scan (peritoneal cavity: below). Of each mask the examples keep the largest connected piece and every piece of at least a tenth of its size (structures that come in pieces, such as the bowel, ribs, veins and aorta, keep all of them).
No structure falls back to TotalSegmentator at test time; the agreement of its own masks with TotalSegmentator's is reported for information (\cref{supp:sec-segkept}).

Besides the organs, the \nRegions{} between-organ regions that an organ list leaves out (the peritoneal cavity, the large veins, the left and right ribs, the sternum, and the left and right hip bones with the femurs) and organ parts (sides of paired organs, lung lobes, single vertebrae, liver segments) are structures in their own right.
Our peritoneal cavity is the abdominal cavity together with the organs inside it and spans the whole abdomen. The ablation models that score over the mask read it at \cavityRes{} so that one window holds it; the final model reads it like every other structure, in its window at the scan's own spacing. The segmentation data do not label it, so its training examples use TotalSegmentator's cavity model and organs, and the final model learns to segment it in its segmentation steps (\cref{sec:method-rows}), on Merlin training scans.

The model is scored on the same scan--finding pairs as every other row of \cref{tab:main}, which the labels alone define; no mask decides whether a pair exists. Where its own mask of a structure has fewer than \ownMinVox{} voxels, the pair takes the finding's lowest score; surgically absent gallbladder instead scores 1 (0 otherwise). For the CancerVerse duodenum it takes the highest score over its own small bowel, duodenum and peritoneal cavity (\cref{supp:sec-plans}); anasarca stays unanswered (\cref{supp:sec-t1notes}).

\paragraph{Preprocessing}
Volumes are reoriented to RAS by the image loader of our segmentation training, z-scored per image and read at their own voxel spacing. CT-RATE volumes instead come resampled to a fixed spacing, not to a fixed grid: the \ctrateIso{} isotropic copy that Ours and the Merlin + CT-RATE ablation model also train on (clipped to \ctrateClip{} before the z-score).
On the external test sets, a scan whose thickest voxel axis is \thickMin{} or more is resampled along that axis to \zResample{} before scoring (\nZTri{} TriALS, \nZCV{} CancerVerse, \nZGX{} of the \nScansGX{} Gastric-X scans and \nZExt{} of the Bonn cohort). Merlin test has \nMerThick{} studies with such slices, and they are read at their own spacing.

\subsection{Missing scores, terms for differences, untuned choices and reproduction}
\label{supp:sec-nottuned}
\paragraph{Missing scores}
Every row of \cref{tab:main} is scored on the same labelled scan--finding pairs; a pair that a model cannot score is not dropped but takes that model's lowest score for the finding, so it counts as a negative call, and a finding a model never answers is one constant (AUROC 50).
(The ablations and the models of \cref{supp:sec-ablsetup} were scored on the scan--finding pairs that every compared row scored.)
This covers the absent or incomplete structures of RADAR, RADAR+, RADAR+ ft and fVLM (whose own metric scripts set such pairs to 0), structures absent from a scan for our rows, and scans a model still fails on after one rerun.
The share of each test set's labelled scan--finding pairs that is filled this way, in percent:\\[2pt]
{\footnotesize\setlength{\tabcolsep}{2pt}\begin{tabular}{@{}lcccccc@{}}
\toprule
 & Merlin & CT-RATE & TriALS & CancerV. & Gastric-X & Bonn\\
\midrule
\method & \fillOursMer & \fillOursCtr & \fillOursTri & \fillOursCV & \fillOursGX & \fillOursExt\\
RADAR & 0.0 & 0.4 & 0.4 & 6.9 & 0.2 & 2.4\\
RADAR+ & 0.1 & 0.0 & 0.5 & 8.7 & 5.1 & 3.2\\
RADAR+ ft & 0.1 & 0.0 & 0.4 & 8.0 & 4.4 & 3.0\\
\bottomrule
\end{tabular}}\\[2pt]
Every other baseline scores every scan--finding pair it is shown on in \cref{tab:main}.
For \method, a pair is filled when it finds no mask of the structure, or one of fewer than \ownMinVox{} voxels, with two exceptions: on Merlin, such pairs are \fillOursMerMask\,\% and the rest is the anasarca column, and on CT-RATE they are the pairs of four volumes it did not score.
\method{} never answers three columns, which are therefore constants (AUROC 50): anasarca on Merlin and on the Bonn cohort, and the uterus on CancerVerse (\cref{supp:sec-t1notes,supp:sec-testsets}).
The bootstrap resamples patients, or studies where no patient identifier exists.

\paragraph{Terms for a difference}
Of the terms of \cref{sec:stats}, the first that holds applies.\\[2pt]
{\footnotesize\setlength{\tabcolsep}{3pt}\begin{tabular}{@{}ll@{}}
\toprule
Term & When it applies (95\,\% CI of the difference)\\
\midrule
ahead of & CI above 0, upper end above $+\claimMargin$\\
on par & CI inside $\pm\claimMargin$, includes 0\\
within \claimMargin{} of & CI inside $\pm\claimMargin$, excludes 0 (slightly ahead\,/\,behind)\\
trails & CI below 0, lower end below $-\claimMargin$\\
inconclusive & anything else\\
\bottomrule
\end{tabular}}\\[2pt]
No term is corrected for multiplicity; each describes one comparison on its own.
With a Bonferroni correction over the 72 comparisons of \cref{supp:deltas} (post hoc; each side of the CI scaled to $z = 3.39$), every term holds except ``ahead of'' against RadFinder and RADAR+ ft on CancerVerse, which become inconclusive.

\paragraph{Terms for single-run ablations}
Our ablations are single runs, except the ablation model that serves as their reference, which has \ablRuns{} runs (run-to-run SD \ablRefSD{} points), and the reruns of \cref{supp:sec-seeds}. A difference ``adds'' (``costs'' when negative) when $|\Delta| / \sqrt{\mathrm{SE}^2 + 2s^2} \geq 2$ and is ``small'' otherwise. Which $s$ enters depends on the table.
For the components of \cref{supp:sec-components}, $s$ is assumed, at 0.5 and at 1.0: ``adds'' when the test passes for both.
For the encoder starts of \cref{tab:ablation} and the later ablations (\cref{tab:lookread}, \cref{supp:sec-ablations}), $s$ is measured: the SD of the reference's first three runs, $s = \iaSDexact$; with the four-run SD of \cref{sec:stats} (\ablRefSD) or the pooled SD of \cref{supp:sec-seeds} (\seedPoolAuth), none of these words changes; \cref{supp:sec-seeds} repeats seven of these models with three runs each.

\paragraph{What was not tuned on test data}
No prompt, template, noun, routing entry, crop region, input layout, mask source, thick-slice rule or checkpoint was chosen on a test set.
Each of these except the checkpoint was chosen on Merlin validation, on training volumes, on the CT-RATE development split or by a written rule.
The final model is evaluated at its last checkpoint; no checkpoint was picked by a validation score.
NV-Reason-CT's region per Merlin finding was chosen by its authors on Merlin test; we use it as published.

\paragraph{Reproduction}
\Cref{supp:repro} sets each baseline's published number on its home protocol against our harness on that protocol.
Over all lines of \cref{supp:repro}, our harness lies between \reproDGLINTEighteen{} and \reproDCOLIPRI{} of the paper, and between \reproDGLINTEighteen{} and \reproDTriHepMet{} where the protocol matches exactly (the same cases, labels and findings); the published value lies inside our confidence interval on \nReproInCI{} of the \nReproWithCI{} lines that have one.
Of the other five, three lie above the published value and two below it, both GLINT-CT's (\reproDGLINTEighteen{} and \reproDGLINTSixteen); Ours leads GLINT-CT on CT-RATE by \dCtrFinGLINT.
With their own prompt tables, %
RADAR+ and RADAR+ ft match their published means on RADAR's \nRadarInScope{} in-scope Merlin findings (both differences below 0.05 points).

\begin{table*}[t]
  \centering
  \scriptsize
  \renewcommand{\cifont}{\tiny}
  \setlength{\tabcolsep}{3pt}
  \renewcommand{\arraystretch}{1.1}
  \begin{tabular}{@{}L{1.6cm} L{2.4cm} l l r l L{4.0cm}@{}}  %
    \toprule
    \textbf{Model} & \textbf{Home protocol} & \textbf{Published} & \textbf{Our harness} & $\Delta$ & \textbf{Match} & \textbf{Where the protocols still differ}\\
    \midrule
    CT-CLIP & CT-RATE valid, \nColsCTRATE{} labels & \pubCTCLIPCtr~\cite[Fig.~4a]{ct-rate} & \ctclipAnchorEighteen & \reproDCTCLIP & approx. & theirs one volume per scan (\nCtrScansPub), ours every reconstruction (\nCTRATEValid)\\
    COLIPRI & CT-RATE valid, \nColsCTRATECommon{} labels & \pubCOLIPRICtr~\cite[Tab.~2]{wald2026comprehensivelanguageimagepretraining3d} & \aucCtrCOLIPRI & \reproDCOLIPRI & approx. & their volume count not stated; ours on all \nCTRATEValid{} volumes\\
    Merlin & Merlin test, \nColsMerlin{} findings & \pubMerlinMer~\cite[Tab.~1]{zhang2026radar}\textsuperscript{a} & \aucMerMerlin & \reproDMerlin & approx. & reported by another group on \nMerlinTestPub{} scans, prompt not stated; ours the \nMerlinTest{} labelled studies, shared pair\\
    Jolia, global head & CT-RATE valid, \nColsCTRATE{} labels & \pubJoliaGCtr~\cite[Tab.~14]{khlaut2026joliaconceptlevelvisionlanguagealignment} & \joliaGAnchorEighteen & \reproDJoliaGCtr & approx. & theirs one volume per scan (\nCtrScansPub), ours every reconstruction\\
     & Merlin test, \nColsMerlin{} findings & \pubJoliaGMer~\cite[Tab.~14]{khlaut2026joliaconceptlevelvisionlanguagealignment} & \aucMerJoliaG & \reproDJoliaGMer & approx. & theirs \nMerlinTestPub{} volumes, ours \nMerlinTest{} on the common scan--finding pairs\\
    fVLM & CT-RATE valid, \nColsCTRATECommon{} labels & \pubFVLMCtr~\cite[Tab.~2]{shui2025largescalefinegrainedvisionlanguagepretraining} & \fvlmAnchorSixteen & \reproDFVLM & approx. & their volume count not stated; prompts, preprocessing and organ masks as released\\
    GLINT-CT & CT-RATE valid, \nColsCTRATE{} labels & \pubGLINTEighteen~\cite[Sec.~5.1]{park2026glintsparselygatedvisionlanguage} & \glintAnchorEighteen & \reproDGLINTEighteen & exact & none found: same \nCTRATEValid{} volumes, labels, template and preprocessing\\
     & CT-RATE valid, \nColsCTRATECommon{} labels & \pubGLINTSixteen~\cite[Sec.~5.1]{park2026glintsparselygatedvisionlanguage} & \glintAnchorSixteen & \reproDGLINTSixteen & exact & as above\\
    RADAR+ & Merlin test, \nRadarInScope{} in-scope findings & \pubRADARpMer~\cite[Tab.~1]{zhang2026radar} & \radarpOwnTwentyOne & \reproDRADARpOwn & approx. & its own table; ours \nMerlinTest{} studies on the common scan--finding pairs, no CI\textsuperscript{c}; the shared pair gives \radarpAnchorTwentyOne\\
    RadFinder & CT-RATE valid, \nColsCTRATE{} labels & \pubRadFinderCtr~\cite[Tab.~1]{ging2026learningreadlookdiseaseaware} & \radfinderAnchorEighteen & \reproDRadFinder & approx. & theirs all \nCtrVolsAll{} volumes, ours without the non-chest scans; the template of its released evaluation code; no CI\\
    RADAR & Merlin test, \nRadarInScope{} in-scope findings & \pubRADARMer~\cite[Tab.~1]{zhang2026radar} & \radarAnchorTwentyOne & \reproDRADAR & approx. & theirs \nMerlinTestPub{} scans, ours \nMerlinTest; abstentions dropped (their script scores them as 0)\\
     & TriALS-Report test, hepatic metastases & \pubTriRADARHepMet\textsuperscript{b} & \triRADARHepMet & \reproDTriHepMet & exact & one finding; same \nTriALS{} scans and label column\\
     & TriALS-Report test, metastatic disease & \pubTriRADARMet\textsuperscript{b} & \triRADARMet & \reproDTriMet & exact & as above\\
    RADAR+ ft & Merlin test, \nRadarInScope{} in-scope findings & \pubRADARpftMerTwentyOne~\cite[Tab.~1]{zhang2026radar} & \radarpftOwnTwentyOne & \reproDRADARpftTwentyOne & approx. & as RADAR+ above, no CI\textsuperscript{c}\\
     & Merlin test, \nColsMerlin{} findings & \pubRADARpftMer~\cite[Tab.~1]{zhang2026radar} & \aucMerRADARpft & \reproDRADARpft & approx. & its table names \nRpNatMer{} findings, the others use the shared pair; findings outside its anatomy on our routing; common scan--finding pairs\\
    NV-Reason-CT & CT-RATE valid, \nColsCTRATE{} labels & \pubNVReasonCtr~\cite[Tab.~3]{myronenko2026nvreasonct3dvisuallanguage} & \nvAnchorEighteen & \reproDNVCtr & exact & none found: same \nCTRATEValid{} volumes, labels and question\\
     & Merlin test, \nColsMerlin{} findings & \pubNVReasonMer~\cite[Tab.~5]{myronenko2026nvreasonct3dvisuallanguage} & \aucMerNVReason & \reproDNVMer & approx. & theirs balanced (\nNVMerPairs{} pairs) with a prompt chosen on the test set; ours every labelled study\\
    \bottomrule
  \end{tabular}
  \caption{\textbf{Reproduction of published numbers.} Each baseline of \cref{tab:main} on the protocol its paper reports, against our harness on that protocol: macro AUROC, on TriALS-Report one finding per line, [95\,\% CI] where the source gives one; $\Delta$ = ours $-$ published, computed before rounding, so it can differ by 0.1 from the difference of the printed values.
  Exact: the same cases, labels and findings; approx.: they differ as the last column says.
  Our values come from the prediction files that \cref{tab:main} uses, and their CIs from each protocol's own bootstrap, so the CIs can differ from those of \cref{tab:main} in the last digit.
  \textsuperscript{a}\,Merlin's paper reports F1 only (\pubMerlinMerFone{} on balanced findings); this AUROC is another group's evaluation of Merlin.
  \textsuperscript{b}\,The TriALS-Report authors' zero-shot RADAR on the same test scans, from their code repository~\cite{elbakry2026multicenterbenchmarkabdominaldisease}.
  \textsuperscript{c}\,Mean of the per-finding AUROCs of \cref{tab:main}'s Merlin evaluation over RADAR's \nRadarInScope{} findings; this mean has no CI.}
  \label{supp:repro}
\end{table*}

\subsection{Plans}
\label{supp:sec-plans}

The test-time choices of \cref{supp:sec-nottuned} were written down in a plan before the test evaluation that \cref{tab:main} reports. Two further choices for the final model were made on validation data.
It is scored over the whole window: on Merlin validation (our LLM labels), scoring over the window instead of the mask changes AUROC by \awValD{} on the named structure and by \anValD{} when the finding is scored in a neighbour's window, the case in which the named structure or its mask misses the finding; \cref{tab:lookread}(a) and (e) give both on test.
Its CancerVerse duodenum column takes the highest of its scores in the windows around its own small bowel, duodenum and peritoneal cavity.

\section{Full results}
\label{supp:sec-results}
This section extends \cref{tab:main}: notes to its cells, the paired differences behind its words, AUPRC and sensitivity, results per finding and by finding type, and the validation gate the final model passed.

\subsection{Notes to Table 1}
\label{supp:sec-t1notes}

\paragraph{Cells and columns}
Merlin: our anasarca score is a constant (AUROC 50). CT-RATE: medical material and lymphadenopathy are left out for every row, as in fVLM's protocol. Bonn cohort: the findings of the Merlin and CT-RATE columns; our anasarca score is a constant there too.

\paragraph{Jolia and fVLM}
\textsuperscript{\S}\,Jolia may have trained on test scans of Merlin and CT-RATE: its stated count of 74,434 pairs is the sum of the train and test splits in its own table (\cref{supp:budget} lists the 67,733 of its train split).
fVLM's cells: its released checkpoint knows \nOrgansFVLM{} chest organs, so \cref{tab:main} shows it on CT-RATE alone, its own 16-finding protocol. On the other test sets it abstains, by design, on findings outside these organs and on scans whose mask lacks the finding's organ (\nFVLMNoOrganMer{} Merlin scans and \nFVLMNoOrganExt{} of the Bonn cohort hold none of them). Counting each finding it cannot answer as 50, as for every row, it scores \aucMerFVLMfill{} on Merlin, \aucTriFVLMfill{} on TriALS-Report, \aucCVFVLMfill{} on CancerVerse, \aucGXFVLMfill{} on Gastric-X and \aucExtFVLMfill{} on the Bonn cohort (paired differences with our row: \cref{supp:deltas}); over the findings it answers alone, \aucMerFVLM, \aucTriFVLM, \aucCVFVLM, \aucGXFVLM{} and \aucExtFVLM{} (the last three without a CI), in the same order.

\paragraph{Shaded header}
The shaded columns (TriALS-Report, CancerVerse, Gastric-X, \extcohortHead) are external for every row except NV-Reason-CT on CancerVerse, as far as can be checked (\cref{supp:sec-budget,supp:sec-testsets}).

\paragraph{Merlin finding counts}
\Cref{tab:main} uses all \nColsMerlin{} official findings, and \cref{tab:ablation} the \nColsMerlinCommon{} without anasarca. The held-out findings and \cref{tab:grounding} use \nFoldFindings{}, without anasarca, surgically absent gallbladder and lymphadenopathy.
\subsection{Paired differences}
\label{supp:sec-deltas}

\Cref{supp:deltas} gives the paired difference behind every comparison in \cref{tab:main}.
\begin{table*}[t]
  \centering\scriptsize
  \renewcommand{\cifont}{\tiny}\setlength{\tabcolsep}{2.5pt}
  \heattrue\heatfillfalse  %
  \newcommand{\w}[1]{\,{\tiny\itshape #1}}
  \begin{tabular}{@{}lcccccc@{}}
    \toprule
     & \textbf{Merlin test} & \textbf{CT-RATE valid} & \textbf{TriALS-Report} & \textbf{CancerVerse} & \textbf{Gastric-X} & \textbf{\extcohortHead}\\
    \midrule
        CT-CLIP           & \dMerFinCTCLIP\vAhead & \dCtrFinCTCLIP\vAhead & \dTriFinCTCLIP\vAhead & \dCVFinCTCLIP\vAhead & \dGXFinCTCLIP\vAhead & \dExtFinCTCLIP\vAhead\\
    COLIPRI           & \dMerFinCOLIPRI\vAhead & \dCtrFinCOLIPRI\vAhead & \dTriFinCOLIPRI\vAhead & \dCVFinCOLIPRI\vAhead & \dGXFinCOLIPRI\vAhead & \dExtFinCOLIPRI\vAhead\\
    Merlin            & \dMerFinMerlin\vAhead & \dCtrFinMerlin\vAhead & \dTriFinMerlin\vAhead & \dCVFinMerlin\vAhead & \dGXFinMerlin\vAhead & \dExtFinMerlin\vAhead\\
    Jolia, global     & \dMerFinJoliaG\vAhead & \dCtrFinJoliaG\vAhead & \dTriFinJoliaG\vAhead & \dCVFinJoliaG\vAhead & \dGXFinJoliaG\vAhead & \dExtFinJoliaG\vAhead\\
    Jolia, per-organ  & \dMerFinJoliaO\vAhead & \dCtrFinJoliaO\vAhead & \dTriFinJoliaO\vAhead & \dCVFinJoliaO\vAhead & \dGXFinJoliaO\vAhead & \dExtFinJoliaO\vAhead\\
    fVLM              & \dMerFinFVLM\vAhead & \dCtrFinFVLM\vAhead & \dTriFinFVLM\vAhead & \dCVFinFVLM\vAhead & \dGXFinFVLM\vAhead & \dExtFinFVLM\vAhead\\
    GLINT-CT          & \dMerFinGLINT\vAhead & \dCtrFinGLINT\vAhead & \dTriFinGLINT\vAhead & \dCVFinGLINT\vAhead & \dGXFinGLINT\vAhead & \dExtFinGLINT\vAhead\\
    RADAR+            & \dMerFinRADARp\vAhead & \dCtrFinRADARp\vAhead & \dTriFinRADARp\vAhead & \dCVFinRADARp\vAhead & \dGXFinRADARp\vAhead & \dExtFinRADARp\vAhead\\
    RadFinder         & \dMerFinRadFinder\vAhead & \dCtrFinRadFinder\vAhead & \dTriFinRadFinder\vAhead & \dCVFinRadFinder\vAhead & \dGXFinRadFinder\vAhead & \dExtFinRadFinder\vAhead\\
    RADAR             & \dMerFinRADAR\vAhead & \dCtrFinRADAR\vAhead & \dTriFinRADAR\vAhead & \dCVFinRADAR\vIncon & \dGXFinRADAR\vIncon & \dExtFinRADAR\vAhead\\
    RADAR+ ft         & \dMerFinRADARpft\vAhead & \dCtrFinRADARpft\vAhead & \dTriFinRADARpft\vAhead & \dCVFinRADARpft\vAhead & \dGXFinRADARpft\vIncon & \dExtFinRADARpft\vAhead\\
    NV-Reason-CT      & \dMerFinNVReason\vAhead & \dCtrFinNVReason\vPar & \dTriFinNVReason\vAhead & \dCVFinNVReason\vAhead & \dGXFinNVReason\vAhead & \dExtFinNVReason\vAhead\\
    \bottomrule
  \end{tabular}
  \caption{\textbf{Paired differences behind \cref{tab:main}.} Macro AUROC of our model minus the row's, with the CI that decides its term (\cref{sec:stats}), and that term (\vAhead{} ahead of, \vPar{} on par, \vIncon{} inconclusive, \vTrails{} trails). Ours of \cref{tab:main}, one training run, test-only CI, on the scans and findings of \cref{tab:main}; fVLM, shown in \cref{tab:main} on CT-RATE only, is here on all six.}
  \label{supp:deltas}
\end{table*}

\subsection{AUPRC and sensitivity at 90\,\% specificity}
\label{supp:sec-auprc}
\begin{table*}[t]
  \centering
  \scriptsize
  \renewcommand{\cifont}{\tiny}
  \setlength{\tabcolsep}{3pt}
  \setlength{\aboverulesep}{0.8pt}
  \setlength{\belowrulesep}{0.8pt}
  \heatfalse  %
  \begin{tabular}{@{}lcccccc}
    \toprule
     & & & \multicolumn{4}{>{\columncolor{exttint}}c}{\textit{Outside every model's training data} except cells marked \indist} \\
     & \textbf{Merlin} & \textbf{CT-RATE} & \extcell\textbf{TriALS-Report} & \extcell\textbf{CancerVerse} & \extcell\textbf{Gastric-X} & \extcell\textbf{Bonn} \\
    \textbf{Method} & \cite{blankemeier2026merlincomputedtomographyvisionlanguage} & \cite{ct-rate} & \extcell\cite{trials_challenge,elbakry2026multicenterbenchmarkabdominaldisease} & \extcell\cite{LiWen_CancerVerse_MICCAI2026} & \extcell\cite{lu2026gastric} & \extcell \\
    \midrule
    \multicolumn{7}{@{}l}{\textbf{(a) Macro AUPRC}}\\
    \multicolumn{7}{c}{\textit{Public training data}}\\
    CT-CLIP~\cite{ct-rate} & \auc{38.0}{37.2}{40.0} & \auc{37.8}{36.3}{39.8}\indist & \auc{24.6}{23.2}{27.8} & \auc{5.4}{5.1}{6.1} & \auc{24.0}{23.2}{25.4} & \auc{15.9}{15.6}{17.0}\\
    COLIPRI~\cite{wald2026comprehensivelanguageimagepretraining3d} & \auc{51.8}{50.8}{54.0} & \auc{53.6}{52.1}{55.5}\indist & \auc{33.2}{31.3}{36.7} & \auc{7.5}{7.0}{8.8} & \auc{26.1}{25.2}{28.2} & \auc{26.7}{26.3}{28.3}\\
    Merlin~\cite{blankemeier2026merlincomputedtomographyvisionlanguage} & \auc{57.4}{56.2}{59.6}\indist & \auc{28.5}{27.3}{30.1} & \auc{33.1}{31.4}{37.3} & \auc{9.8}{9.2}{11.3} & \auc{30.5}{29.1}{33.5} & \auc{23.0}{22.6}{24.4}\\
    Jolia~\cite{khlaut2026joliaconceptlevelvisionlanguagealignment}, global & \auc{51.0}{49.9}{53.0}\indist & \auc{42.2}{40.8}{44.1}\indist & \auc{25.4}{24.0}{28.5} & \auc{5.6}{5.2}{6.6} & \auc{28.3}{27.2}{30.9} & \auc{21.1}{20.6}{22.6}\\
    Jolia, per-organ & \auc{50.8}{49.8}{52.7}\indist & \auc{41.6}{40.1}{43.3}\indist & \auc{24.9}{23.5}{28.1} & \auc{4.8}{4.5}{5.4} & \auc{26.4}{25.2}{29.0} & \auc{16.5}{16.1}{17.6}\\
    fVLM~\cite{shui2025largescalefinegrainedvisionlanguagepretraining} & \greyed{chest only} & \auc{47.5}{46.0}{49.4}\indist & \greyed{chest only} & \greyed{chest only} & \greyed{chest only} & \greyed{chest only}\\
    GLINT-CT~\cite{park2026glintsparselygatedvisionlanguage} & \auc{52.7}{51.7}{54.9} & \auc{57.7}{56.0}{59.8}\indist & \auc{36.4}{34.2}{40.2} & \auc{10.7}{9.7}{12.6} & \auc{32.6}{31.2}{35.4} & \auc{31.2}{30.7}{33.0}\\
    RADAR+~\cite{zhang2026radar} & \auc{66.8}{65.7}{68.6}\indist & \auc{42.8}{41.4}{44.6} & \auc{35.8}{34.1}{39.2} & \auc{13.1}{11.6}{15.9} & \auc{38.5}{36.3}{41.5} & \auc{29.4}{28.7}{31.2}\\
    \multicolumn{7}{c}{\textit{Private training data included}}\\
    RadFinder~\cite{ging2026learningreadlookdiseaseaware} & \auc{62.7}{61.6}{64.5}\indist & \auc{58.0}{56.0}{60.2}\indist & \auc{40.6}{38.9}{43.8} & \auc{15.3}{14.0}{18.0} & \auc{33.3}{31.2}{36.5} & \auc{33.5}{32.7}{35.4}\\
    RADAR~\cite{zhang2026radar} & \auc{66.0}{64.8}{67.9} & \auc{32.9}{31.6}{34.4} & \auc{45.7}{43.8}{49.2} & \auc{24.3}{21.2}{28.1} & \auc{41.8}{39.6}{45.2} & \auc{31.1}{30.5}{33.0}\\
    RADAR+ ft & \auc{72.5}{71.4}{74.2}\indist & \auc{40.4}{39.3}{41.9} & \auc{43.8}{41.8}{47.4} & \auc{16.4}{14.0}{20.5} & \auc{51.2}{48.5}{54.8} & \auc{34.9}{34.1}{36.8}\\
    NV-Reason-CT~\cite{myronenko2026nvreasonct3dvisuallanguage} & \auc{63.3}{62.1}{65.2} & \auc{65.9}{64.2}{67.7}\indist & \auc{44.1}{41.9}{47.8} & \auc{16.1}{14.8}{18.3}\indist & \auc{36.2}{34.4}{39.6} & \auc{32.6}{31.6}{34.5}\\
    \midrule
    \textbf{Ours} & \auc{76.9}{75.8}{78.3}\indist & \auc{62.9}{61.2}{64.8}\indist & \auc{55.7}{53.5}{59.5} & \auc{26.2}{24.0}{30.1} & \auc{46.1}{43.3}{50.0} & \auc{39.7}{38.9}{41.9}\\
    \textit{Chance (mean prevalence)} & 30.9 & 19.4 & 16.1 & 4.4 & 21.3 & 12.1\\
    \midrule
    \multicolumn{7}{@{}l}{\textbf{(b) Macro sensitivity at 90\,\% specificity}}\\
    \multicolumn{7}{c}{\textit{Public training data}}\\
    CT-CLIP~\cite{ct-rate} & \auc{19.6}{17.6}{21.6} & \auc{33.4}{31.2}{35.7}\indist & \auc{19.7}{17.1}{23.0} & \auc{13.1}{10.7}{16.3} & \auc{11.9}{9.6}{14.2} & \auc{15.2}{13.7}{16.7}\\
    COLIPRI~\cite{wald2026comprehensivelanguageimagepretraining3d} & \auc{40.5}{38.3}{43.5} & \auc{53.4}{51.1}{55.5}\indist & \auc{29.2}{26.2}{33.0} & \auc{21.8}{16.9}{26.0} & \auc{15.2}{12.5}{18.0} & \auc{33.7}{31.9}{35.7}\\
    Merlin~\cite{blankemeier2026merlincomputedtomographyvisionlanguage} & \auc{49.7}{47.3}{52.6}\indist & \auc{21.5}{20.1}{23.3} & \auc{30.9}{28.3}{34.9} & \auc{24.9}{21.8}{29.1} & \auc{23.1}{19.6}{27.5} & \auc{29.4}{27.7}{31.2}\\
    Jolia~\cite{khlaut2026joliaconceptlevelvisionlanguagealignment}, global & \auc{38.2}{36.0}{40.6}\indist & \auc{37.6}{35.6}{40.0}\indist & \auc{20.4}{17.8}{23.5} & \auc{13.2}{10.7}{16.6} & \auc{20.5}{17.7}{23.9} & \auc{25.2}{23.6}{26.9}\\
    Jolia, per-organ & \auc{40.3}{37.7}{42.9}\indist & \auc{37.8}{35.9}{39.8}\indist & \auc{18.8}{16.4}{22.2} & \auc{6.7}{5.3}{8.9} & \auc{16.6}{13.8}{20.3} & \auc{17.0}{15.3}{18.6}\\
    fVLM~\cite{shui2025largescalefinegrainedvisionlanguagepretraining} & \greyed{chest only} & \auc{44.0}{42.3}{46.1}\indist & \greyed{chest only} & \greyed{chest only} & \greyed{chest only} & \greyed{chest only}\\
    GLINT-CT~\cite{park2026glintsparselygatedvisionlanguage} & \auc{39.7}{37.8}{42.4} & \auc{58.8}{56.9}{60.7}\indist & \auc{35.0}{30.8}{38.5} & \auc{25.6}{22.0}{30.1} & \auc{25.6}{22.2}{29.2} & \auc{40.4}{38.5}{42.3}\\
    RADAR+~\cite{zhang2026radar} & \auc{60.5}{58.9}{62.8}\indist & \auc{39.5}{37.7}{41.5} & \auc{33.5}{30.0}{36.7} & \auc{38.1}{33.9}{42.2} & \auc{31.3}{27.4}{34.1} & \auc{36.9}{35.3}{39.0}\\
    \multicolumn{7}{c}{\textit{Private training data included}}\\
    RadFinder~\cite{ging2026learningreadlookdiseaseaware} & \auc{55.0}{52.6}{56.8}\indist & \auc{58.0}{55.9}{60.1}\indist & \auc{39.2}{36.2}{42.6} & \auc{38.6}{34.1}{43.0} & \auc{22.6}{19.4}{26.6} & \auc{42.3}{40.6}{43.9}\\
    RADAR~\cite{zhang2026radar} & \auc{60.0}{57.3}{62.5} & \auc{28.3}{26.9}{29.6} & \auc{44.7}{41.6}{48.3} & \auc{50.6}{45.8}{54.1} & \auc{36.5}{32.7}{39.9} & \auc{37.4}{35.4}{39.1}\\
    RADAR+ ft & \auc{70.5}{68.2}{72.0}\indist & \auc{35.4}{33.7}{37.0} & \auc{44.1}{41.0}{47.8} & \auc{44.1}{39.3}{48.7} & \auc{49.3}{45.7}{52.5} & \auc{42.2}{40.3}{44.2}\\
    NV-Reason-CT~\cite{myronenko2026nvreasonct3dvisuallanguage} & \auc{57.2}{54.8}{59.4} & \auc{68.0}{66.0}{69.6}\indist & \auc{43.1}{39.8}{47.1} & \auc{33.7}{30.4}{38.5}\indist & \auc{33.0}{28.8}{36.2} & \auc{40.5}{38.6}{42.7}\\
    \midrule
    \textbf{Ours} & \auc{77.9}{75.1}{79.5}\indist & \auc{63.8}{61.8}{66.0}\indist & \auc{58.1}{54.8}{61.8} & \auc{53.9}{49.6}{59.1} & \auc{45.1}{40.7}{48.0} & \auc{49.9}{48.3}{51.9}\\
    \bottomrule
  \end{tabular}
  \caption{\textbf{Macro AUPRC and sensitivity at 90\,\% specificity on the six test sets of \cref{tab:main}.} Same scans, findings, labels and predictions as \cref{tab:main}; values in percent [95\,\% CI]; for average precision the percentile intervals need not be centred on the estimate. A scan--finding pair a model leaves without a score takes that model's lowest score, so a finding it never answers scores its prevalence in (a) and 0 in (b). (a)~Average precision; chance is the mean prevalence over the findings of each test set. (b)~For each finding, the highest sensitivity among the thresholds that keep a specificity of at least 90\,\% on that test set, read off the test ROC curve; it describes the curve at low false-positive rates and is not a threshold fixed in advance (random scores give about 10). \indist\,In-distribution.}
  \label{supp:auprc}
\end{table*}

\Cref{supp:auprc} describes the predictions behind \cref{tab:main} with two metrics that weigh the positives of rare findings more than AUROC does: average precision, and the sensitivity at 90\,\% specificity read off each finding's test ROC curve. Both are descriptive; no paired difference or claim rests on them.

\subsection{Per finding and by finding type}
\label{supp:sec-perfinding}

\paragraph{Per-finding results}
\Cref{supp:pf_merlin,supp:pf_ctrate,supp:pf_cv,supp:pf_ext} give the AUROC of every finding behind four columns of \cref{tab:main}, and \cref{supp:pf_trials,supp:pf_gx} (at the end of this supplement) behind the other two, from the same evaluations and for every row; they are descriptive (no claim rests on a single finding).

\begin{table*}[tp]  %
  \heattrue\heatrange{50}{100}
  \centering
  \scriptsize
  \setlength{\tabcolsep}{1.7pt}
  \begin{tabular}{@{}lrcccccccccccccc@{}}
    \toprule
     &  & \multicolumn{8}{c}{\textit{Public data}} & \multicolumn{4}{c}{\textit{Private data}} & \\
    \cmidrule(lr){3-10}\cmidrule(lr){11-14}
    \textbf{Finding} & \textbf{pos.} & \makecell[b]{CT-CLIP} & \makecell[b]{COLIPRI} & \makecell[b]{Merlin\indist} & \makecell[b]{Jolia\\glob.\textsuperscript{\S}\indist} & \makecell[b]{Jolia\\organ\textsuperscript{\S}\indist} & \makecell[b]{fVLM} & \makecell[b]{RADAR+\indist} & \makecell[b]{GLINT-\\CT} & \makecell[b]{Rad-\\Finder\indist} & \makecell[b]{RADAR} & \makecell[b]{RADAR+\\ft\indist} & \makecell[b]{NV-Rea-\\son-CT} & \makecell[b]{\textbf{Ours}\indist} & \makecell[b]{Ours\\95\,\% CI}\\
    \midrule
    submucosal edema & 144 & \heat{58.3}58.3 & \heat{71.0}71.0 & \heat{71.3}71.3 & \heat{65.5}65.5 & \heat{75.5}75.5 & -- & \heat{87.9}87.9 & \heat{72.8}72.8 & \heat{75.0}75.0 & \heat{88.9}88.9 & \heat{88.4}88.4 & \heat{75.1}75.1 & \heat{94.1}\textbf{94.1} & 91.3--96.7\\
    renal hypodensities & 122 & \heat{66.3}66.3 & \heat{70.9}70.9 & \heat{68.8}68.8 & \heat{65.9}65.9 & \heat{66.6}66.6 & -- & \heat{81.2}81.2 & \heat{64.2}64.2 & \heat{68.5}68.5 & \heat{91.1}\textbf{91.1} & \heat{90.6}90.6 & \heat{73.9}73.9 & \heat{91.1}91.1 & 88.6--93.3\\
    aortic valve calcification & 72 & \heat{75.7}75.7 & \heat{95.8}95.8 & \heat{93.9}93.9 & \heat{93.6}93.6 & \heat{91.7}91.7 & \heat{64.5}64.5 & \heat{97.9}\textbf{97.9} & \heat{89.3}89.3 & \heat{96.2}96.2 & \heat{84.4}84.4 & \heat{97.5}97.5 & \heat{95.1}95.1 & \heat{97.4}97.4 & 94.7--99.6\\
    coronary calcification & 63 & \heat{70.9}70.9 & \heat{82.8}82.8 & \heat{86.8}86.8 & \heat{76.4}76.4 & \heat{77.6}77.6 & \heat{55.1}55.1 & \heat{88.6}88.6 & \heat{83.4}83.4 & \heat{83.5}83.5 & \heat{80.2}80.2 & \heat{90.4}90.4 & \heat{83.6}83.6 & \heat{91.9}\textbf{91.9} & 87.9--95.6\\
    thrombosis & 77 & \heat{52.7}52.7 & \heat{53.9}53.9 & \heat{64.6}64.6 & \heat{50.5}50.5 & \heat{50.5}50.5 & -- & \heat{63.7}63.7 & \heat{53.7}53.7 & \heat{51.5}51.5 & \heat{54.3}54.3 & \heat{59.3}59.3 & \heat{61.3}61.3 & \heat{78.7}\textbf{78.7} & 69.6--86.8\\
    metastatic disease & 46 & \heat{55.7}55.7 & \heat{73.2}73.2 & \heat{85.3}85.3 & \heat{81.5}81.5 & \heat{81.5}81.5 & -- & \heat{75.8}75.8 & \heat{88.1}88.1 & \heat{94.0}\textbf{94.0} & \heat{81.0}81.0 & \heat{90.6}90.6 & \heat{86.4}86.4 & \heat{92.1}92.1 & 87.3--96.0\\
    pancreatic atrophy & 161 & \heat{67.6}67.6 & \heat{65.5}65.5 & \heat{77.8}77.8 & \heat{75.2}75.2 & \heat{69.2}69.2 & -- & \heat{91.4}91.4 & \heat{63.7}63.7 & \heat{78.6}78.6 & \heat{93.6}93.6 & \heat{94.0}\textbf{94.0} & \heat{73.7}73.7 & \heat{92.7}92.7 & 90.3--94.6\\
    renal cyst & 546 & \heat{65.7}65.7 & \heat{75.3}75.3 & \heat{67.2}67.2 & \heat{66.3}66.3 & \heat{48.9}48.9 & -- & \heat{84.6}84.6 & \heat{77.6}77.6 & \heat{80.5}80.5 & \heat{94.2}94.2 & \heat{94.4}\textbf{94.4} & \heat{79.4}79.4 & \heat{93.5}93.5 & 92.3--94.6\\
    osteopenia & 147 & \heat{63.9}63.9 & \heat{96.4}96.4 & \heat{93.8}93.8 & \heat{91.2}91.2 & \heat{90.1}90.1 & -- & \heat{94.2}94.2 & \heat{95.2}95.2 & \heat{94.6}94.6 & \heat{77.4}77.4 & \heat{96.2}96.2 & \heat{91.7}91.7 & \heat{97.7}\textbf{97.7} & 96.3--98.7\\
    surgically absent gallbladder & 843 & \heat{41.7}41.7 & \heat{73.9}73.9 & \heat{90.4}90.4 & \heat{96.0}\textbf{96.0} & \heat{77.1}77.1 & -- & \heat{92.7}92.7 & \heat{92.2}92.2 & \heat{88.0}88.0 & \heat{92.3}92.3 & \heat{93.8}93.8 & \heat{84.1}84.1 & \heat{93.9}93.9 & 92.8--95.0\\
    atelectasis & 903 & \heat{61.4}61.4 & \heat{82.2}82.2 & \heat{79.9}79.9 & \heat{77.6}77.6 & \heat{77.5}77.5 & \heat{61.0}61.0 & \heat{88.4}\textbf{88.4} & \heat{76.5}76.5 & \heat{64.8}64.8 & \heat{70.9}70.9 & \heat{86.2}86.2 & \heat{83.4}83.4 & \heat{88.0}88.0 & 86.4--89.4\\
    abdominal aortic aneurysm & 17 & \heat{59.3}59.3 & \heat{88.7}88.7 & \heat{81.9}81.9 & \heat{70.4}70.4 & \heat{63.5}63.5 & \heat{55.5}55.5 & \heat{99.0}99.0 & \heat{81.8}81.8 & \heat{98.1}98.1 & \heat{98.7}98.7 & \heat{99.6}99.6 & \heat{97.8}97.8 & \heat{100.0}\textbf{100.0} & 100.0--100.0\\
    anasarca & 352 & \heat{69.2}69.2 & \heat{93.1}93.1 & \heat{93.5}93.5 & \heat{91.9}91.9 & \heat{87.8}87.8 & -- & \heat{44.2}44.2 & \heat{76.9}76.9 & \heat{93.8}\textbf{93.8} & \heat{79.6}79.6 & \heat{52.8}52.8 & \heat{91.2}91.2 & -- & --\\
    hiatal hernia & 312 & \heat{66.5}66.5 & \heat{74.5}74.5 & \heat{76.5}76.5 & \heat{71.0}71.0 & \heat{62.1}62.1 & \heat{63.3}63.3 & \heat{88.1}88.1 & \heat{69.0}69.0 & \heat{78.2}78.2 & \heat{86.1}86.1 & \heat{88.7}\textbf{88.7} & \heat{84.6}84.6 & \heat{88.3}88.3 & 86.3--90.0\\
    lymphadenopathy & 49 & \heat{55.7}55.7 & \heat{65.1}65.1 & \heat{75.5}75.5 & \heat{67.3}67.3 & \heat{73.7}73.7 & -- & \heat{76.3}76.3 & \heat{72.1}72.1 & \heat{60.4}60.4 & \heat{72.6}72.6 & \heat{78.6}\textbf{78.6} & \heat{68.6}68.6 & \heat{54.6}54.6 & 45.2--64.2\\
    prostatomegaly & 81 & \heat{54.8}54.8 & \heat{57.4}57.4 & \heat{75.0}\textbf{75.0} & \heat{70.3}70.3 & \heat{71.6}71.6 & -- & \heat{59.7}59.7 & \heat{43.7}43.7 & \heat{73.0}73.0 & \heat{65.0}65.0 & \heat{63.1}63.1 & \heat{67.8}67.8 & \heat{64.4}64.4 & 56.8--71.7\\
    biliary ductal dilation & 52 & \heat{51.8}51.8 & \heat{58.6}58.6 & \heat{81.9}81.9 & \heat{71.8}71.8 & \heat{70.5}70.5 & -- & \heat{87.6}87.6 & \heat{67.3}67.3 & \heat{86.7}86.7 & \heat{86.9}86.9 & \heat{95.1}95.1 & \heat{81.5}81.5 & \heat{97.5}\textbf{97.5} & 95.8--99.0\\
    cardiomegaly & 119 & \heat{71.6}71.6 & \heat{80.9}80.9 & \heat{86.6}86.6 & \heat{72.3}72.3 & \heat{80.3}80.3 & \heat{79.7}79.7 & \heat{93.0}93.0 & \heat{75.8}75.8 & \heat{86.0}86.0 & \heat{87.2}87.2 & \heat{90.3}90.3 & \heat{86.7}86.7 & \heat{96.2}\textbf{96.2} & 94.4--97.7\\
    splenomegaly & 141 & \heat{64.9}64.9 & \heat{81.8}81.8 & \heat{92.1}92.1 & \heat{71.6}71.6 & \heat{84.5}84.5 & -- & \heat{97.9}\textbf{97.9} & \heat{73.0}73.0 & \heat{83.6}83.6 & \heat{96.9}96.9 & \heat{97.9}\textbf{97.9} & \heat{89.2}89.2 & \heat{97.6}97.6 & 96.7--98.4\\
    hepatomegaly & 57 & \heat{68.8}68.8 & \heat{87.3}87.3 & \heat{82.2}82.2 & \heat{72.2}72.2 & \heat{79.1}79.1 & -- & \heat{87.2}87.2 & \heat{80.1}80.1 & \heat{82.5}82.5 & \heat{89.9}89.9 & \heat{86.2}86.2 & \heat{84.1}84.1 & \heat{93.4}\textbf{93.4} & 89.5--96.7\\
    atherosclerosis & 879 & \heat{64.9}64.9 & \heat{86.0}86.0 & \heat{88.1}88.1 & \heat{74.2}74.2 & \heat{75.9}75.9 & \heat{70.1}70.1 & \heat{88.6}88.6 & \heat{80.6}80.6 & \heat{85.9}85.9 & \heat{87.4}87.4 & \heat{89.1}\textbf{89.1} & \heat{85.4}85.4 & \heat{87.8}87.8 & 81.4--93.5\\
    ascites & 365 & \heat{61.8}61.8 & \heat{86.7}86.7 & \heat{94.4}94.4 & \heat{89.8}89.8 & \heat{89.8}89.8 & -- & \heat{87.1}87.1 & \heat{87.7}87.7 & \heat{95.6}95.6 & \heat{81.9}81.9 & \heat{85.8}85.8 & \heat{95.2}95.2 & \heat{95.6}\textbf{95.6} & 93.7--97.5\\
    pleural effusion & 834 & \heat{64.3}64.3 & \heat{89.3}89.3 & \heat{93.7}93.7 & \heat{88.9}88.9 & \heat{87.6}87.6 & \heat{77.9}77.9 & \heat{97.1}97.1 & \heat{89.6}89.6 & \heat{95.8}95.8 & \heat{95.8}95.8 & \heat{98.1}\textbf{98.1} & \heat{96.9}96.9 & \heat{97.7}97.7 & 96.9--98.5\\
    hepatic steatosis & 272 & \heat{44.2}44.2 & \heat{72.1}72.1 & \heat{80.2}80.2 & \heat{59.7}59.7 & \heat{77.2}77.2 & -- & \heat{90.0}90.0 & \heat{65.5}65.5 & \heat{63.9}63.9 & \heat{88.9}88.9 & \heat{90.3}\textbf{90.3} & \heat{71.5}71.5 & \heat{89.8}89.8 & 85.3--93.3\\
    appendicitis & 43 & \heat{63.3}63.3 & \heat{54.9}54.9 & \heat{68.1}68.1 & \heat{72.8}72.8 & \heat{87.1}87.1 & -- & \heat{54.4}54.4 & \heat{53.5}53.5 & \heat{88.4}88.4 & \heat{76.3}76.3 & \heat{83.9}83.9 & \heat{72.6}72.6 & \heat{97.0}\textbf{97.0} & 93.7--99.5\\
    gallstones & 148 & \heat{61.2}61.2 & \heat{66.6}66.6 & \heat{68.6}68.6 & \heat{59.8}59.8 & \heat{70.3}70.3 & -- & \heat{87.6}87.6 & \heat{79.3}79.3 & \heat{72.5}72.5 & \heat{91.9}91.9 & \heat{94.7}94.7 & \heat{81.2}81.2 & \heat{94.9}\textbf{94.9} & 92.3--97.2\\
    hydronephrosis & 112 & \heat{50.4}50.4 & \heat{55.9}55.9 & \heat{71.5}71.5 & \heat{75.7}75.7 & \heat{73.6}73.6 & -- & \heat{93.0}93.0 & \heat{65.3}65.3 & \heat{84.3}84.3 & \heat{87.9}87.9 & \heat{93.9}93.9 & \heat{83.7}83.7 & \heat{95.2}\textbf{95.2} & 92.9--97.2\\
    bowel obstruction & 72 & \heat{52.0}52.0 & \heat{61.7}61.7 & \heat{91.9}91.9 & \heat{84.0}84.0 & \heat{90.4}90.4 & -- & \heat{97.6}97.6 & \heat{62.3}62.3 & \heat{98.0}98.0 & \heat{97.0}97.0 & \heat{97.7}97.7 & \heat{87.1}87.1 & \heat{99.0}\textbf{99.0} & 98.0--99.6\\
    free air & 45 & \heat{52.6}52.6 & \heat{75.9}75.9 & \heat{74.5}74.5 & \heat{65.6}65.6 & \heat{71.0}71.0 & -- & \heat{70.1}70.1 & \heat{84.7}84.7 & \heat{84.3}84.3 & \heat{78.9}78.9 & \heat{66.1}66.1 & \heat{86.7}86.7 & \heat{96.8}\textbf{96.8} & 94.1--98.9\\
    fracture & 177 & \heat{55.8}55.8 & \heat{74.1}74.1 & \heat{73.2}73.2 & \heat{69.6}69.6 & \heat{72.2}72.2 & -- & \heat{79.4}79.4 & \heat{72.7}72.7 & \heat{78.1}78.1 & \heat{68.1}68.1 & \heat{77.4}77.4 & \heat{76.8}76.8 & \heat{89.6}\textbf{89.6} & 86.2--92.7\\
    \midrule
    \textit{macro} &  & 60.4 & 75.0 & 81.0 & 74.6 & 75.8 & 54.2 & 84.1 & 74.6 & 82.1 & 84.2 & 87.0 & 82.5 & 89.9 & \\
    \bottomrule
  \end{tabular}
  \caption{\textbf{Merlin test, authors' labels, per finding.} AUROC of each finding in the evaluation of \cref{tab:main} (all 30 findings, 5,082 studies; every model on the same labelled scans, a scan a model cannot score takes that model's lowest score); pos.: positives in the authors' label file. Cell colour on a fixed 50 (red) to 100 (green) scale; bold: the best model per finding, and any within 0.05 points of it before rounding; --: a finding the model never answers (50 in \cref{tab:main}); \indist: in-distribution; \textsuperscript{\S}: may have trained on test scans; last line: each model's macro AUROC, as in \cref{tab:main}; last column: the 95\,\% CI of our AUROC, from the patient-level bootstrap of \cref{tab:main} (\nBoot{} resamples). Per-finding values are descriptive; claims rest on the macro AUROC.}
  \label{supp:pf_merlin}
\end{table*}

\begin{table*}[tp]  %
  \heattrue\heatrange{50}{100}
  \centering
  \scriptsize
  \setlength{\tabcolsep}{1.7pt}
  \begin{tabular}{@{}lrcccccccccccccc@{}}
    \toprule
     &  & \multicolumn{8}{c}{\textit{Public data}} & \multicolumn{4}{c}{\textit{Private data}} & \\
    \cmidrule(lr){3-10}\cmidrule(lr){11-14}
    \textbf{Finding} & \textbf{pos.} & \makecell[b]{CT-CLIP\indist} & \makecell[b]{COLIPRI\indist} & \makecell[b]{Merlin} & \makecell[b]{Jolia\\glob.\textsuperscript{\S}\indist} & \makecell[b]{Jolia\\organ\textsuperscript{\S}\indist} & \makecell[b]{fVLM\indist} & \makecell[b]{RADAR+} & \makecell[b]{GLINT-\\CT\indist} & \makecell[b]{Rad-\\Finder\indist} & \makecell[b]{RADAR} & \makecell[b]{RADAR+\\ft} & \makecell[b]{NV-Rea-\\son-CT\indist} & \makecell[b]{\textbf{Ours}\indist} & \makecell[b]{Ours\\95\,\% CI}\\
    \midrule
    arterial wall calcification & 854 & \heat{85.2}85.2 & \heat{93.2}93.2 & \heat{56.8}56.8 & \heat{84.1}84.1 & \heat{80.1}80.1 & \heat{89.6}89.6 & \heat{88.6}88.6 & \heat{93.6}\textbf{93.6} & \heat{92.5}92.5 & \heat{71.1}71.1 & \heat{92.2}92.2 & \heat{93.6}93.6 & \heat{91.6}91.6 & 90.2--92.9\\
    cardiomegaly & 316 & \heat{86.3}86.3 & \heat{93.0}93.0 & \heat{73.8}73.8 & \heat{88.6}88.6 & \heat{91.1}91.1 & \heat{93.9}93.9 & \heat{88.6}88.6 & \heat{94.3}94.3 & \heat{92.9}92.9 & \heat{76.3}76.3 & \heat{75.6}75.6 & \heat{94.8}\textbf{94.8} & \heat{94.2}94.2 & 92.6--95.5\\
    pericardial effusion & 217 & \heat{78.2}78.2 & \heat{84.8}84.8 & \heat{73.9}73.9 & \heat{85.9}85.9 & \heat{85.3}85.3 & \heat{85.5}85.5 & \heat{84.5}84.5 & \heat{87.6}87.6 & \heat{88.4}88.4 & \heat{70.9}70.9 & \heat{77.1}77.1 & \heat{92.2}92.2 & \heat{93.5}\textbf{93.5} & 91.0--95.7\\
    coronary artery wall calcification & 758 & \heat{85.2}85.2 & \heat{92.2}92.2 & \heat{53.7}53.7 & \heat{82.8}82.8 & \heat{86.6}86.6 & \heat{86.0}86.0 & \heat{91.0}91.0 & \heat{93.9}93.9 & \heat{92.5}92.5 & \heat{64.6}64.6 & \heat{85.4}85.4 & \heat{94.4}\textbf{94.4} & \heat{92.3}92.3 & 90.8--93.7\\
    hiatal hernia & 417 & \heat{70.1}70.1 & \heat{71.1}71.1 & \heat{50.1}50.1 & \heat{63.7}63.7 & \heat{61.3}61.3 & \heat{73.1}73.1 & \heat{71.3}71.3 & \heat{77.6}77.6 & \heat{77.6}77.6 & \heat{57.0}57.0 & \heat{71.6}71.6 & \heat{85.3}85.3 & \heat{86.6}\textbf{86.6} & 84.1--89.1\\
    emphysema & 591 & \heat{73.9}73.9 & \heat{76.9}76.9 & \heat{55.8}55.8 & \heat{69.0}69.0 & \heat{64.2}64.2 & \heat{72.6}72.6 & \heat{72.9}72.9 & \heat{77.0}77.0 & \heat{81.1}81.1 & \heat{54.7}54.7 & \heat{66.6}66.6 & \heat{82.7}\textbf{82.7} & \heat{82.6}\textbf{82.6} & 79.6--85.3\\
    atelectasis & 704 & \heat{67.6}67.6 & \heat{77.4}77.4 & \heat{48.8}48.8 & \heat{67.7}67.7 & \heat{66.4}66.4 & \heat{66.7}66.7 & \heat{65.2}65.2 & \heat{72.6}72.6 & \heat{78.1}78.1 & \heat{60.8}60.8 & \heat{57.6}57.6 & \heat{84.3}\textbf{84.3} & \heat{82.7}82.7 & 79.9--85.2\\
    lung nodule & 1,351 & \heat{57.2}57.2 & \heat{70.6}70.6 & \heat{46.2}46.2 & \heat{53.0}53.0 & \heat{47.6}47.6 & \heat{63.9}63.9 & \heat{56.2}56.2 & \heat{67.3}67.3 & \heat{67.6}67.6 & \heat{50.1}50.1 & \heat{55.2}55.2 & \heat{82.5}\textbf{82.5} & \heat{81.7}81.7 & 79.5--83.8\\
    lung opacity & 1,177 & \heat{63.4}63.4 & \heat{80.6}80.6 & \heat{63.5}63.5 & \heat{77.8}77.8 & \heat{79.8}79.8 & \heat{72.4}72.4 & \heat{69.3}69.3 & \heat{86.0}86.0 & \heat{85.2}85.2 & \heat{59.1}59.1 & \heat{72.4}72.4 & \heat{88.4}\textbf{88.4} & \heat{81.3}81.3 & 79.1--83.8\\
    pulmonary fibrotic sequela & 822 & \heat{57.1}57.1 & \heat{70.6}70.6 & \heat{51.7}51.7 & \heat{57.6}57.6 & \heat{60.7}60.7 & \heat{63.4}63.4 & \heat{58.3}58.3 & \heat{68.1}68.1 & \heat{70.3}70.3 & \heat{51.2}51.2 & \heat{58.5}58.5 & \heat{79.0}\textbf{79.0} & \heat{76.0}76.0 & 73.2--78.4\\
    pleural effusion & 370 & \heat{91.3}91.3 & \heat{96.7}96.7 & \heat{88.8}88.8 & \heat{95.4}95.4 & \heat{95.4}95.4 & \heat{92.1}92.1 & \heat{96.1}96.1 & \heat{97.6}97.6 & \heat{97.5}97.5 & \heat{88.3}88.3 & \heat{96.4}96.4 & \heat{97.8}\textbf{97.8} & \heat{97.2}97.2 & 95.4--98.6\\
    mosaic attenuation pattern & 246 & \heat{77.2}77.2 & \heat{77.8}77.8 & \heat{51.3}51.3 & \heat{77.4}77.4 & \heat{82.4}82.4 & \heat{85.3}85.3 & \heat{74.0}74.0 & \heat{89.6}89.6 & \heat{86.2}86.2 & \heat{54.8}54.8 & \heat{68.2}68.2 & \heat{89.7}89.7 & \heat{90.1}\textbf{90.1} & 87.8--92.5\\
    peribronchial thickening & 348 & \heat{69.5}69.5 & \heat{82.1}82.1 & \heat{57.0}57.0 & \heat{67.1}67.1 & \heat{62.8}62.8 & \heat{67.2}67.2 & \heat{69.5}69.5 & \heat{80.0}80.0 & \heat{81.1}81.1 & \heat{61.0}61.0 & \heat{70.0}70.0 & \heat{81.3}81.3 & \heat{82.6}\textbf{82.6} & 79.1--86.0\\
    consolidation & 578 & \heat{72.7}72.7 & \heat{90.1}90.1 & \heat{72.1}72.1 & \heat{84.4}84.4 & \heat{84.3}84.3 & \heat{83.5}83.5 & \heat{76.3}76.3 & \heat{92.8}92.8 & \heat{90.8}90.8 & \heat{69.1}69.1 & \heat{83.9}83.9 & \heat{93.4}93.4 & \heat{94.3}\textbf{94.3} & 92.9--95.7\\
    bronchiectasis & 327 & \heat{64.7}64.7 & \heat{79.8}79.8 & \heat{52.4}52.4 & \heat{61.7}61.7 & \heat{58.5}58.5 & \heat{70.0}70.0 & \heat{62.7}62.7 & \heat{76.2}76.2 & \heat{77.5}77.5 & \heat{52.4}52.4 & \heat{64.8}64.8 & \heat{81.9}81.9 & \heat{86.4}\textbf{86.4} & 83.2--89.5\\
    interlobular septal thickening & 246 & \heat{77.4}77.4 & \heat{83.2}83.2 & \heat{63.1}63.1 & \heat{85.5}85.5 & \heat{84.0}84.0 & \heat{79.2}79.2 & \heat{81.9}81.9 & \heat{89.1}89.1 & \heat{87.3}87.3 & \heat{77.7}77.7 & \heat{73.7}73.7 & \heat{89.1}89.1 & \heat{89.6}\textbf{89.6} & 87.1--91.8\\
    \midrule
    \textit{macro} &  & 73.6 & 82.5 & 59.9 & 75.1 & 74.4 & 77.8 & 75.4 & 84.0 & 84.2 & 63.7 & 73.1 & 88.1 & 87.7 & \\
    \bottomrule
  \end{tabular}
  \caption{\textbf{CT-RATE valid, official labels, per finding.} AUROC of each finding in the evaluation of \cref{tab:main} (fVLM's 16-finding protocol, 3,002 volumes); pos.: positives in the official label file. Colour, bold, marks, last line and last column as in \cref{supp:pf_merlin}.}
  \label{supp:pf_ctrate}
\end{table*}

\begin{table*}[tp]  %
  \heattrue\heatrange{50}{100}
  \centering
  \scriptsize
  \setlength{\tabcolsep}{1.7pt}
  \begin{tabular}{@{}lrcccccccccccccc@{}}
    \toprule
     &  & \multicolumn{8}{c}{\textit{Public data}} & \multicolumn{4}{c}{\textit{Private data}} & \\
    \cmidrule(lr){3-10}\cmidrule(lr){11-14}
    \textbf{Finding} & \textbf{pos.} & \makecell[b]{CT-CLIP} & \makecell[b]{COLIPRI} & \makecell[b]{Merlin} & \makecell[b]{Jolia\\glob.} & \makecell[b]{Jolia\\organ} & \makecell[b]{fVLM} & \makecell[b]{RADAR+} & \makecell[b]{GLINT-\\CT} & \makecell[b]{Rad-\\Finder} & \makecell[b]{RADAR} & \makecell[b]{RADAR+\\ft} & \makecell[b]{NV-Rea-\\son-CT\indist} & \makecell[b]{\textbf{Ours}} & \makecell[b]{Ours\\95\,\% CI}\\
    \midrule
    liver cancer & 1,234 & \heat{58.4}58.4 & \heat{69.5}69.5 & \heat{73.3}73.3 & \heat{59.7}59.7 & \heat{58.5}58.5 & -- & \heat{73.6}73.6 & \heat{84.7}84.7 & \heat{86.2}86.2 & \heat{74.7}74.7 & \heat{67.5}67.5 & \heat{83.4}83.4 & \heat{86.9}\textbf{86.9} & 85.2--88.5\\
    stomach cancer & 200 & \heat{42.8}42.8 & \heat{44.4}44.4 & \heat{49.0}49.0 & \heat{58.0}58.0 & \heat{54.0}54.0 & -- & \heat{72.6}72.6 & \heat{59.1}59.1 & \heat{66.0}66.0 & \heat{84.8}\textbf{84.8} & \heat{81.6}81.6 & \heat{38.4}38.4 & \heat{76.8}76.8 & 67.7--84.1\\
    pancreas cancer & 190 & \heat{60.8}60.8 & \heat{67.8}67.8 & \heat{83.1}83.1 & \heat{54.1}54.1 & \heat{53.3}53.3 & -- & \heat{81.5}81.5 & \heat{73.0}73.0 & \heat{84.2}84.2 & \heat{83.2}83.2 & \heat{79.9}79.9 & \heat{85.1}85.1 & \heat{90.9}\textbf{90.9} & 87.1--93.8\\
    kidney cancer & 186 & \heat{58.1}58.1 & \heat{64.4}64.4 & \heat{56.7}56.7 & \heat{58.7}58.7 & \heat{50.5}50.5 & -- & \heat{71.3}71.3 & \heat{66.5}66.5 & \heat{79.3}79.3 & \heat{66.8}66.8 & \heat{71.5}71.5 & \heat{76.6}76.6 & \heat{84.4}\textbf{84.4} & 80.1--88.6\\
    adrenal cancer & 150 & \heat{52.2}52.2 & \heat{53.7}53.7 & \heat{56.6}56.6 & \heat{63.5}63.5 & \heat{50.9}50.9 & -- & \heat{84.7}84.7 & \heat{72.4}72.4 & \heat{71.3}71.3 & \heat{84.9}\textbf{84.9} & \heat{80.5}80.5 & \heat{81.1}81.1 & \heat{83.7}83.7 & 71.4--91.8\\
    colon cancer & 121 & \heat{56.1}56.1 & \heat{58.7}58.7 & \heat{63.3}63.3 & \heat{57.8}57.8 & \heat{45.6}45.6 & -- & \heat{68.0}68.0 & \heat{61.1}61.1 & \heat{68.3}68.3 & \heat{75.3}75.3 & \heat{59.3}59.3 & \heat{68.4}68.4 & \heat{81.1}\textbf{81.1} & 75.8--85.6\\
    bladder cancer & 93 & \heat{50.6}50.6 & \heat{63.3}63.3 & \heat{71.8}71.8 & \heat{57.6}57.6 & \heat{45.8}45.8 & -- & \heat{78.6}78.6 & \heat{69.4}69.4 & \heat{80.9}80.9 & \heat{89.1}89.1 & \heat{85.8}85.8 & \heat{65.3}65.3 & \heat{90.3}\textbf{90.3} & 84.5--94.5\\
    prostate cancer & 72 & \heat{68.3}68.3 & \heat{73.2}73.2 & \heat{77.1}77.1 & \heat{68.6}68.6 & \heat{58.3}58.3 & -- & \heat{75.5}75.5 & \heat{73.9}73.9 & \heat{87.8}\textbf{87.8} & \heat{79.5}79.5 & \heat{81.2}81.2 & \heat{64.3}64.3 & \heat{73.7}73.7 & 67.6--79.0\\
    esophagus cancer & 64 & \heat{55.6}55.6 & \heat{58.8}58.8 & \heat{54.2}54.2 & \heat{42.1}42.1 & \heat{43.5}43.5 & \heat{46.7}46.7 & \heat{84.4}\textbf{84.4} & \heat{46.7}46.7 & \heat{72.2}72.2 & \heat{72.9}72.9 & \heat{78.7}78.7 & \heat{49.4}49.4 & \heat{68.7}68.7 & 55.6--83.6\\
    spleen cancer & 63 & \heat{56.9}56.9 & \heat{55.7}55.7 & \heat{55.2}55.2 & \heat{57.4}57.4 & \heat{42.1}42.1 & -- & \heat{72.0}72.0 & \heat{74.8}74.8 & \heat{75.6}75.6 & \heat{81.9}81.9 & \heat{91.1}91.1 & \heat{71.7}71.7 & \heat{95.0}\textbf{95.0} & 92.7--96.7\\
    duodenum cancer & 49 & \heat{50.0}50.0 & \heat{58.4}58.4 & \heat{64.3}64.3 & \heat{53.0}53.0 & \heat{56.9}56.9 & -- & \heat{80.6}80.6 & \heat{60.1}60.1 & \heat{77.3}77.3 & \heat{81.6}\textbf{81.6} & \heat{80.0}80.0 & \heat{56.1}56.1 & \heat{76.1}76.1 & 62.5--89.0\\
    uterus cancer & 26 & \heat{48.5}48.5 & \heat{55.1}55.1 & \heat{53.3}53.3 & \heat{59.0}59.0 & \heat{51.8}51.8 & -- & -- & \heat{55.3}55.3 & \heat{75.2}\textbf{75.2} & -- & -- & \heat{63.4}63.4 & -- & --\\
    gallbladder cancer & 18 & \heat{49.0}49.0 & \heat{76.4}76.4 & \heat{54.3}54.3 & \heat{39.5}39.5 & \heat{41.3}41.3 & -- & \heat{68.3}68.3 & \heat{58.3}58.3 & \heat{75.3}75.3 & \heat{83.6}\textbf{83.6} & \heat{82.8}82.8 & \heat{59.3}59.3 & \heat{74.9}74.9 & 61.4--94.7\\
    \midrule
    \textit{macro} &  & 54.4 & 61.5 & 62.5 & 56.1 & 50.2 & 49.7 & 73.9 & 65.8 & 76.9 & 77.6 & 76.1 & 66.4 & 79.4 & \\
    \bottomrule
  \end{tabular}
  \caption{\textbf{CancerVerse, per organ.} AUROC of each finding in the evaluation of \cref{tab:main} (the 13 tumour columns, after the overlap removal, 4,375 scans); pos.: scans with a tumour of that organ. Colour, bold, marks, last line and last column as in \cref{supp:pf_merlin}.}
  \label{supp:pf_cv}
\end{table*}

\begin{table*}[tp]  %
  \heattrue\heatrange{50}{100}
  \centering
  \scriptsize
  \setlength{\tabcolsep}{1.7pt}
  \begin{tabular}{@{}lrcccccccccccccc@{}}
    \toprule
     &  & \multicolumn{8}{c}{\textit{Public data}} & \multicolumn{4}{c}{\textit{Private data}} & \\
    \cmidrule(lr){3-10}\cmidrule(lr){11-14}
    \textbf{Finding} & \textbf{pos.} & \makecell[b]{CT-CLIP} & \makecell[b]{COLIPRI} & \makecell[b]{Merlin} & \makecell[b]{Jolia\\glob.} & \makecell[b]{Jolia\\organ} & \makecell[b]{fVLM} & \makecell[b]{RADAR+} & \makecell[b]{GLINT-\\CT} & \makecell[b]{Rad-\\Finder} & \makecell[b]{RADAR} & \makecell[b]{RADAR+\\ft} & \makecell[b]{NV-Rea-\\son-CT} & \makecell[b]{\textbf{Ours}} & \makecell[b]{Ours\\95\,\% CI}\\
    \midrule
    submucosal edema & 29 & \heat{62.0}62.0 & \heat{73.1}73.1 & \heat{55.0}55.0 & \heat{64.0}64.0 & \heat{48.1}48.1 & -- & \heat{77.2}77.2 & \heat{67.8}67.8 & \heat{57.7}57.7 & \heat{74.1}74.1 & \heat{79.1}79.1 & \heat{66.3}66.3 & \heat{83.9}\textbf{83.9} & 76.4--91.3\\
    renal hypodensities & 319 & \heat{62.1}62.1 & \heat{68.6}68.6 & \heat{58.9}58.9 & \heat{57.9}57.9 & \heat{39.6}39.6 & -- & \heat{66.6}66.6 & \heat{71.3}71.3 & \heat{64.1}64.1 & \heat{78.1}\textbf{78.1} & \heat{77.8}77.8 & \heat{62.4}62.4 & \heat{76.0}76.0 & 73.0--78.8\\
    aortic valve calcification & 92 & \heat{63.4}63.4 & \heat{71.1}71.1 & \heat{73.3}73.3 & \heat{58.8}58.8 & \heat{59.3}59.3 & \heat{63.6}63.6 & \heat{78.0}78.0 & \heat{73.9}73.9 & \heat{71.3}71.3 & \heat{75.6}75.6 & \heat{77.8}77.8 & \heat{68.2}68.2 & \heat{81.1}\textbf{81.1} & 76.8--84.9\\
    coronary calcification & 273 & \heat{70.6}70.6 & \heat{75.2}75.2 & \heat{71.1}71.1 & \heat{63.6}63.6 & \heat{57.8}57.8 & \heat{67.1}67.1 & \heat{80.7}80.7 & \heat{81.9}\textbf{81.9} & \heat{74.8}74.8 & \heat{75.6}75.6 & \heat{80.5}80.5 & \heat{81.9}81.9 & \heat{80.5}80.5 & 78.0--83.0\\
    thrombosis & 95 & \heat{44.6}44.6 & \heat{62.0}62.0 & \heat{62.1}62.1 & \heat{57.8}57.8 & \heat{57.8}57.8 & -- & \heat{67.0}67.0 & \heat{58.7}58.7 & \heat{69.7}69.7 & \heat{65.1}65.1 & \heat{70.4}70.4 & \heat{74.3}74.3 & \heat{76.7}\textbf{76.7} & 70.5--81.7\\
    metastatic disease & 185 & \heat{61.7}61.7 & \heat{69.3}69.3 & \heat{60.7}60.7 & \heat{56.2}56.2 & \heat{56.2}56.2 & -- & \heat{56.6}56.6 & \heat{74.5}74.5 & \heat{87.5}\textbf{87.5} & \heat{66.4}66.4 & \heat{71.0}71.0 & \heat{77.5}77.5 & \heat{77.8}77.8 & 73.5--82.0\\
    pancreatic atrophy & 78 & \heat{63.5}63.5 & \heat{65.8}65.8 & \heat{63.8}63.8 & \heat{62.2}62.2 & \heat{43.7}43.7 & -- & \heat{84.2}\textbf{84.2} & \heat{62.9}62.9 & \heat{70.4}70.4 & \heat{76.9}76.9 & \heat{83.0}83.0 & \heat{52.8}52.8 & \heat{79.4}79.4 & 74.3--84.4\\
    renal cyst & 332 & \heat{57.2}57.2 & \heat{71.8}71.8 & \heat{61.1}61.1 & \heat{57.4}57.4 & \heat{37.3}37.3 & -- & \heat{64.9}64.9 & \heat{74.3}74.3 & \heat{68.8}68.8 & \heat{80.8}80.8 & \heat{84.8}84.8 & \heat{67.0}67.0 & \heat{86.6}\textbf{86.6} & 84.3--88.9\\
    osteopenia & 141 & \heat{56.4}56.4 & \heat{63.6}63.6 & \heat{60.6}60.6 & \heat{57.3}57.3 & \heat{54.3}54.3 & -- & \heat{63.9}63.9 & \heat{66.7}66.7 & \heat{65.7}65.7 & \heat{65.7}65.7 & \heat{68.0}68.0 & \heat{62.3}62.3 & \heat{68.1}\textbf{68.1} & 63.4--72.9\\
    surgically absent gallbladder & 95 & \heat{56.1}56.1 & \heat{50.6}50.6 & \heat{82.3}82.3 & \heat{86.4}\textbf{86.4} & \heat{58.1}58.1 & -- & \heat{82.3}82.3 & \heat{83.7}83.7 & \heat{63.8}63.8 & \heat{80.2}80.2 & \heat{82.6}82.6 & \heat{74.2}74.2 & \heat{81.7}81.7 & 77.6--85.5\\
    atelectasis & 264 & \heat{56.7}56.7 & \heat{76.8}76.8 & \heat{52.6}52.6 & \heat{73.2}73.2 & \heat{69.5}69.5 & \heat{57.1}57.1 & \heat{65.7}65.7 & \heat{73.8}73.8 & \heat{77.3}\textbf{77.3} & \heat{76.0}76.0 & \heat{57.1}57.1 & \heat{73.7}73.7 & \heat{76.1}76.1 & 73.4--78.8\\
    abdominal aortic aneurysm & 15 & \heat{67.2}67.2 & \heat{83.4}83.4 & \heat{76.1}76.1 & \heat{66.3}66.3 & \heat{62.6}62.6 & \heat{44.0}44.0 & \heat{87.7}87.7 & \heat{85.6}85.6 & \heat{91.9}\textbf{91.9} & \heat{85.9}85.9 & \heat{85.4}85.4 & \heat{86.5}86.5 & \heat{85.1}85.1 & 74.5--94.0\\
    hiatal hernia & 85 & \heat{65.7}65.7 & \heat{64.2}64.2 & \heat{63.9}63.9 & \heat{59.6}59.6 & \heat{53.4}53.4 & \heat{64.2}64.2 & \heat{78.3}78.3 & \heat{67.2}67.2 & \heat{75.3}75.3 & \heat{73.7}73.7 & \heat{81.4}81.4 & \heat{83.5}\textbf{83.5} & \heat{82.3}82.3 & 77.3--86.6\\
    prostatomegaly & 90 & \heat{56.2}56.2 & \heat{71.0}71.0 & \heat{76.6}76.6 & \heat{64.7}64.7 & \heat{34.6}34.6 & -- & \heat{68.8}68.8 & \heat{58.2}58.2 & \heat{68.8}68.8 & \heat{76.0}76.0 & \heat{80.9}\textbf{80.9} & \heat{61.7}61.7 & \heat{78.8}78.8 & 72.6--84.1\\
    biliary ductal dilation & 75 & \heat{54.7}54.7 & \heat{67.8}67.8 & \heat{71.1}71.1 & \heat{48.6}48.6 & \heat{40.2}40.2 & -- & \heat{78.6}\textbf{78.6} & \heat{67.7}67.7 & \heat{74.2}74.2 & \heat{75.1}75.1 & \heat{78.2}78.2 & \heat{71.0}71.0 & \heat{76.3}76.3 & 69.5--82.2\\
    cardiomegaly & 39 & \heat{69.1}69.1 & \heat{82.3}82.3 & \heat{75.5}75.5 & \heat{78.4}78.4 & \heat{78.9}78.9 & \heat{90.3}90.3 & \heat{91.7}91.7 & \heat{89.1}89.1 & \heat{90.0}90.0 & \heat{82.7}82.7 & \heat{86.7}86.7 & \heat{83.7}83.7 & \heat{93.9}\textbf{93.9} & 91.2--96.3\\
    splenomegaly & 142 & \heat{53.0}53.0 & \heat{74.8}74.8 & \heat{82.2}82.2 & \heat{60.9}60.9 & \heat{54.1}54.1 & -- & \heat{88.7}88.7 & \heat{79.5}79.5 & \heat{80.9}80.9 & \heat{90.1}90.1 & \heat{91.5}\textbf{91.5} & \heat{78.1}78.1 & \heat{88.7}88.7 & 85.5--91.4\\
    hepatomegaly & 45 & \heat{46.6}46.6 & \heat{63.0}63.0 & \heat{62.3}62.3 & \heat{65.8}65.8 & \heat{58.4}58.4 & -- & \heat{62.6}62.6 & \heat{66.3}66.3 & \heat{68.8}68.8 & \heat{60.0}60.0 & \heat{71.2}\textbf{71.2} & \heat{65.4}65.4 & \heat{61.5}61.5 & 52.4--70.0\\
    atherosclerosis & 604 & \heat{66.7}66.7 & \heat{80.2}80.2 & \heat{75.6}75.6 & \heat{67.4}67.4 & \heat{65.2}65.2 & \heat{69.9}69.9 & \heat{79.3}79.3 & \heat{81.5}\textbf{81.5} & \heat{76.9}76.9 & \heat{74.7}74.7 & \heat{79.0}79.0 & \heat{77.8}77.8 & \heat{76.8}76.8 & 74.2--79.2\\
    ascites & 153 & \heat{69.3}69.3 & \heat{88.9}88.9 & \heat{87.6}87.6 & \heat{85.7}85.7 & \heat{77.7}77.7 & -- & \heat{83.1}83.1 & \heat{85.1}85.1 & \heat{93.0}\textbf{93.0} & \heat{80.9}80.9 & \heat{81.5}81.5 & \heat{92.1}92.1 & \heat{88.3}88.3 & 85.3--90.9\\
    pleural effusion & 288 & \heat{72.8}72.8 & \heat{93.0}93.0 & \heat{93.1}93.1 & \heat{91.6}91.6 & \heat{89.2}89.2 & \heat{86.0}86.0 & \heat{94.2}94.2 & \heat{92.8}92.8 & \heat{96.7}\textbf{96.7} & \heat{93.7}93.7 & \heat{96.0}96.0 & \heat{95.6}95.6 & \heat{96.6}96.6 & 95.4--97.7\\
    hepatic steatosis & 106 & \heat{56.6}56.6 & \heat{69.6}69.6 & \heat{69.4}69.4 & \heat{55.4}55.4 & \heat{43.5}43.5 & -- & \heat{71.6}71.6 & \heat{66.3}66.3 & \heat{54.2}54.2 & \heat{68.8}68.8 & \heat{67.8}67.8 & \heat{66.3}66.3 & \heat{80.0}\textbf{80.0} & 75.0--85.0\\
    gallstones & 124 & \heat{49.8}49.8 & \heat{72.1}72.1 & \heat{59.5}59.5 & \heat{66.0}66.0 & \heat{46.0}46.0 & -- & \heat{89.9}89.9 & \heat{90.4}90.4 & \heat{75.8}75.8 & \heat{92.5}92.5 & \heat{94.5}\textbf{94.5} & \heat{82.0}82.0 & \heat{92.4}92.4 & 88.5--95.9\\
    hydronephrosis & 46 & \heat{51.9}51.9 & \heat{64.7}64.7 & \heat{54.8}54.8 & \heat{60.7}60.7 & \heat{39.4}39.4 & -- & \heat{84.4}84.4 & \heat{79.2}79.2 & \heat{85.9}85.9 & \heat{83.4}83.4 & \heat{87.1}87.1 & \heat{72.0}72.0 & \heat{89.6}\textbf{89.6} & 84.0--94.6\\
    bowel obstruction & 42 & \heat{59.8}59.8 & \heat{72.5}72.5 & \heat{82.3}82.3 & \heat{80.9}80.9 & \heat{49.5}49.5 & -- & \heat{89.3}89.3 & \heat{66.7}66.7 & \heat{94.3}\textbf{94.3} & \heat{91.9}91.9 & \heat{91.5}91.5 & \heat{85.4}85.4 & \heat{88.6}88.6 & 80.6--95.3\\
    free air & 23 & \heat{62.2}62.2 & \heat{80.7}80.7 & \heat{71.9}71.9 & \heat{77.6}77.6 & \heat{68.1}68.1 & -- & \heat{80.5}80.5 & \heat{87.2}87.2 & \heat{77.7}77.7 & \heat{84.2}84.2 & \heat{72.6}72.6 & \heat{87.2}87.2 & \heat{93.0}\textbf{93.0} & 85.7--98.6\\
    fracture & 236 & \heat{56.7}56.7 & \heat{64.3}64.3 & \heat{64.7}64.7 & \heat{61.1}61.1 & \heat{63.4}63.4 & -- & \heat{66.8}66.8 & \heat{69.5}69.5 & \heat{69.9}69.9 & \heat{61.3}61.3 & \heat{65.5}65.5 & \heat{69.5}69.5 & \heat{77.9}\textbf{77.9} & 75.1--80.8\\
    emphysema & 263 & \heat{66.3}66.3 & \heat{73.4}73.4 & \heat{65.5}65.5 & \heat{58.7}58.7 & \heat{60.2}60.2 & \heat{71.1}71.1 & \heat{69.7}69.7 & \heat{78.5}78.5 & \heat{78.0}78.0 & \heat{55.2}55.2 & \heat{72.0}72.0 & \heat{76.7}76.7 & \heat{84.4}\textbf{84.4} & 81.9--87.0\\
    lung nodule & 489 & \heat{61.4}61.4 & \heat{63.2}63.2 & \heat{55.9}55.9 & \heat{46.6}46.6 & \heat{47.2}47.2 & \heat{66.0}66.0 & \heat{65.7}65.7 & \heat{74.9}74.9 & \heat{73.0}73.0 & \heat{71.3}71.3 & \heat{69.2}69.2 & \heat{70.1}70.1 & \heat{81.1}\textbf{81.1} & 78.8--83.4\\
    bronchiectasis & 59 & \heat{64.7}64.7 & \heat{76.2}76.2 & \heat{67.0}67.0 & \heat{59.3}59.3 & \heat{60.5}60.5 & \heat{68.6}68.6 & \heat{70.9}70.9 & \heat{78.2}78.2 & \heat{76.2}76.2 & \heat{58.7}58.7 & \heat{80.6}80.6 & \heat{71.3}71.3 & \heat{86.9}\textbf{86.9} & 82.5--91.1\\
    septal thickening & 53 & \heat{59.6}59.6 & \heat{76.3}76.3 & \heat{62.8}62.8 & \heat{71.5}71.5 & \heat{68.4}68.4 & \heat{73.5}73.5 & \heat{75.2}75.2 & \heat{77.9}77.9 & \heat{78.4}78.4 & \heat{66.3}66.3 & \heat{64.9}64.9 & \heat{79.5}79.5 & \heat{80.0}\textbf{80.0} & 73.4--86.2\\
    pericardial effusion & 77 & \heat{62.7}62.7 & \heat{76.7}76.7 & \heat{62.7}62.7 & \heat{79.1}79.1 & \heat{70.1}70.1 & \heat{80.3}80.3 & \heat{76.2}76.2 & \heat{82.2}82.2 & \heat{82.2}82.2 & \heat{86.2}86.2 & \heat{85.3}85.3 & \heat{85.2}85.2 & \heat{90.2}\textbf{90.2} & 85.8--93.8\\
    lung opacity & 424 & \heat{50.3}50.3 & \heat{73.6}73.6 & \heat{62.8}62.8 & \heat{64.0}64.0 & \heat{61.5}61.5 & \heat{54.2}54.2 & \heat{68.4}68.4 & \heat{76.2}76.2 & \heat{77.0}\textbf{77.0} & \heat{70.1}70.1 & \heat{68.8}68.8 & \heat{70.4}70.4 & \heat{69.3}69.3 & 66.4--72.0\\
    consolidation & 340 & \heat{49.4}49.4 & \heat{69.3}69.3 & \heat{61.1}61.1 & \heat{61.8}61.8 & \heat{60.8}60.8 & \heat{55.7}55.7 & \heat{60.0}60.0 & \heat{71.2}71.2 & \heat{68.5}68.5 & \heat{57.4}57.4 & \heat{65.2}65.2 & \heat{63.2}63.2 & \heat{75.6}\textbf{75.6} & 72.6--78.6\\
    peribronchial thickening & 50 & \heat{64.0}64.0 & \heat{78.3}78.3 & \heat{69.0}69.0 & \heat{63.7}63.7 & \heat{58.8}58.8 & \heat{44.6}44.6 & \heat{74.9}74.9 & \heat{81.5}81.5 & \heat{80.2}80.2 & \heat{66.1}66.1 & \heat{74.3}74.3 & \heat{70.5}70.5 & \heat{83.3}\textbf{83.3} & 78.0--88.0\\
    pulmonary fibrotic sequela & 498 & \heat{50.8}50.8 & \heat{68.3}68.3 & \heat{54.9}54.9 & \heat{46.7}46.7 & \heat{51.4}51.4 & \heat{59.4}59.4 & \heat{59.6}59.6 & \heat{71.0}71.0 & \heat{60.6}60.6 & \heat{60.2}60.2 & \heat{66.8}66.8 & \heat{68.4}68.4 & \heat{74.1}\textbf{74.1} & 71.3--76.7\\
    anasarca & 61 & \heat{69.4}69.4 & \heat{88.5}88.5 & \heat{87.2}87.2 & \heat{85.0}85.0 & \heat{76.5}76.5 & -- & \heat{52.3}52.3 & \heat{73.5}73.5 & \heat{90.3}\textbf{90.3} & \heat{73.8}73.8 & \heat{51.3}51.3 & \heat{87.2}87.2 & -- & --\\
    lymphadenopathy & 520 & \heat{58.5}58.5 & \heat{63.0}63.0 & \heat{53.6}53.6 & \heat{60.0}60.0 & \heat{57.5}57.5 & -- & \heat{57.0}57.0 & \heat{57.2}57.2 & \heat{64.6}64.6 & \heat{64.5}64.5 & \heat{63.1}63.1 & \heat{65.3}\textbf{65.3} & \heat{61.0}61.0 & 58.0--64.3\\
    \midrule
    \textit{macro} &  & 59.7 & 72.3 & 67.6 & 65.3 & 57.3 & 57.0 & 74.0 & 74.8 & 75.6 & 74.2 & 76.4 & 74.4 & 80.4 & \\
    \bottomrule
  \end{tabular}
  \caption{\textbf{Bonn cohort, per finding.} AUROC of each finding in the evaluation of \cref{tab:main} (the \nColsExt{} findings of \cref{tab:main}, our LLM labels, 1,500 scans); pos.: positives in our LLM labels. Colour, bold, marks, last line and last column as in \cref{supp:pf_merlin}.}
  \label{supp:pf_ext}
\end{table*}

\paragraph{Finding types}
Our score rests on the tokens of one structure window, so it could miss findings defined by the structure's size or absolute density, or by context outside the window.
\Cref{supp:types} splits the Merlin findings by type (assigned from each finding's definition) and gives the gain from segmentation pre-training (\cref{tab:ablation}) for each type; the limitation items ``Context'' and ``Segmentation exposure'' (\cref{supp:sec-limits}) state what it shows.

\begin{table*}[t]
  \heattrue  %
  \heatfillfalse
  \centering
  \footnotesize
  \setlength{\tabcolsep}{5pt}
  \begin{tabular}{@{}lcccc@{}}
    \toprule
    \textbf{Segmentation gain} & S: size or density (10) & L: lesion or texture (14) & C: context (5) & Segmentation target, yes minus no (9)\\
    \midrule
    Mean per type & \ftGainS & \ftGainL & \ftGainC & --\\
    Type minus the other types & \ftGainCtrS & \ftGainCtrL & \ftGainCtrC & \ftGainCtrT\\
    \bottomrule
  \end{tabular}
  \caption{\textbf{Finding types on Merlin test} (authors' labels): the gain from segmentation pre-training in \cref{tab:ablation} (self-supervised + segmentation start, the mean of its three runs, minus self-supervised only), by finding type. S, the routed structure's size, shape, absence or overall density: hepatomegaly, splenomegaly, cardiomegaly, prostatomegaly, pancreatic atrophy, abdominal aortic aneurysm, hepatic steatosis, osteopenia, surgically absent gallbladder, bowel obstruction. L, a lesion or texture inside it: renal hypodensities, renal cyst, metastatic disease, gallstones, thrombosis, atherosclerosis, coronary and aortic valve calcification, biliary ductal dilation, hydronephrosis, fracture, submucosal edema, atelectasis, appendicitis. C, context outside it or a relation between structures: ascites, free air, pleural effusion, lymphadenopathy, hiatal hernia. Segmentation targets (a label of the segmentation data names them): renal hypodensities, renal cyst, metastatic disease, gallstones, thrombosis, atherosclerosis, coronary calcification, pleural effusion, lymphadenopathy. Type minus others: a type's mean minus the mean over the other types' findings; 95\,\% CI from 1,000 paired scan resamples; a type stands out only where this CI excludes 0.}
  \label{supp:types}
\end{table*}
\subsection{Validation gate of the final model}
\label{supp:sec-gate}

To become the Ours row of \cref{tab:main}, the final model (random weights, no self-supervised stage) had to pass a gate (conditions fixed in advance) on validation data, before any test evaluation, against an earlier model of ours that also reads its own masks (\cref{supp:gate}). That model starts from the self-supervised encoder and was trained with an earlier recipe, so the comparison does not measure the effect of the start.
The final model passed all three conditions and is ahead of that model in all three validation comparisons (single run).

\begin{table*}[t]
  \centering\footnotesize
  \heatfalse
  \renewcommand{\cifont}{\tiny}
  \setlength{\tabcolsep}{3pt}
  \begin{tabular}{lcccl}
    \toprule
    \textbf{Validation data} & \textbf{Final} & \textbf{Self-supervised start} & \textbf{$\Delta$} & \textbf{Gate}\\
    \midrule
    Merlin, our labels (52) & \gfMerOursFin & \gfMerOursSS & \gfMerOursD & lower end$^{*}$ \gfMerOursLo{} $\ge -1.0$\\
    Merlin, authors' labels (29) & \gfMerAuthFin & \gfMerAuthSS & \gfMerAuthD & $\Delta \ge -0.5$\\
    CT-RATE (16) & \gfCtFin & \gfCtSS & \gfCtD & $\Delta \ge -1.0$\\
    \bottomrule
  \end{tabular}
  \caption{\textbf{Validation gate of the final model.} Macro AUROC [95\,\% CI] of the final model and of the earlier model with the self-supervised start (one run each, own masks), number of findings in parentheses; $\Delta$ paired. $^{*}$Lower end of $\Delta$ widened by the run-to-run SD $s = \gfRunSD$ (from the ablation model's first three runs on Merlin validation, on our labels): $\Delta - 1.96\sqrt{\mathrm{SE}^2 + 2s^2}$. CT-RATE: the development split of \cref{supp:sec-baselines}, which our training leaves out. No test data were used.}
  \label{supp:gate}
\end{table*}

\section{Ablations and analyses}
\label{supp:sec-ablations}
This section extends the ablations and analyses of \cref{sec:experiments}; \cref{supp:sec-ablsetup} names the models they use.

\subsection{Ablation setup}
\label{supp:sec-ablsetup}

The ablations of \cref{tab:lookread} and of this section share one training setup (\cref{sec:setup-training}): TotalSegmentator masks and, unless a table varies it, the encoder start of cell (d) of \cref{tab:ablation}. This supplement names its models as follows.
\textbf{Base}, the ablation model, is the reference (ref.) of \cref{tab:lookread}: cell (d) with joint segmentation steps added, trained on Merlin reports and scored over the mask. Its reference value is the mean macro AUROC of \ablRuns{} of its training runs (\cref{supp:seeds}; all six runs of this setup give the same mean and SD), \ablRefAuc{} on Merlin test (authors' labels); where a table shows a single run of it, that is its first run (run~1 of ``Ablation model'' in \cref{supp:seeds}).
The \textbf{Merlin + CT-RATE ablation model} is Base trained on Merlin and CT-RATE reports. The \textbf{held-out runs} of \cref{supp:sec-heldout,supp:sec-hostruct} are Base, and once the final design, retrained without some findings or, once, without some structures.

\subsection{Components and mask robustness}
\label{supp:sec-components}

\paragraph{Components}
\Cref{supp:components} lists components measured once each, mostly on an earlier version of the training setup; \cref{tab:lookread} makes the scoring comparisons on the ablation setup.
The earlier setup is an older version of Base (\cref{supp:sec-ablsetup}): the same encoder start, Merlin reports, optimiser, joint segmentation steps and length, but organs only (no between-organ regions or organ parts), TotalSegmentator v2 masks, no thick-slice augmentation, a smaller table of related findings, no hard negatives, and 19 findings held out of its training reports.
Two components add (terms: \cref{supp:sec-nottuned}): reading the scan at its own spacing instead of \cropRes{} organ crops (\dNativeSpacing), and the between-organ regions on their target findings (\dRegions, our LLM labels).
\Cref{supp:maskperturb} perturbs the test-time masks of Base (\cref{supp:sec-ablsetup}) on Merlin validation. Errors of 5 to 10\,mm lower macro AUROC by at most \dPertMaxShort.

\begin{table*}[t]
  \centering
  \scriptsize
  \setlength{\tabcolsep}{4pt}
  \begin{tabular}{@{}lcccc@{}}
    \toprule
    & \multicolumn{2}{c}{\textbf{Merlin authors' labels} (29)} & \multicolumn{2}{c}{\textbf{Our LLM labels} (52)}\\
    \cmidrule(lr){2-3}\cmidrule(l){4-5}
    \textbf{Mask at test time} & AUROC & $\Delta$ [95\,\% CI] & AUROC & $\Delta$ [95\,\% CI]\\
    \midrule
    TotalSegmentator v3~\cite{jakob_wasserthal_2026_22688904} (as in \cref{tab:ablation,tab:lookread}) & 86.6 & --- & 85.4 & ---\\
    Dilated by 5\,mm & 86.5 & $-0.1$ [$-0.6$, $+0.3$] & 84.9 & $-0.4$ [$-0.6$, $-0.3$]\\
    Dilated by 10\,mm & 85.5 & $-1.1$ [$-1.7$, $-0.5$] & 83.9 & $-1.5$ [$-1.7$, $-1.3$]\\
    Eroded by 5\,mm & 84.5 & $-2.1$ [$-2.6$, $-1.5$] & 84.1 & $-1.2$ [$-1.4$, $-1.1$]\\
    Shifted by 10\,mm & 85.6 & $-1.0$ [$-1.4$, $-0.6$] & 84.8 & $-0.6$ [$-0.7$, $-0.5$]\\
    \bottomrule
  \end{tabular}
  \caption{\textbf{Test-time mask perturbation} (Merlin validation, the ablation model that scores over the mask, one checkpoint, macro AUROC). Every structure mask is changed before its tokens are selected; the rest of the scoring is unchanged. Distances are physical, on the scan's own grid. The shift moves each mask by 10\,mm in a random direction (one per scan and structure). $\Delta$: perturbed minus unperturbed, paired over scans.}
  \label{supp:maskperturb}
\end{table*}

\begin{table}[t]
  \centering
  \footnotesize
  \setlength{\tabcolsep}{2.2pt}
  \heattrue\heatfillfalse  %
  \renewcommand{\cifont}{\scriptsize}
  \begin{tabular*}{\linewidth}{@{\extracolsep{\fill}}L{3.75cm}c>{\scriptsize}c@{}}
    \toprule
    \multicolumn{3}{@{}l}{\textbf{Components}: earlier setup unless marked, one run each}\\
    \midrule
    \textbf{Listed choice} (vs.\ alternative) & \textbf{$\Delta$} [95\,\% CI] & \footnotesize\textbf{Data}\\
    \midrule
    Native voxel spacing (vs.\ \cropRes{} organ crops)       & \dNativeSpacing  & val, auth.\\
    + Between-organ regions (\nRegionTargets{} target findings) & \dRegions     & val, LLM\\
    Cleaner training labels:                                 &                  & \\
    \quad + More teacher-judged pairs for the related-finding positives             & \dClosureTable   & val, LLM\\
    \quad + Hard negatives checked by the LLM teacher        & \dHardNeg        & val, LLM\\
    \quad Both teacher parts (vs.\ neither; ablation setup)  & \dTeacherBoth$^{*}$ & val, auth.\\
    Own masks of \nOwnSwapOrgans{} organs (vs.\ TotalSeg; ablation setup, test time) & \dOwnMasks & val, auth.\\
    \bottomrule
  \end{tabular*}
  \caption{\textbf{Components of the training setup (earlier setup).} Components measured once each on an earlier version of the training setup (\cref{supp:sec-components}), each against that setup and not cumulative, except the rows marked ablation setup (the ablation model, \cref{supp:sec-ablsetup}).
  $\Delta$ is the macro AUROC with the listed choice minus without it (or minus the named alternative), so a positive $\Delta$ favours the listed choice.
  Data: val = Merlin validation, with the Merlin authors' labels (auth.) or, where no such value exists, our LLM labels (LLM). \Cref{supp:sec-testsets} checks our labels against the authors' on Merlin. $^{*}$First run; over three runs each \seedTeacherBothD{} (\cref{supp:sec-seeds}).}
  \label{supp:components}
\end{table}

\subsection{Segmentation ability after training}
\label{supp:sec-segkept}

\paragraph{Joint segmentation steps}
\Cref{supp:jointshare} compares joint segmentation steps and none in the ablation setup (\cref{sec:setup-training}), on top of cell (d) of \cref{tab:ablation}.
Without them the encoder no longer fits the segmentation decoder, which the ablation setup keeps frozen at its start: Dice changes by \dSegValNoJoint{} points on the validation split of the segmentation data and by \dGbNoJoint{} on \nGBDatasets{} of the held-out test datasets of VoxTell~\cite{rokuss2025voxtellfreetextpromptableuniversal}.
With half of the steps joint (Base) it stays within the run-to-run band of the start ($\pm$1.7 Dice points) on these \nGBDatasets{} datasets (\dGbOurs) and changes by \dSegValOurs{} points in-distribution.

\begin{table}[t]
  \centering\footnotesize
  \heattrue\heatfillfalse  %
  \renewcommand{\cifont}{\tiny}
  \setlength{\tabcolsep}{3pt}
  \begin{tabular}{lccc}
    \toprule
    \textbf{Joint seg.\ steps} & \textbf{AUROC} & \makecell{\textbf{$\Delta$ vs.}\\\textbf{Base}} & \makecell{\textbf{Seg.}\\\textbf{Dice}}\\
    \midrule
    None, 0\,\% (cell d)                 & \iaD     & \iaDDref & \segValNoJoint\\
    \textbf{Base}: 50\,\%       & \ablRefAuc & --    & \segValOurs\\
    Seg.\ start (before reports)        & --       & --      & \segValStart\\
    \bottomrule
  \end{tabular}
  \caption{\textbf{Share of joint segmentation steps.} The ablation setup (\cref{sec:setup-training}) from cell (d) of \cref{tab:ablation}; Merlin test, authors' labels, \nColsMerlinCommon{} findings, one run each (cell d: the mean of its three runs); Base's AUROC is the mean of its \ablRuns{} runs, as in \cref{tab:lookread}. $\Delta$: row minus Base, paired, 95\,\% CI. The shares are of the optimiser steps of the ablation setup; the final model sets the amount of segmentation per classification sample instead (\cref{sec:method-rows}). Seg.\ Dice: Dice\,$\times$\,100 on the validation split of the segmentation data, over the structures present in each case (Base: mean of \nRunsMerlinOnly{} runs). Results on VoxTell's held-out datasets are in the text.}
  \label{supp:jointshare}
\end{table}

\paragraph{Segmentation on held-out data}
The final model reads its own masks, so it must still segment.
\Cref{supp:segkept} evaluates it on the held-out test datasets of VoxTell~\cite{rokuss2025voxtellfreetextpromptableuniversal}, in VoxTell's layout, next to its segmentation start and the published VoxTell model.
Classification training leaves mean Dice unchanged: against its start, \method{} differs by \dGbFinStartHO{} Dice points over the \nGbHeldOut{} datasets other than RADCURE.
On Merlin validation its own masks agree with TotalSegmentator's at a median Dice of \ownTsDiceAOS{} over structures.

\begin{table*}[t]
  \centering\scriptsize
  \setlength{\tabcolsep}{2.6pt}
  \begin{tabular}{lccccccccccc|c}
    \toprule
    \textbf{Known concepts} & \makecell{Abd.\\Organs} & \makecell{Lung \&\\Airway} & \makecell{Liver \&\\Vessels} & \makecell{Head \&\\Neck$^{a}$} & \makecell{\\Heart} & \makecell{Lung\\Tumor} & \makecell{Multiple\\Sclerosis} & \makecell{Adrenal\\Tumor} & \makecell{Liver\\Lesions} & \makecell{Bones w.\\Fractures} & \makecell{Brain\\Mets} & \makecell{Mean\\Dice}\\
     & \cite{pediatric-ct-seg} & \cite{2023aeropath} & \cite{toprak2025veela} & \cite{radcure} & \cite{pace2024hvsmr} & \cite{kinahan2019acrin-nsclc} & \cite{isbi-ms} & \cite{adrenalacc} & \cite{hcctace} & \cite{pengwin} & \cite{stanfordBrainMets} & \\
    Modality & CT & CT & CT & CT & MRI & PET & MRI & CT & CT & CT & MRI & \\
    \midrule
    VoxTell~\cite{rokuss2025voxtellfreetextpromptableuniversal} (published) & 72.94 & 89.65 & 60.56 & 51.28 & 52.72 & 83.24 & 72.71 & 77.23 & 73.24 & 97.59 & 48.19 & 70.85\\
    Segmentation start & 73.97 & 91.52 & 61.81 & 67.69 & 52.09 & 88.67 & 71.89 & 78.32 & 76.07 & 98.09 & 58.71 & 74.44\\
    \method{} & 73.30 & 91.53 & 58.21 & 66.99 & 52.06 & 88.06 & 72.22 & 81.38 & 76.45 & 97.43 & 59.48 & 74.28\\
    \bottomrule
  \end{tabular}

  \vspace{4pt}
  \begin{tabular}{lccc|c|c|c}
    \toprule
     & \multicolumn{3}{c|}{\textbf{Cross-modality}} & \textbf{Unknown concept} & & \\
     & \makecell{Breast\\Cancer} & \makecell{Pancreas\\Tumor} & \makecell{\\Sarcoma} & \makecell{Bladder\\Cancer} & \makecell{Mean\\Dice} & \makecell{Mean,\\all 15}\\
     & \cite{qinbreast} & \cite{betancourt_tarifa_2025_15192302} & \cite{vallieres2015sarcoma} & \cite{bladder_cancer} & & \\
    Modality & PET & MRI & MRI & MRI & & \\
    \midrule
    VoxTell~\cite{rokuss2025voxtellfreetextpromptableuniversal} (published) & 72.27 & 57.80 & 25.77 & 23.75 & 44.90 & 63.93\\
    Segmentation start & 74.71 & 52.43 & 33.48 & 9.04 & 42.41 & 65.90\\
    \method{} & 77.69 & 53.53 & 31.37 & 7.69 & 42.57 & 65.83\\
    \bottomrule
  \end{tabular}
  \caption{\textbf{Segmentation on VoxTell's held-out test datasets.} Zero-shot Dice\,$\times$\,100 in the layout of VoxTell's Tables 1 and 3~\cite{rokuss2025voxtellfreetextpromptableuniversal}; each dataset is the mean over its prompts, each mean weights datasets equally. VoxTell: its published values, which our evaluation reproduces. Segmentation start: the text-promptable segmentation model that \method{} starts from (VoxTell's text pathway and mask decoder, a Primus encoder, our segmentation data; \cref{sec:method-encoder}). \method{} minus its start: \dGbFinStartTV{} on the known concepts and \dGbAOS{} on all 15 datasets (paired case bootstrap, 95\,\% CI). $^{a}$None of the 22 RADCURE test patients is in our segmentation data, but other RADCURE patients are; without this column the means are 72.81, 75.11 and 75.01, and \method{} minus its start over the other \nGbHeldOut{} datasets is \dGbFinStartHO{} (the value in \cref{sec:experiments}). VoxTell's second unknown-concept dataset (MedSeg esophageal cancer) is left out: it has one test case.}
  \label{supp:segkept}
\end{table*}

\subsection{Scoring}
\label{supp:sec-readout}

\paragraph{Context around the box}
\Cref{supp:boxmargin} widens the box of \cref{tab:lookread}(d), whose tokens enter a plain mean, by 2 or 5\,cm per side. The wider the box, the more tokens outside the structure enter the mean: AUROC changes by \roBoxTwoDref{} and \roBoxFiveDref{} against Base.

\paragraph{Scoring controls}
\Cref{supp:readoutctl} freezes the encoder, so that only the scoring layers train, or replaces the shared scoring layers by one set per structure.
Against Base, the encoder frozen at the segmentation start changes AUROC by \rcFrozenSegDref{} and the encoder frozen at the self-supervised start by \rcFrozenMaeDref; between the two frozen encoders, the segmentation start leads by \rcFrozenSegMaeD. One set of scoring layers per structure changes AUROC by \rcPerStructDref, so the shared scoring layers, which any structure can be prompted with, cost nothing measurable.
\begin{table*}[t]
  \centering\footnotesize
  \heattrue\heatfillfalse
  \renewcommand{\cifont}{\tiny}
  \setlength{\tabcolsep}{4pt}
  \begin{tabular}{llcc}
    \toprule
    & \textbf{Row} & \textbf{AUROC} & \textbf{$\Delta$ vs.\ Base}\\
    \midrule
    \multirow{3}{*}{\makecell[l]{Context around the box\\(as \cref{tab:lookread}(d))}}
      & \textbf{Base}: the encoder sees the mask, scored over it & \ablRefAuc    & --\\
      & box + 2\,cm per side                        & \roBoxTwoAuc  & \roBoxTwoDref\\
      & box + 5\,cm per side                        & \roBoxFiveAuc & \roBoxFiveDref\\
    \midrule
    \multirow{3}{*}{Scoring controls}
      & frozen encoder, segmentation start          & \rcFrozenSegAuc  & \rcFrozenSegDref\\
      & frozen encoder, self-supervised start       & \rcFrozenMaeAuc  & \rcFrozenMaeDref\\
      & one set of scoring layers per structure   & \rcPerStructAuc  & \rcPerStructDref\\
    \bottomrule
  \end{tabular}
  \caption{\textbf{\Cref{tab:lookread}, extended.} The ablation setup, Merlin test, authors' labels, one run per row; $\Delta$: paired, 95\,\% CI, against Base, the reference of \cref{tab:lookread} (cell d of \cref{tab:ablation} with joint segmentation steps; its AUROC is the mean of its \ablRuns{} runs).
  Context: the structure's bounding box widened per side; the encoder sees it and the score is the plain mean over it.
  Scoring controls: with a frozen encoder only the scoring layers train, from the segmentation start or from the self-supervised start (whose patch embedding and per-layer scaling factors still train); one set per structure replaces the shared scoring layers.}
  \label{supp:boxmargin}\label{supp:readoutctl}\label{supp:twinD}
\end{table*}

\paragraph{A mimicked segmentation failure}
\Cref{tab:lookread}(e) scores a finding from the window of a neighbouring structure, with the prompt still naming the finding.
The lists of neighbouring and far structures follow from anatomy alone.
A structure is a neighbour when, in typical adult anatomy, it touches the finding's structure or lies within about 3\,cm of it; %
its window reaches \winMargin{} beyond its own mask on every side unless the size limit of \cref{sec:method-encoder} cuts it, so it holds much of the finding's structure.
A structure is far when neither is the other's neighbour and one lies in the upper abdomen or chest and the other in the pelvis (such as the urinary bladder for the liver), so its window cannot contain the finding; structures that span the scan, such as the aorta, the spine and the bowel, have no far structures.
This comparison takes the findings whose routing names exactly one structure (15 of the Merlin authors' labels, 36 of our LLM labels) and averages each finding's AUROC over its neighbours' windows, or over its far structures' windows.
From a far structure's window, scoring over the whole window instead of the mask changes AUROC by \anFarDrl{} (our LLM labels), against \anWinDrl{} from a neighbour's window, which holds much of the finding's structure.

\subsection{Paraphrases}
\label{supp:sec-paraphrase}
A free-text interface should not depend on one wording.
On TriALS-Report every finding was also asked with three paraphrases (short, descriptive and lay; \cref{supp:paraphrase}).
Scored on the structures of each finding's primary prompt, the final model's macro AUROC changes by \snum{-0.6}\ci{-1.0}{-0.1}, \snum{-1.6}\ci{-2.2}{-1.0} and \snum{-1.9}\ci{-2.6}{-1.1} points for the three types.
With its worst paraphrase, the final model (79.8) still scores above every baseline of \cref{supp:paraphrase} under any of its wordings (at most 77.2)
and above the baselines run without paraphrases (RADAR, GLINT-CT and NV-Reason-CT; at most 75.6 in \cref{tab:main}).
\begin{table}[t]
  \centering
  \scriptsize
  \setlength{\tabcolsep}{2pt}
  \begin{tabular}{@{}lccccc@{}}
    \toprule
    \textbf{Model} & \textbf{Primary} & \textbf{Short} & \textbf{Descr.} & \textbf{Lay} & \textbf{Worst$-$prim.}\\
    \midrule
    \textbf{Ours} & 81.7 & 81.1 & 80.1 & 79.8 & $-$1.9\\
    \textbf{Base}\textsuperscript{*} & 75.8 & 75.6 & 74.9 & 74.5 & $-$1.3\\
    \textbf{Merlin + CT-RATE abl.\ model}\textsuperscript{*} & 77.3 & 77.3 & 76.8 & 75.7 & $-$1.6\\
    \midrule
    CT-CLIP & 61.5 & 61.9 & 61.7 & 61.0 & $-$0.5\\
    COLIPRI & 68.3 & 66.9 & 67.1 & 66.4 & $-$1.9\\
    Merlin & 68.1 & 67.5 & 61.0 & 64.2 & $-$7.1\\
    RadFinder & 72.9 & 73.4 & 72.4 & 71.1 & $-$1.8\\
    Jolia, global head & 60.5 & 60.6 & 60.3 & 60.7 & $-$0.2\\
    Jolia, per-organ head & 60.7 & 59.6 & 59.4 & 59.6 & $-$1.3\\
    RADAR+ & 70.2 & 68.1 & 67.4 & 66.6 & $-$3.6\\
    RADAR+ ft & 75.0 & 77.2 & 74.2 & 73.9 & $-$1.1\\
    \bottomrule
  \end{tabular}
  \caption{\textbf{Paraphrase robustness on TriALS-Report} (test, \nTriALS{} scans, \nColsTriALS{} findings, macro AUROC). Each finding is also prompted with three paraphrases (short, descriptive, lay), scored in the same passes as the primary prompt. Last column: the lowest of the three minus the primary. Ours is the final model of \cref{tab:main} (one training run); each paraphrase is scored on the structures of its finding's primary prompt. \textsuperscript{*}The two ablation models of \cref{supp:sec-ablsetup}, mean over three training runs each (Base: its first three), scored on the scan--finding pairs that every compared row scored. RADAR reads Chinese prototypes, which have no paraphrases; fVLM (chest only), GLINT-CT and NV-Reason-CT were not run with paraphrases.}
  \label{supp:paraphrase}
\end{table}

\subsection{Wrong-structure test}
\label{supp:grounding}
The wrong-structure test of \cref{tab:grounding} scores each finding prompt on the organs of a fixed pool other than its own, with the structure named explicitly; a structure that the model does not find takes the model's lowest score, as in \cref{tab:main}.
The drop is the AUROC with the right structure named minus that with a wrong one, the lead of the right prompt in \cref{tab:grounding}; the margin is the lead of the finding's own prompt over the generic score, the mean of the other findings' prompts on the same organ.
For the final model the drop has a confidence interval above zero for 26 of the \nFoldFindings{} findings; the exception is prostatomegaly, which it scores poorly on the prostate itself.
Paired on the same findings with Base (\cref{supp:sec-ablsetup}, first run, scored over the mask), the final model's drop is smaller and its margin over the generic score is larger (final model minus Base, one run each: \grPairDrop{} and \grPairMargin).
Without the rows of structures that the model did not find, the final model's drop is \grDropNoFlagF.

The split by view is made for the Merlin findings only.
Each pair of a finding and another organ is assigned by the share of the mask of the finding's own structure that lies inside the other organ's window, as the median over the test scans: in view at 90\,\% or more (\nGrInFindings{} findings have such pairs), out of view under 10\,\% (\nGrOutFindings{} findings).
Both models use the same bins, computed from the final model's windows.
From in view to out of view, the final model's drop grows from \grDropInF{} to \grDropOutF{}, and Base's does not (\grDropInM{} and \grDropOutM); paired over the 17 findings that have pairs in both bins, the change is \grOutMinusInF{} and \grOutMinusInM.

The ablation run that scores over the whole window (\cref{tab:lookread}(e)) scores single-structure findings at \anOwnWin{} from the structure's own window (15 findings) and at \anFarWin{} from windows that cannot contain it (13 findings).

\subsection{Held-out findings}
\label{supp:sec-heldout}

We split \nFoldFindings{} of the Merlin authors' findings into \nFoldRuns{} folds of \nFoldSize{} and train the Merlin-only ablation model once per fold with that fold's findings removed: every training example of a positive case on the finding's organs is dropped, and the finding's phrases and paraphrases are scrubbed from all other examples.
Each finding is then scored by one run that never saw it and two that did (\cref{supp:openset}).
On Merlin test, held-out findings change by \foldD{} AUROC points, from \foldSeen{} (the mean of the two runs that saw each finding) to \foldUnseen{} (the run that never saw it), so the model keeps \foldR{} of its above-chance skill.
The loss is similar on the \nFoldNotSeg{} findings that were never segmentation targets (\foldDnoseg), so segmentation exposure does not explain the retained skill.
A held-out finding's own prompt is not separated from the generic score, the mean of the other findings' prompts on its organ (\foldMargin), so we make no claim that the model recognises a finding it never trained on; what transfers is noticing that the named structure is abnormal.
Per finding (descriptive), the two findings with the largest drops, splenomegaly and hepatic steatosis, are defined by the organ's size or overall density (type S of \cref{supp:types}).

The final model's design (scored over the whole window, $\star$ in \cref{tab:lookread}), retrained once without \nASevenHO{} of these findings (two folds together), scores them at \aSevenHO{} against \aSevenTr{} when trained on all findings ($\Delta$ \aSevenD); it keeps \aSevenR{} of its above-chance skill, and the fold runs above, scored over the mask, keep \aSevenMaskR{} on the same findings (no CI).
The \nASevenCtl{} findings this run still trains on (the third fold, lymphadenopathy and surgically absent gallbladder) move by only \aSevenCtl{} points, so its loss is specific to the held-out findings.

\begin{table}[t]
  \centering
  \footnotesize
  \renewcommand{\cifont}{\scriptsize}
  \setlength{\tabcolsep}{3pt}
  \heattrue\heatfillfalse  %
  \begin{tabular*}{\linewidth}{@{\extracolsep{\fill}}L{5.3cm}c@{}}
    \toprule
    \textbf{Measure} (\nFoldFindings{} findings unless noted) & \textbf{Value} [95\,\% CI]\\
    \midrule
    Drop when held out, $D$: AUROC of the run that never saw the finding minus the mean of the two that did & \foldD\\
    Share of the above-chance AUROC kept, $r$                                     & \foldR\\
    Margin of a held-out finding's prompt over the mean of the other findings' prompts on its organ (24 findings with at least two) & \foldMargin\\
    $D$ over the \nFoldNotSeg{} findings that were never segmentation targets      & \foldDnoseg\\
    Held-out runs minus Base (first run), on the same findings                        & \foldSone\\
    \midrule
    \multicolumn{2}{c}{\textit{The same \nFoldFindings{} findings, macro AUROC}}\\
    \textbf{Base, finding held out} (scored by the run that never saw it)          & \foldUnseen\\
    Base, finding seen (mean of the two held-out runs that saw it)                  & \foldSeen\\
    Base (saw every finding)                                                        & \foldRM\\
    \bottomrule
  \end{tabular*}
  \caption{\textbf{Held-out official findings.} Each of \nFoldRuns{} extra trainings on Merlin removes \nFoldSize{} of \nFoldFindings{} of the Merlin authors' official findings from all training text, held out together with co-occurring findings on the same organs, so every finding is scored by one model that never saw it and by two that did.
  Merlin test with the authors' labels; macros over findings with a bootstrap CI over findings and scans. Base: the ablation model (\cref{supp:sec-ablsetup}), first run.
  On findings that no fold touches (our LLM labels, outside the Merlin authors' list), each held-out run stays within $\pm$\foldCtrlTol{} of Base (\foldCtrlBzero, \foldCtrlBone{} and \foldCtrlBtwo).}
  \label{supp:openset}
\end{table}

\subsection{Held-out structures}
\label{supp:sec-hostruct}
The model of \cref{supp:hostruct} never sees these \nHoStruct{} structures in a classification example: duodenum, both iliac arteries, vertebrae L1 and L3, both femurs, inferior vena cava, left kidney and right middle lobe. Its segmentation part still knows them.
Eight of the ten are parts of structures that classification training does show (the left kidney is part of the kidneys); for them the test asks whether the model can score a part that it was shown only inside the whole. The two iliac arteries lie in no trained structure and are the stricter test.
On Merlin test, findings at the \nHoStruct{} held-out structures are classified at \hsDetHO, \hsDetDiffShort{} below the model that trained on them (\hsDetDiff), and the structure is distinguished from its neighbour at \hsLocHO: on scans where a finding lies in exactly one of two neighbouring structures (such as the left and the right kidney, or two adjacent vertebrae), this is the AUROC of the difference between its two scores (chance 50). On structures both models trained, the two agree (\hsDose), so the cost belongs to the held-out structures.
At the iliac arteries the finding AUROC is \hsIliacHO{} (left\,/\,right) against \hsIliacRM{} for the model that trained on them.
The finding AUROC's point estimate thus stays within the non-inferiority margin of $-\hsMargin$ set before the test, although its CI crosses it; distinguishing a structure from its neighbour stays within it, CI included (\hsLocDiff).
\begin{table}[t]
  \centering
  \footnotesize
  \renewcommand{\cifont}{\tiny}
  \setlength{\tabcolsep}{2pt}
  \heattrue\heatfillfalse
  \begin{tabular}{@{}lcc@{}}
    \toprule
    \textbf{\nHoStruct{} structures held out} & \makecell{\textbf{Finding}\\\textbf{AUROC}} & \makecell{\textbf{Structure vs.}\\\textbf{neighbour}}\\
    \midrule
    All structures trained   & \hsDetRM   & \hsLocRM\\
    \quad iliac arteries (L\,/\,R)$^{a}$ & \hsIliacRM & --\\
    \nHoStruct{} held out    & \hsDetHO   & \hsLocHO\\
    \quad iliac arteries (L\,/\,R)$^{a}$ & \hsIliacHO & --\\
    Held out minus trained   & \hsDetDiff & \hsLocDiff\\
    \bottomrule
  \end{tabular}
  \caption{\textbf{Structures held out of classification training.} The Merlin-only ablation model retrained without \nHoStruct{} structures in classification (their segmentation is still learned); Merlin test, our LLM labels; margin $-\hsMargin$. Structure vs.\ neighbour: on scans with the finding in exactly one of two neighbouring structures, the AUROC of the difference between its two scores. $^{a}$In no trained structure; no CI.}
  \label{supp:hostruct}
\end{table}

\subsection{Encoder features}
\label{supp:sec-pca}

\begin{figure*}[t]
  \centering
  \includegraphics[width=\textwidth]{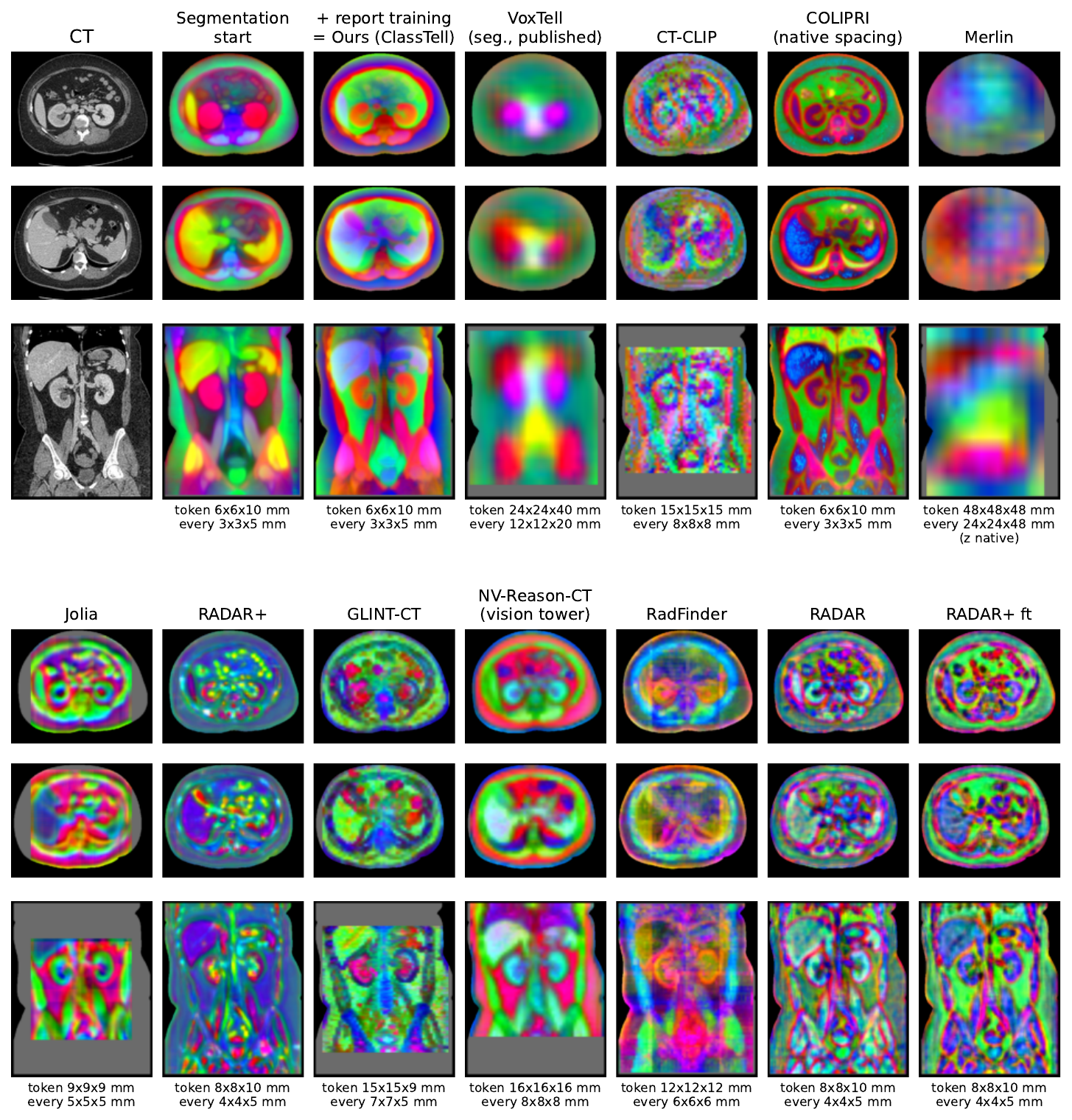}
  \caption{\textbf{Encoder features, projected.} One public Merlin validation scan, which no test set contains; in each of the two blocks, rows: axial at the kidneys, axial through the upper abdomen, coronal. Columns: the CT (top left, for both blocks), our two training stages (the segmentation start, then \method{} after report training), VoxTell and the baselines of \cref{tab:main}. Each model reads the scan with its own preprocessing, except COLIPRI, which reads it at native spacing instead of its 2\,mm grid (16\,mm tokens); its last feature map before any pooling or projection head is sampled every half token. Inside the body, every feature channel is regressed on a cubic polynomial of the position and only the residual is kept; one PCA per model is fitted on these residuals pooled over \nPcaScans{} Merlin validation scans (this one included), and its three leading components, each stretched from its pooled \pcaStretch{} percentile, are shown as RGB at the scan's geometry, grey outside the model's input crop. Colours mean nothing across columns. The token size is under each column. fVLM is missing: its released checkpoint reads lung, heart, esophagus and aorta only.}
  \label{supp:pca}
\end{figure*}

\begin{figure*}[t]
  \centering
  \includegraphics[width=0.75\textwidth]{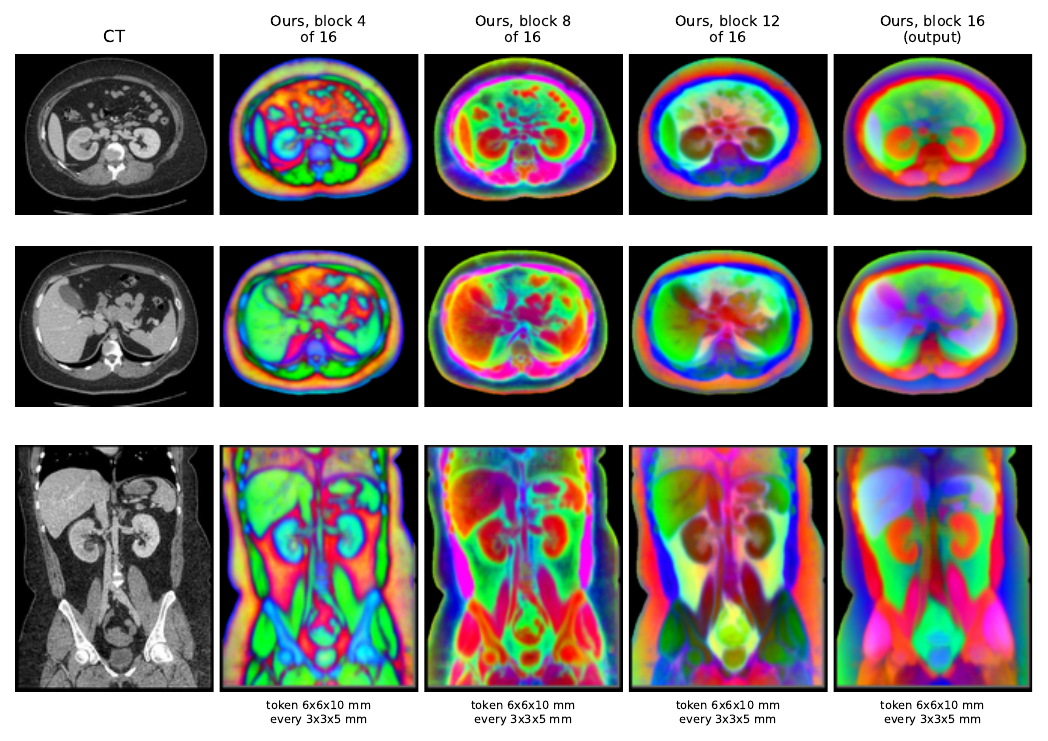}
  \caption{\textbf{Our encoder through its depth.} Same scan, slices and projection as \cref{supp:pca}: the token map of our final model after blocks \pcaBlocks{} of its \nEncBlocks{} transformer blocks (each block's output normalised per token). The classifier reads the last one.}
  \label{supp:pca_depth}
\end{figure*}

\begin{figure*}[tp]
  \centering
  \includegraphics[width=0.55\textwidth]{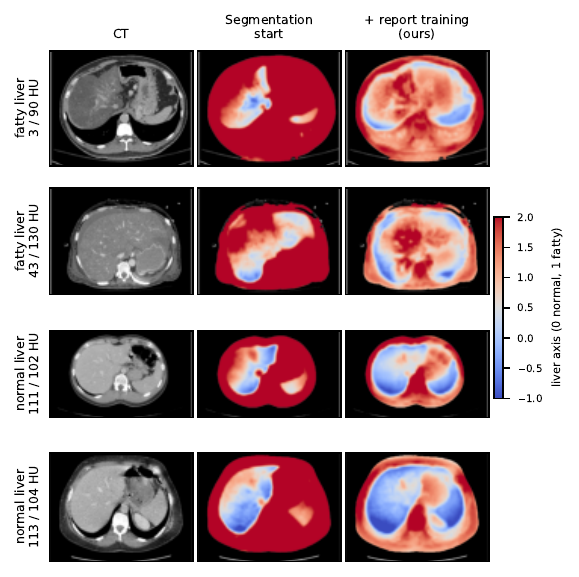}
  \caption{\textbf{Fatty and normal livers in the encoder features, before and after report training.} Four Merlin validation scans (rows; left: median HU of liver\,/\,spleen), each token projected on its model's fatty-versus-normal liver axis: the mean liver feature of \pcaSteatN{} fatty livers (clear cases: positive in the Merlin authors' labels, liver at least \pcaSteatFatLS{}\,HU below the spleen) minus that of \pcaSteatN{} normal livers, both without the shown scan; 0 marks the normal-liver mean, 1 the fatty-liver mean. Hepatic steatosis was never a segmentation target. Separation of the liver means, leave-one-out, in within-group SDs: \pcaSteatSeg{} (segmentation start) and \pcaSteatOurs{} (after report training).}
  \label{supp:pca_steat}
\end{figure*}

\Cref{supp:pca} shows what each image encoder computes before any text enters: its last dense feature map, reduced to three principal components and shown as colour.
In most encoders the leading components follow the position in the body rather than the anatomy.
We remove this trend from every model before the projection.
The segmentation start gives each organ one smooth region: liver and spleen, both kidneys, the psoas and iliac muscles and the bladder stand out from a uniform background. Report training keeps these regions and adds a band along the body wall.
\Cref{supp:pca_depth} follows our encoder through its depth: the early blocks keep fine structure (renal cortex and sinus, single muscles, bowel loops), the later ones merge it into one colour per structure.
\Cref{supp:pca_steat} gives one example of what report training changes. Fatty liver was never a segmentation target; along an axis fitted to separate fatty from normal livers, the two groups lie \pcaSteatOurs{} within-group SDs apart after report training, against \pcaSteatSeg{} after segmentation alone.

\subsection{Attention weights and failure cases}
\label{supp:sec-attn}
\begin{figure*}[tp]
  \centering
  \includegraphics[width=\textwidth]{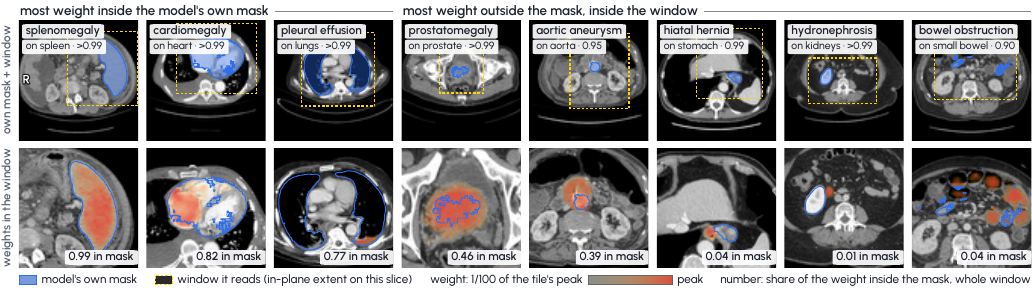}
  \caption{\textbf{Attention weights and the model's own mask on eight Merlin validation scans.} Seven scans are, per finding, the validation scan positive in the authors' labels with the highest score on a structure the LLM names; the small-bowel scan is, among scans positive for both bowel obstruction and submucosal edema, the one whose lower score of the two is highest. Top: one axial slice (the slice of tokens with the most weight for the finding), the model's own mask (blue) and the window it reads (dashed). Bottom: the window on that slice, with the weights (red = the tile's peak, fading out towards 1/100 of it) and the mask's outline. The number is the share of the weight on the mask over the whole window, not only the slice shown. On the aorta and the small bowel the model's own mask agrees less with TotalSegmentator's (Dice 80.1 and 48.0; 85.0 to 97.7 elsewhere), so part of their weight outside the mask may lie on the structure itself. Scores are $\sigma(z)$. The maps show which tokens a score rests on; they are not a segmentation of the finding (\cref{supp:sec-attn}).}
  \label{supp:fig-attention}
\end{figure*}

\begin{figure*}[t]
  \centering
  \includegraphics[width=\textwidth]{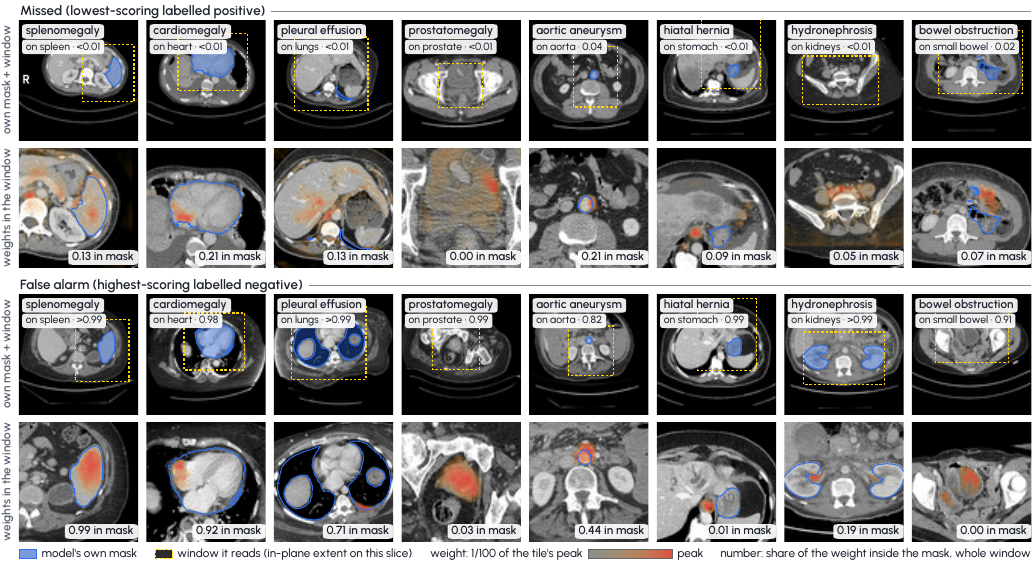}
  \caption{\textbf{Failure cases on the eight findings of \cref{supp:fig-attention}.} Top block: per finding, the Merlin validation scan positive in the authors' labels with the lowest score on the structure shown, among scans where the model finds it; bottom block: the negative with the highest score. Layout, weights and the number as in \cref{supp:fig-attention}; a tile without blue shows a slice that lies off the model's own mask, which agrees with TotalSegmentator's at Dice 79.4 to 98.9, except on the two prostate scans (8.9, 19.1) and the two small-bowel scans (65.7, 34.5). Scores are $\sigma(z)$ (\cref{supp:sec-attn}).}
  \label{supp:fig-fail}
\end{figure*}

\Cref{supp:fig-attention} shows the final model's weights $a_i$ (\cref{eq:readout}) on eight Merlin validation scans, with the model's own mask and the window it reads.
On three, most of the weight lies inside the mask; on five, most lies outside it, inside the window.
\Cref{supp:fig-fail} shows the same eight findings where the model fails: the labelled positive it scores lowest and the labelled negative it scores highest.
By their reports, five misses are mild, small or uncertain cases and two are label errors (the report says the finding has resolved); three false alarms are related conditions that the report names instead (pericardial effusion, aortic plaque, mild pelviectasis), and three have no cause in the report.
In the remaining three, both prostate scans and the small-bowel false alarm, the model's own mask covers little of the structure, so these failures may begin in segmentation.

The measurement that the caption of \cref{fig:attention} cites covers the CancerVerse validation tumours of four organs (liver, kidney, pancreas, stomach); this split holds 10\,\% of the CancerVerse patients outside our test set.
On every such validation scan without thick slices (582 tumour masks, one per organ and scan, on 496 scans), the malignancy prompt puts a median 23\,\% of its weight on the tokens that touch the tumour, which cover 0.5\,\% of the window (per scan a median 31.5\ci{25.9}{37.1} times their share), and its highest-weighted token lies on the tumour in 70\,\% of scans (chance: the tumour's share of the window, 4\,\% on average).
An unrelated finding prompt on the same window also leans towards the tumour (7 times its share, top token on it in 32\,\%), so part of this follows the abnormal tissue itself.
These maps are coarse (tokens of $8{\times}8{\times}8$ voxels) and not trained to segment.
In this measurement TotalSegmentator masks place the windows; the mask only places the window, and the weights cover every token in it.

\section{Limitations}
\label{supp:sec-limits}
\label{supp:sec-limitations}

\textbf{Labels.} To avoid grading ourselves with our own LLM labeller, every number of \cref{tab:main} on the four test sets with released labels (Merlin, CT-RATE, TriALS-Report and CancerVerse) uses labels made by others. Merlin uses its authors' findings and CT-RATE its official labels. TriALS-Report uses its authors' LLM labels, taken from the report of the same patient's contrast-enhanced scan, not of the non-contrast scan that is tested. CancerVerse uses its expert tumour masks, which can miss liver metastases that the report states.
Our LLM labels grade only what no other labels cover (\extcohortThe, Gastric-X, the held-out structures of \cref{supp:hostruct}, some ablation rows). The reports of \extcohortThe{} are not in English, so there the LLM answers English questions about non-English reports, and its answers were checked only on English reports.

\textbf{Context.} Three kinds of information could be lost. The ablation models' mean over the mask's tokens does not carry the structure's size. The per-scan intensity normalisation removes the absolute CT density (Hounsfield units, HU). Attention inside one structure cannot compare it with another. Only the last shows in \cref{supp:types}: findings that depend on context outside the structure gain least from segmentation pre-training (\ftGainCtrC{} against the other types), while size and density findings do not stand out (\ftGainCtrS).

\textbf{Segmentation exposure.} Some test findings, such as renal cysts, pleural effusion and liver metastases, were segmentation targets of the encoder's pre-training (for the ablation models of \cref{supp:sec-heldout}: \nSegPairs{} image--mask pairs from \nSegSources{} public datasets), so our held-out findings are not zero-shot.
The former segmentation targets alone do not explain our results: their gain from segmentation pre-training does not stand out (\ftGainCtrT; \cref{supp:types}), and held-out findings that were never segmentation targets lose as much as all held-out findings (\foldDnoseg).
Findings defined by a structure's size or overall density, which no segmentation label names, still gain \ftGainS{}, so the gain is not only transferred lesion segmentation.

\textbf{Pre-training images.} The final model has no self-supervised stage. The self-supervised stage of the ablation models (\cref{supp:budget}) excluded CT-RATE and LIDC and holds none of our test sets' collections (checked by collection).

\textbf{Single runs.} The final model is one training run, so its comparisons say at most ``ahead of'' (\cref{sec:stats}), and the ablation models and held-out runs are one run each, except Base (\ablRuns{} runs) and the models with three runs in \cref{supp:paraphrase} and \cref{supp:sec-seeds}.
Single findings vary between runs much more than macro AUROC does, so we claim only on macro AUROC.

\textbf{Own masks.} A model trained on TotalSegmentator masks changed AUROC by \dOwnMasks{} on Merlin validation when it read its own masks of \nOwnSwapOrgans{} organs instead, mostly at bowel findings. To avoid this mismatch between training and test, the final model trains on and reads its own masks (\cref{supp:sec-ourtest}), with no fallback to TotalSegmentator at test time, so any remaining gap shows in its results.

\textbf{Ablation setup.} The ablations train on Merlin reports alone and read TotalSegmentator masks, so the sizes of their effects are measured in that setup, not on the final model. For the final model itself, scoring over the whole window was chosen on validation data (\cref{supp:sec-plans}), its scores follow the named structure (\cref{tab:grounding}), and it keeps the segmentation ability of its start (\cref{supp:segkept}).

\section{Other CT models}
\label{supp:sec-related}

\begin{table*}[t]
  \centering
  \footnotesize
  \setlength{\tabcolsep}{6pt}
  \newcommand{\pt}{$\sim$}
  \begin{tabular}{@{}lcccccc@{}}
    \toprule
     & \makecell{\textbf{Struct.}\\\textbf{score}} & \makecell{\textbf{Free-text}\\\textbf{finding}} & \makecell{\textbf{Free-text}\\\textbf{structure}} & \makecell{\textbf{Own}\\\textbf{masks}} & \makecell{\textbf{Native}\\\textbf{spacing}} & \makecell{\textbf{Public}\\\textbf{reports}}\\
    \midrule
    CT-CLIP~\cite{ct-rate}, Merlin~\cite{blankemeier2026merlincomputedtomographyvisionlanguage} & \xmark & \cmark & \xmark & \xmark & \xmark & \cmark\\
    fVLM~\cite{shui2025largescalefinegrainedvisionlanguagepretraining} & \cmark & \pt & \xmark & \xmark & \xmark & \pt\\
    RADAR~\cite{zhang2026radar} & \cmark & \pt & \xmark & \cmark & \xmark & \xmark\\
    ACA~\cite{kenia2026anatomycontextualizedadaptationct} & \pt & \cmark & \xmark & \xmark & \xmark & \cmark\\
    ORACLE-CT~\cite{dahal2026oraclectanatomyawaresupportpooling} & \cmark & \xmark & \xmark & \xmark & \xmark & \pt\\
    Super-Generalist~\cite{zhang2026supergeneralistcomprehensiveaccuratemedical} & \pt & \pt & \xmark & \cmark & \xmark & \pt\\
    CT-DiagVLM~\cite{shi2026ctdiagvlm} & \cmark & \pt & \xmark & \cmark & \xmark & \cmark\\
    EXACT~\cite{bai2026exactexplainableanomalyawarevision} & \cmark & \xmark & \xmark & \cmark & \xmark & \cmark\\
    SAM~3~\cite{carion2026sam3} & \xmark & \xmark & \pt & \cmark & -- & \xmark\\
    VoxTell~\cite{rokuss2025voxtellfreetextpromptableuniversal} & \xmark & \xmark & \cmark & \cmark & -- & \xmark\\
    \midrule
    \textbf{Ours} & \cmark & \cmark & \cmark & \cmark & \cmark & \cmark\\
    \bottomrule
  \end{tabular}
  \caption{\textbf{What each model offers.} Struct.\ score: a finding is scored on one structure; free text: a phrase, not a label (\pt: text routed to a fixed slot, or label-built prototypes); own masks: the model segments the structure itself; native spacing: the scan is not resampled (ours: except CT-RATE's isotropic copy and thick-slice scans, \cref{supp:sec-ourtest}); public reports: trained on public report--CT pairs (\pt: partly, or labels instead); in the other columns \pt{} means in part. SAM~3 and VoxTell segment and score no finding (--: does not apply).}
  \label{supp:capability}
\end{table*}

\begin{table*}[t]
\centering
\scriptsize
\setlength{\tabcolsep}{3pt}
\begin{tabular}{@{}lccccc@{}}
\toprule
 & \multicolumn{5}{c}{\textbf{Authors' labels} (\nColsMerlinCommon{} findings)}\\
\cmidrule(l){2-6}
\textbf{Model} & Run 1 & Run 2 & Run 3 & Mean & SD\\
\midrule
Cell c of \cref{tab:ablation} (random weights, seg.\ pre-training) & 85.8 & 85.5 & 85.6 & 85.6 & 0.16\\
Cell d of \cref{tab:ablation} (MAE, seg.\ pre-training) & 86.5 & 86.2 & 85.1 & 85.9 & 0.75\\
Ablation model (cell d + joint seg.\ steps) & 86.3 & 85.9 & 86.0 & 86.1 & 0.22\\
Mask, mean (reference setup of \cref{tab:lookread}(a)) & 86.6 & 85.9 & 86.5 & 86.3 & 0.38\\
Mask, attention & 87.6 & 86.5 & 86.8 & 86.9 & 0.59\\
Window, scored over the mask & 90.5 & 90.0 & 90.0 & 90.2 & 0.28\\
Window, scored over the window$^{\star}$ & 90.0 & 89.1 & 89.3 & 89.5 & 0.50\\
Window$^{\star}$ without joint seg.\ steps & 89.2 & 89.0 & 88.3 & 88.8 & 0.47\\
Ablation model (validation) & 86.6 & 86.0 & 86.7 & 86.4 & 0.37\\
Without both teacher parts (validation) & 85.0 & 84.3 & 83.9 & 84.4 & 0.52\\
\midrule
\textbf{Comparison} & $\Delta_1$ & $\Delta_2$ & $\Delta_3$ & $\bar\Delta$ [95\,\% CI] & Word\\
\midrule
MAE start: d $-$ c & $+$0.7 & $+$0.7 & $-$0.5 & $+$0.3\,{\tiny[$-$0.6,\,$+$1.2]} & small\\
Joint seg.\ steps: ablation model $-$ d & $-$0.2 & $-$0.3 & $+$0.9 & $+$0.2\,{\tiny[$-$0.7,\,$+$1.0]} & small\\
Attention $-$ mean, on the mask & $+$1.0 & $+$0.6 & $+$0.3 & $+$0.6\,{\tiny[$+$0.0,\,$+$1.3]} & small\\
Scoring over window $-$ over mask & $-$0.5 & $-$0.9 & $-$0.7 & $-$0.7\,{\tiny[$-$1.2,\,$-$0.2]} & small\\
Joint seg.\ steps on the window$^{\star}$ & $+$0.8 & $+$0.1 & $+$1.0 & $+$0.6\,{\tiny[$-$0.0,\,$+$1.3]} & small\\
Both teacher parts $-$ neither (validation) & $+$1.6 & $+$1.7 & $+$2.8 & $+$2.1\,{\tiny[$+$1.1,\,$+$3.0]} & adds\\
\bottomrule
\end{tabular}
\caption{\textbf{Repeated training runs.} Macro AUROC in points on Merlin test (validation where marked); \cref{tab:ablation} (cells c and d) and \cref{tab:lookread}(a) show the means of these runs, other tables run~1 unless their caption says otherwise; the reference of \cref{tab:lookread}, the ablation model, is the mean of its \ablRuns{} runs: its three runs here and run~1 of ``Mask, mean'', which is the same training setup (all six runs of this setup give the same mean and SD, \ablRefAuc{} and \ablRefSD). $\Delta_i$ pairs run~$i$ with run~$i$; $\bar\Delta$ is their mean, its 95\,\% CI widened by their spread, $\bar\Delta \pm 1.96\sqrt{\mathrm{SE}^2 + s^2/3}$. Word: ``adds'' or ``costs'' when $|\bar\Delta| \geq 2\sqrt{\mathrm{SE}^2 + s_*^2/3}$ with $s_* = \max(s, \sqrt{2}\,s_{\mathrm{pool}})$ and $s_{\mathrm{pool}} = \seedPoolAuth$, the pooled run-to-run SD (\cref{supp:sec-seeds}), ``small'' otherwise. $^{\star}$The final model's design, as in \cref{tab:lookread}.}
\label{supp:seeds}
\end{table*}

\Cref{supp:capability} compares what each model offers.
The models that \cref{tab:main} does not run report AUROC under their own protocols: ACA \pubACAMer{} on Merlin (all \nACAMerStudies{} test studies, with a finding-to-anatomy table; \pubACAMerMain{} without it) and \pubACACtr{} on CT-RATE (all 18 labels), ORACLE-CT \pubORACLEMer{} on Merlin's \nMerlinTest{} test studies with a supervised head, Super-Generalist \pubSuGMer{} on Merlin and \pubSuGCtr{} on CT-RATE (16 labels), and CT-DiagVLM \pubCTDiagCtr{} and EXACT \pubEXACTCtr{} on CT-RATE, CT-DiagVLM with a pre-training supervised by the same 16 label classes.
Spectrum~\cite{you2026learningmuchjustwhat} and OCP-CT~\cite{you2026finegrainedvisionlanguagepretrainingorganconditioned} report \pubSpectrumCtr{} and \pubOCPCTCtr{} zero-shot AUROC on CT-RATE, under other label sets and protocols.

\section{Repeated training runs}
\label{supp:sec-seeds}

\begin{table*}[t]
  \heattrue\heatrange{50}{100}
  \centering
  \scriptsize
  \setlength{\tabcolsep}{1.7pt}
  \begin{tabular}{@{}lrcccccccccccccc@{}}
    \toprule
     &  & \multicolumn{8}{c}{\textit{Public data}} & \multicolumn{4}{c}{\textit{Private data}} & \\
    \cmidrule(lr){3-10}\cmidrule(lr){11-14}
    \textbf{Finding} & \textbf{pos.} & \makecell[b]{CT-CLIP} & \makecell[b]{COLIPRI} & \makecell[b]{Merlin} & \makecell[b]{Jolia\\glob.} & \makecell[b]{Jolia\\organ} & \makecell[b]{fVLM} & \makecell[b]{RADAR+} & \makecell[b]{GLINT-\\CT} & \makecell[b]{Rad-\\Finder} & \makecell[b]{RADAR} & \makecell[b]{RADAR+\\ft} & \makecell[b]{NV-Rea-\\son-CT} & \makecell[b]{\textbf{Ours}} & \makecell[b]{Ours\\95\,\% CI}\\
    \midrule
    adrenal masses & 33 & \heat{64.4}64.4 & \heat{64.1}64.1 & \heat{62.4}62.4 & \heat{52.5}52.5 & \heat{45.1}45.1 & -- & \heat{82.0}82.0 & \heat{59.0}59.0 & \heat{78.9}78.9 & \heat{88.7}88.7 & \heat{71.7}71.7 & \heat{76.2}76.2 & \heat{90.0}\textbf{90.0} & 81.4--96.2\\
    ascites & 87 & \heat{53.5}53.5 & \heat{68.7}68.7 & \heat{81.7}81.7 & \heat{85.0}85.0 & \heat{88.2}88.2 & -- & \heat{73.3}73.3 & \heat{82.6}82.6 & \heat{80.4}80.4 & \heat{67.6}67.6 & \heat{71.0}71.0 & \heat{85.3}85.3 & \heat{88.9}\textbf{88.9} & 84.8--92.4\\
    lymphadenopathy (abdomen, pelvis) & 77 & \heat{65.3}65.3 & \heat{72.5}72.5 & \heat{73.4}73.4 & \heat{64.7}64.7 & \heat{67.6}67.6 & -- & \heat{62.9}62.9 & \heat{60.9}60.9 & \heat{75.2}75.2 & \heat{67.2}67.2 & \heat{75.0}75.0 & \heat{75.7}75.7 & \heat{76.1}\textbf{76.1} & 70.3--81.6\\
    metastatic disease & 92 & \heat{68.5}68.5 & \heat{78.1}78.1 & \heat{71.2}71.2 & \heat{68.1}68.1 & \heat{68.1}68.1 & -- & \heat{68.8}68.8 & \heat{73.7}73.7 & \heat{79.1}79.1 & \heat{67.6}67.6 & \heat{78.5}78.5 & \heat{77.7}77.7 & \heat{82.1}\textbf{82.1} & 77.3--86.9\\
    prostatomegaly & 45 & \heat{63.2}63.2 & \heat{64.1}64.1 & \heat{84.4}\textbf{84.4} & \heat{71.0}71.0 & \heat{55.8}55.8 & -- & \heat{54.1}54.1 & \heat{49.8}49.8 & \heat{82.2}82.2 & \heat{57.6}57.6 & \heat{64.4}64.4 & \heat{64.6}64.6 & \heat{78.4}78.4 & 68.0--88.0\\
    atelectasis & 45 & \heat{54.8}54.8 & \heat{79.4}79.4 & \heat{71.8}71.8 & \heat{63.0}63.0 & \heat{62.6}62.6 & \heat{60.1}60.1 & \heat{77.7}77.7 & \heat{76.9}76.9 & \heat{74.8}74.8 & \heat{72.1}72.1 & \heat{73.2}73.2 & \heat{81.7}81.7 & \heat{83.0}\textbf{83.0} & 77.3--88.0\\
    splenomegaly & 78 & \heat{67.9}67.9 & \heat{80.1}80.1 & \heat{89.4}89.4 & \heat{74.1}74.1 & \heat{77.0}77.0 & -- & \heat{91.7}91.7 & \heat{79.7}79.7 & \heat{87.3}87.3 & \heat{90.5}90.5 & \heat{92.2}92.2 & \heat{88.8}88.8 & \heat{95.3}\textbf{95.3} & 92.4--97.6\\
    accessory spleens & 22 & \heat{54.1}54.1 & \heat{54.6}54.6 & \heat{54.5}54.5 & \heat{44.4}44.4 & \heat{54.2}54.2 & -- & \heat{51.6}51.6 & \heat{63.2}63.2 & \heat{45.8}45.8 & \heat{84.1}\textbf{84.1} & \heat{59.6}59.6 & \heat{56.6}56.6 & \heat{75.0}75.0 & 61.0--88.0\\
    intrahepatic biliary dilation & 27 & \heat{66.2}66.2 & \heat{75.5}75.5 & \heat{81.2}81.2 & \heat{66.8}66.8 & \heat{63.0}63.0 & -- & \heat{81.1}81.1 & \heat{72.8}72.8 & \heat{79.4}79.4 & \heat{87.5}87.5 & \heat{86.8}86.8 & \heat{74.1}74.1 & \heat{90.9}\textbf{90.9} & 83.9--96.5\\
    hepatomegaly & 140 & \heat{59.2}59.2 & \heat{62.1}62.1 & \heat{55.3}55.3 & \heat{46.7}46.7 & \heat{54.1}54.1 & -- & \heat{65.4}65.4 & \heat{61.5}61.5 & \heat{54.8}54.8 & \heat{58.9}58.9 & \heat{61.5}61.5 & \heat{61.7}61.7 & \heat{70.8}\textbf{70.8} & 65.6--76.3\\
    hepatic steatosis & 79 & \heat{59.9}59.9 & \heat{59.9}59.9 & \heat{52.8}52.8 & \heat{37.2}37.2 & \heat{47.7}47.7 & -- & \heat{68.1}68.1 & \heat{58.7}58.7 & \heat{55.8}55.8 & \heat{69.5}69.5 & \heat{62.8}62.8 & \heat{74.4}\textbf{74.4} & \heat{66.3}66.3 & 59.4--73.3\\
    cirrhosis & 69 & \heat{73.7}73.7 & \heat{83.1}83.1 & \heat{90.9}90.9 & \heat{85.9}85.9 & \heat{83.6}83.6 & -- & \heat{92.0}92.0 & \heat{83.8}83.8 & \heat{96.2}96.2 & \heat{94.7}94.7 & \heat{93.9}93.9 & \heat{89.9}89.9 & \heat{96.4}\textbf{96.4} & 94.4--98.2\\
    hepatic cysts & 39 & \heat{47.8}47.8 & \heat{51.0}51.0 & \heat{48.0}48.0 & \heat{48.0}48.0 & \heat{45.6}45.6 & -- & \heat{53.0}53.0 & \heat{63.4}63.4 & \heat{53.7}53.7 & \heat{78.7}78.7 & \heat{72.6}72.6 & \heat{69.5}69.5 & \heat{86.8}\textbf{86.8} & 79.1--93.4\\
    hepatic hemangiomas & 37 & \heat{58.5}58.5 & \heat{43.2}43.2 & \heat{39.9}39.9 & \heat{37.2}37.2 & \heat{44.1}44.1 & -- & \heat{52.5}52.5 & \heat{39.5}39.5 & \heat{59.9}\textbf{59.9} & \heat{55.8}55.8 & \heat{49.5}49.5 & \heat{51.8}51.8 & \heat{56.9}56.9 & 48.2--66.1\\
    hepatic masses & 168 & \heat{65.3}65.3 & \heat{66.2}66.2 & \heat{65.0}65.0 & \heat{57.2}57.2 & \heat{60.8}60.8 & -- & \heat{67.6}67.6 & \heat{75.1}75.1 & \heat{76.0}76.0 & \heat{74.6}74.6 & \heat{67.4}67.4 & \heat{75.3}75.3 & \heat{80.4}\textbf{80.4} & 75.6--84.6\\
    hepatic metastases & 39 & \heat{68.3}68.3 & \heat{80.5}80.5 & \heat{75.3}75.3 & \heat{69.4}69.4 & \heat{73.2}73.2 & -- & \heat{74.2}74.2 & \heat{86.1}86.1 & \heat{85.0}85.0 & \heat{88.2}\textbf{88.2} & \heat{87.8}87.8 & \heat{79.7}79.7 & \heat{82.0}82.0 & 74.3--88.8\\
    liver after resection & 28 & \heat{60.6}60.6 & \heat{75.5}75.5 & \heat{74.0}74.0 & \heat{69.8}69.8 & \heat{63.7}63.7 & -- & \heat{72.8}72.8 & \heat{74.9}74.9 & \heat{81.6}\textbf{81.6} & \heat{54.7}54.7 & \heat{76.3}76.3 & \heat{73.6}73.6 & \heat{73.9}73.9 & 61.2--85.5\\
    gallstones & 38 & \heat{68.1}68.1 & \heat{71.2}71.2 & \heat{71.4}71.4 & \heat{68.0}68.0 & \heat{65.2}65.2 & -- & \heat{92.2}92.2 & \heat{87.7}87.7 & \heat{79.2}79.2 & \heat{95.1}\textbf{95.1} & \heat{94.4}94.4 & \heat{89.0}89.0 & \heat{93.9}93.9 & 87.0--99.6\\
    renal hypodensities & 36 & \heat{53.0}53.0 & \heat{52.6}52.6 & \heat{61.9}61.9 & \heat{53.7}53.7 & \heat{54.2}54.2 & -- & \heat{52.8}52.8 & \heat{69.2}69.2 & \heat{55.9}55.9 & \heat{67.9}67.9 & \heat{64.7}64.7 & \heat{69.4}\textbf{69.4} & \heat{66.9}66.9 & 58.2--75.8\\
    simple renal cysts & 93 & \heat{64.2}64.2 & \heat{71.4}71.4 & \heat{70.4}70.4 & \heat{54.2}54.2 & \heat{42.8}42.8 & -- & \heat{60.3}60.3 & \heat{72.1}72.1 & \heat{74.9}74.9 & \heat{78.5}78.5 & \heat{78.4}78.4 & \heat{70.9}70.9 & \heat{82.8}\textbf{82.8} & 77.2--87.8\\
    renal stones & 38 & \heat{56.0}56.0 & \heat{80.3}80.3 & \heat{54.3}54.3 & \heat{53.6}53.6 & \heat{58.6}58.6 & -- & \heat{80.3}80.3 & \heat{79.9}79.9 & \heat{74.0}74.0 & \heat{89.1}89.1 & \heat{93.7}93.7 & \heat{90.4}90.4 & \heat{98.6}\textbf{98.6} & 97.2--99.6\\
    \midrule
    \textit{macro} &  & 61.5 & 68.3 & 68.1 & 60.5 & 60.7 & 50.5 & 70.2 & 70.0 & 72.9 & 75.6 & 75.0 & 75.1 & 81.7 & \\
    \bottomrule
  \end{tabular}
  \caption{\textbf{TriALS-Report test, released labels, per finding.} AUROC of each finding in the evaluation of \cref{tab:main} (all 21 findings, 388 scans); pos.: positives in the labels released with TriALS-Report. Colour, bold, marks, last line and last column as in \cref{supp:pf_merlin}.}
  \label{supp:pf_trials}
\end{table*}

\begin{table*}[t]
  \heattrue\heatrange{50}{100}
  \centering
  \scriptsize
  \setlength{\tabcolsep}{1.7pt}
  \begin{tabular}{@{}lrcccccccccccccc@{}}
    \toprule
     &  & \multicolumn{8}{c}{\textit{Public data}} & \multicolumn{4}{c}{\textit{Private data}} & \\
    \cmidrule(lr){3-10}\cmidrule(lr){11-14}
    \textbf{Finding} & \textbf{pos.} & \makecell[b]{CT-CLIP} & \makecell[b]{COLIPRI} & \makecell[b]{Merlin} & \makecell[b]{Jolia\\glob.} & \makecell[b]{Jolia\\organ} & \makecell[b]{fVLM} & \makecell[b]{RADAR+} & \makecell[b]{GLINT-\\CT} & \makecell[b]{Rad-\\Finder} & \makecell[b]{RADAR} & \makecell[b]{RADAR+\\ft} & \makecell[b]{NV-Rea-\\son-CT} & \makecell[b]{\textbf{Ours}} & \makecell[b]{Ours\\95\,\% CI}\\
    \midrule
    renal hypodensities & 531 & \heat{60.7}60.7 & \heat{53.1}53.1 & \heat{56.3}56.3 & \heat{58.1}58.1 & \heat{58.5}58.5 & -- & \heat{65.9}65.9 & \heat{52.7}52.7 & \heat{52.7}52.7 & \heat{84.3}\textbf{84.3} & \heat{82.7}82.7 & \heat{68.1}68.1 & \heat{70.2}70.2 & 66.6--73.7\\
    renal cyst & 522 & \heat{62.8}62.8 & \heat{56.0}56.0 & \heat{59.2}59.2 & \heat{56.6}56.6 & \heat{54.3}54.3 & -- & \heat{66.8}66.8 & \heat{60.0}60.0 & \heat{67.6}67.6 & \heat{83.8}\textbf{83.8} & \heat{81.6}81.6 & \heat{67.9}67.9 & \heat{75.5}75.5 & 72.1--78.8\\
    surgically absent gallbladder & 51 & \heat{46.5}46.5 & \heat{57.3}57.3 & \heat{73.9}73.9 & \heat{76.4}76.4 & \heat{60.5}60.5 & -- & \heat{84.3}84.3 & \heat{66.0}66.0 & \heat{57.4}57.4 & \heat{77.2}77.2 & \heat{83.8}83.8 & \heat{67.4}67.4 & \heat{88.5}\textbf{88.5} & 84.3--91.9\\
    prostatomegaly & 297 & \heat{57.5}57.5 & \heat{50.2}50.2 & \heat{70.8}70.8 & \heat{71.2}71.2 & \heat{61.7}61.7 & -- & \heat{52.1}52.1 & \heat{55.6}55.6 & \heat{76.8}\textbf{76.8} & \heat{54.3}54.3 & \heat{54.3}54.3 & \heat{57.9}57.9 & \heat{59.4}59.4 & 55.3--63.3\\
    biliary ductal dilation & 22 & \heat{43.7}43.7 & \heat{48.3}48.3 & \heat{74.6}74.6 & \heat{60.0}60.0 & \heat{71.7}71.7 & -- & \heat{82.9}82.9 & \heat{57.6}57.6 & \heat{62.9}62.9 & \heat{81.3}81.3 & \heat{90.2}\textbf{90.2} & \heat{74.9}74.9 & \heat{84.5}84.5 & 77.5--90.6\\
    splenomegaly & 16 & \heat{61.0}61.0 & \heat{61.8}61.8 & \heat{77.0}77.0 & \heat{80.9}80.9 & \heat{77.5}77.5 & -- & \heat{87.1}87.1 & \heat{58.3}58.3 & \heat{65.0}65.0 & \heat{83.3}83.3 & \heat{88.9}88.9 & \heat{86.5}86.5 & \heat{94.1}\textbf{94.1} & 89.3--97.4\\
    atherosclerosis & 233 & \heat{59.9}59.9 & \heat{76.0}76.0 & \heat{66.9}66.9 & \heat{60.8}60.8 & \heat{60.8}60.8 & \heat{63.1}63.1 & \heat{81.9}81.9 & \heat{78.4}78.4 & \heat{73.6}73.6 & \heat{74.0}74.0 & \heat{83.5}\textbf{83.5} & \heat{76.2}76.2 & \heat{78.6}78.6 & 75.2--81.6\\
    ascites & 52 & \heat{29.0}29.0 & \heat{41.6}41.6 & \heat{60.1}60.1 & \heat{73.5}73.5 & \heat{76.0}76.0 & -- & \heat{47.8}47.8 & \heat{52.0}52.0 & \heat{56.6}56.6 & \heat{68.6}68.6 & \heat{54.6}54.6 & \heat{74.6}74.6 & \heat{76.6}\textbf{76.6} & 69.9--82.8\\
    hepatic steatosis & 100 & \heat{54.4}54.4 & \heat{63.6}63.6 & \heat{59.2}59.2 & \heat{52.2}52.2 & \heat{57.1}57.1 & -- & \heat{73.3}\textbf{73.3} & \heat{57.1}57.1 & \heat{53.3}53.3 & \heat{65.5}65.5 & \heat{69.6}69.6 & \heat{59.7}59.7 & \heat{62.7}62.7 & 56.6--69.1\\
    gallstones & 63 & \heat{51.7}51.7 & \heat{55.8}55.8 & \heat{59.6}59.6 & \heat{56.6}56.6 & \heat{52.2}52.2 & -- & \heat{69.9}69.9 & \heat{73.4}73.4 & \heat{64.4}64.4 & \heat{85.5}\textbf{85.5} & \heat{78.7}78.7 & \heat{71.7}71.7 & \heat{75.8}75.8 & 66.7--84.4\\
    hepatic cyst & 307 & \heat{51.4}51.4 & \heat{52.2}52.2 & \heat{57.2}57.2 & \heat{56.2}56.2 & \heat{52.6}52.6 & -- & \heat{73.4}73.4 & \heat{76.2}76.2 & \heat{69.7}69.7 & \heat{87.0}87.0 & \heat{90.8}\textbf{90.8} & \heat{71.2}71.2 & \heat{78.7}78.7 & 75.2--82.1\\
    hepatic hemangioma & 34 & \heat{47.6}47.6 & \heat{47.6}47.6 & \heat{43.0}43.0 & \heat{46.0}46.0 & \heat{50.3}50.3 & -- & \heat{52.3}52.3 & \heat{47.9}47.9 & \heat{63.9}63.9 & \heat{76.9}76.9 & \heat{81.9}\textbf{81.9} & \heat{58.9}58.9 & \heat{72.1}72.1 & 60.9--82.2\\
    lung nodule & 41 & \heat{38.6}38.6 & \heat{53.7}53.7 & \heat{66.3}\textbf{66.3} & \heat{46.3}46.3 & \heat{33.9}33.9 & \heat{40.8}40.8 & \heat{41.6}41.6 & \heat{44.5}44.5 & \heat{46.9}46.9 & \heat{35.1}35.1 & \heat{60.2}60.2 & \heat{65.3}65.3 & \heat{65.7}65.7 & 56.1--74.8\\
    \midrule
    \textit{macro} &  & 51.1 & 55.2 & 63.4 & 61.1 & 59.0 & 50.3 & 67.6 & 60.0 & 62.4 & 73.6 & 77.0 & 69.3 & 75.6 & \\
    \bottomrule
  \end{tabular}
  \caption{\textbf{Gastric-X, per finding.} AUROC of each finding in the evaluation of \cref{tab:main} (the 13 findings of \cref{tab:main}, our LLM labels, 825 scans); pos.: positives in our LLM labels. Colour, bold, marks, last line and last column as in \cref{supp:pf_merlin}.}
  \label{supp:pf_gx}
\end{table*}

Seven ablation models whose effects lie near the run-to-run spread were trained twice more and judged by the rule in the caption of \cref{supp:seeds}: cells c and d of \cref{tab:ablation}, the four rows of \cref{tab:lookread}(a) and the ablation model without both teacher parts of \cref{supp:components}; the ablation model and the final design without joint segmentation steps add their own three runs (\cref{supp:seeds}).
\Cref{tab:ablation} (cells c and d) and the three rows below the reference in \cref{tab:lookread}(a) show the means of these runs, with patient-only CIs; the reference itself is the ablation model's \ablRuns{}-run mean (\cref{sec:stats}); unless a caption says otherwise, all other tables show run~1.
Over the first seven rows of \cref{supp:seeds} (three runs each, Merlin test), the run-to-run SD of macro AUROC pools to \seedPoolAuth{} points on the authors' labels (14 degrees of freedom).

On Merlin test, every run that reads the structure's window scores above every run that reads only its mask (88.3 to 90.5 against 85.1 to 87.6), and both teacher parts together add \seedTeacherBothD{} on validation.
With the run-to-run spread added to their intervals, the attention weights on the mask, whole-window scoring and the joint segmentation steps on the final design are small effects (\cref{supp:seeds}); scoring over more than the mask needs the attention weights (\cref{tab:lookread}(d)).

\begin{table*}[p]
\centering
\scriptsize
\setlength{\tabcolsep}{3pt}
\begin{tabular}{@{}L{2.4cm}L{1.1cm}L{3.1cm}L{2.5cm}L{2.7cm}L{4.6cm}@{}}
\toprule
Dataset & Role & Labels & Size & Licence & Link \\
\midrule
Merlin~\cite{blankemeier2026merlincomputedtomographyvisionlanguage} & training & reports & \nReportsMerlin{} pairs & Stanford AIMI data use agreement (non-commercial research) & \url{https://stanfordaimi.azurewebsites.net/datasets/60b9c7ff-877b-48ce-96c3-0194c8205c40} \\
CT-RATE~\cite{ct-rate} & training & reports & \nReportsCTRATE{} pairs & CC BY-NC-SA 4.0 & \url{https://huggingface.co/datasets/ibrahimhamamci/CT-RATE} \\
\midrule
Merlin test~\cite{blankemeier2026merlincomputedtomographyvisionlanguage} & test & the authors' \nColsMerlin{} findings & \nMerlinTest{} studies & as Merlin & as Merlin \\
CT-RATE valid~\cite{ct-rate} & test & \nColsCTRATE{} official labels (\nColsCTRATECommon{} in \cref{tab:main}) & \nCTRATEValid{} volumes, \nCTRATEValidPatients{} patients & as CT-RATE & as CT-RATE \\
TriALS-Report~\cite{trials_challenge,elbakry2026multicenterbenchmarkabdominaldisease} & test & the authors' LLM labels (\nTriALSOfficial{} questions) & \nTriALS{} scans, two centres & CC BY-NC-ND 4.0, access on request & \url{https://huggingface.co/datasets/marwankefah/TriALS-Report} \\
CancerVerse~\cite{LiWen_CancerVerse_MICCAI2026} & test & expert tumour masks, \nCVOrgans{} organs & \nCancerVerseTumour{} scans, \nCVPatients{} patients & CC BY-NC-ND 4.0 & \url{https://huggingface.co/datasets/BodyMaps/CancerVerse} \\
Gastric-X~\cite{lu2026gastric} & test & our LLM labels from its reports & \nScansGX{} scans / patients & CC BY-NC-ND 4.0 & \url{https://huggingface.co/datasets/HaoChen2/Gastric-X} \\
Bonn cohort & test & our LLM labels from its reports & \nExtScans{} scans & not public & -- \\
\bottomrule
\end{tabular}
\caption{\textbf{Report--CT training data and test sets, with licences and links.} Sizes are those this paper uses. No scan of a test set is in any of our training stages: the CancerVerse scans that overlap our segmentation data were removed from that test set (\cref{supp:budget}), and the Bonn cohort is test-only.}
\label{supp:datasets_cls}
\end{table*}

\begin{table*}[t]
  \centering
  \footnotesize
  \setlength{\tabcolsep}{4pt}
  \renewcommand{\arraystretch}{1.25}
  \begin{tabular}{@{}>{\raggedright\arraybackslash}p{2.2cm}>{\raggedright\arraybackslash}p{6.2cm}>{\raggedright\arraybackslash}p{8.2cm}@{}}
    \toprule
     & \textbf{Segmentation start} & \textbf{Classification training of \method{}}\\
    \midrule
    \multicolumn{3}{@{}l}{\textit{Network}}\\
    Encoder & Primus-M: \nEncBlocks{} transformer blocks, width 864, 12 heads, tokens of $8{\times}8{\times}8$ voxels from a convolutional patch embedding, rotary position encoding, drop-path 0.2, layer scale 0.1 & the same\\
    Text & frozen Qwen3-Embedding-4B (\textDim-d), embedded offline; a two-layer MLP maps it to 2,048 dimensions & the same\\
    Prompt decoder & one transformer-decoder layer (width 2,048, 8 heads) over 216 learned latent tokens & the same\\
    Mask decoder & transposed convolutions from the token grid to full resolution (864, 360, 152 and 32 channels); the mask is the text query's dot product with the last 32 channels & the same\\
    Scoring & -- & projections $h$ and $W$ to 384 dimensions; learned scale and temperature, initialised at $1/0.07$\\
    \midrule
    \multicolumn{3}{@{}l}{\textit{Data and loss}}\\
    Data & \nSegStartPairs{} image--mask pairs of \nSegStartSources{} public datasets; 16 text prompts per crop; 85\,\% of crops centred on a labelled structure & \nReportsPublic{} Merlin and CT-RATE reports; per example and step \nNegDraws{} drawn phrases, among them up to \nClosurePos{} implied positives and up to \nHardDraws{} hard negatives (\cref{supp:sec-data})\\
    Input & crops that grow from $64^3$ to $192^3$ voxels during training & one window per structure: its box plus one token and \winMargin{} on each side, at least \winMin{} and at most \cropClamp{} voxels per axis; at most \trainTokenCap{} tokens in training\\
    Intensity & z-score per image at the scan's own voxel spacing (\cref{supp:sec-ourtest}) & the same\\
    Loss & binary cross-entropy and soft Dice (1\,:\,1) on each prompt's mask, no deep supervision & pairwise sigmoid loss of \cref{sec:method-rows}, no bias term\\
    Segmentation steps & -- & one per two classification steps (1.0\,M crops of $192^3$ in total), 16 prompts each, same loss as the start; data: the start's pairs (93\,\%) and our peritoneal cavity (\cref{supp:sec-ourtest}) and TotalSegmentator's lung lobes on Merlin and CT-RATE training scans (7\,\%)\\
    \midrule
    \multicolumn{3}{@{}l}{\textit{Optimisation}}\\
    Optimiser & Muon for the weight matrices (momentum 0.95, Nesterov, five Newton--Schulz steps, update scaled by $0.2\sqrt{\max(m,n)}$ for an $m{\times}n$ matrix), AdamW for all other parameters ($\beta = (0.9, 0.98)$); bf16, gradient norm clipped at 1, no weight averaging & the same\\
    Learning rate & $1.0\times10^{-4}$ for both & \lrMuonFinal{} (Muon), \lrAdamFinal{} (AdamW)\\
    Weight decay & 0.05 & $10^{-4}$\\
    Schedule & linear warm-up over 50 of 4,500 epochs, then polynomial decay (power 0.9) to zero & the same, with a warm-up over 5 of 250 epochs (\pWarmupFinal)\\
    Length, batch & 4,500 epochs $\times$ 250 steps (1.125\,M steps), batch 2 & \nAOSteps{} classification steps, batch \nAOBatch{} (4.0\,M samples)\\
    Augmentation & nnU-Net's default spatial and intensity augmentation without mirroring & the same, after a thick-slice simulation (probability 0.3, \thickSlabs{} slices)\\
    Hardware & one GH200 GPU, 175 GPU-hours (summed epoch times) & \nFinalGPUs{} GH200 GPUs (one crop each, two accumulation steps), \hFinalTrain{} (about \gpuHoursScaled{} GPU-hours)\\
    \bottomrule
  \end{tabular}
  \caption{\textbf{Training settings.} The segmentation start, trained from random weights, and the classification training of the final model, which starts from it; a dash marks a setting that does not apply. The learning rates and warm-up of \cref{sec:setup-training} are those of the classification training, whose segmentation steps share its optimiser. Base and the other ablation models (\cref{supp:sec-ablsetup}) train on one GPU with batch 8 for the same number of classification steps (\cref{sec:setup-training}).}
  \label{supp:settings}
\end{table*}

\makeatletter\setlength{\@dblfptop}{0pt}\makeatother

\end{document}